\documentclass[sn-mathphys-num]{sn-jnl}

\usepackage{graphicx}%
\usepackage{multirow}%
\usepackage{amsmath,amssymb,amsfonts}%
\usepackage{amsthm}%
\usepackage[title]{appendix}%
\usepackage{textcomp}%
\usepackage{manyfoot}%
\usepackage{booktabs}
\usepackage{booktabs}%
\usepackage{algorithm}%
\usepackage{algorithmicx}%
\usepackage{algpseudocode}%
\usepackage{listings}%
\usepackage{hyperref}
\usepackage{graphicx}   
\usepackage{booktabs}   
\usepackage{multirow}   
\usepackage[table]{xcolor}

\usepackage{subcaption}
\usepackage{adjustbox}
\usepackage{array}

\newcommand{\etal} {et~al.}
\theoremstyle{thmstyletwo}%

\theoremstyle{thmstylethree}%
\begin{document}

\title{MAD: A New Dataset and Challenge for Maintenance Action Understanding}

\author*[1]{\fnm{Said} \sur{Naamneh}}\email{saeednaa@post.bgu.ac.il}
\equalcont{These authors contributed equally to this work.}

\author[1]{\fnm{Nour} \sur{Atamni}}
\equalcont{These authors contributed equally to this work.}

\author[3]{\fnm{Boraq} \sur{Madi}}
\equalcont{These authors contributed equally to this work.}

\author[1]{\fnm{Islam} \sur{Amar}}

\author[2,4]{\fnm{Loai} \sur{Abdallah}}

\author[1]{\fnm{Jihad} \sur{El-Sana}}

\affil[1]{\orgname{Ben-Gurion University of the Negev}, \orgaddress{\city{Be'er Sheva}, \country{Israel}}}
\affil[2]{\orgname{Department of Information Systems, The Max Stern Yezreel Valley College}}
\affil[3]{\orgname{The Academic College of Tel Aviv–Yaffo}}

\affil[4]{\orgname{Department of Computer Engineering, Faculty of Engineering and Natural Sciences, Fenerbahçe University, Istanbul 34758, Türkiye}}

\abstract{Reliable automation of maintenance tasks is a key step toward scalable AI assistant guidance and safer technical work, but deep learning methods are constrained by the lack of datasets that reflect real, tool-heavy procedures in unconstrained environments. To facilitate progress in this domain, we present the Maintenance Actions Dataset (MAD), a large-scale egocentric dataset of maintenance actions recorded with head-mounted cameras across diverse workshop settings and devices. MAD contains over 10,000 trimmed videos, each annotated with fine-grained labels specifying the action verb, active tool, serviced device, and number of hands involved. To support the study of complex hand-tool interactions under heavy occlusion, we provide dense frame-level segmentation masks for hands, active tool, and serviced device, together with bounding boxes for active tool and serviced device, for a subset of the video clips. These annotations are generated using a human-in-the-loop pipeline. We establish benchmarks for active tool and serviced-device detection, entity segmentation, and action recognition. We evaluate representative baselines for each benchmark, highlighting substantial challenges in fine-grained maintenance action understanding, a first step toward understanding full maintenance workflows. The dataset, annotation tool, and code can be found here: ~\href{https://deep-vision-lab.github.io/MAD/}{https://deep-vision-lab.github.io/MAD/}. }


\maketitle

\begin{figure}[t]
    \centering

    \includegraphics[width=0.19\textwidth]{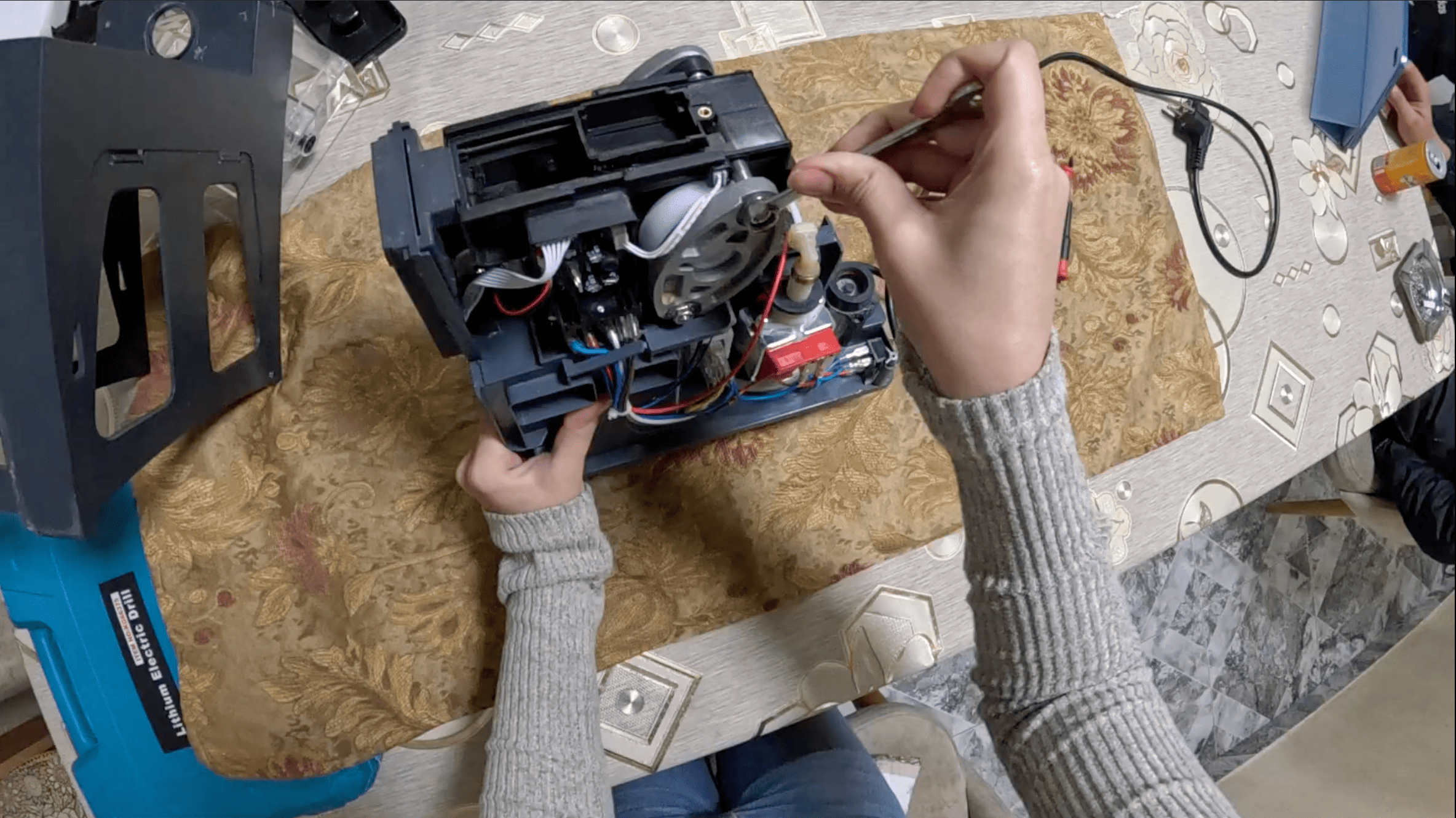}%
    \includegraphics[width=0.19\textwidth]{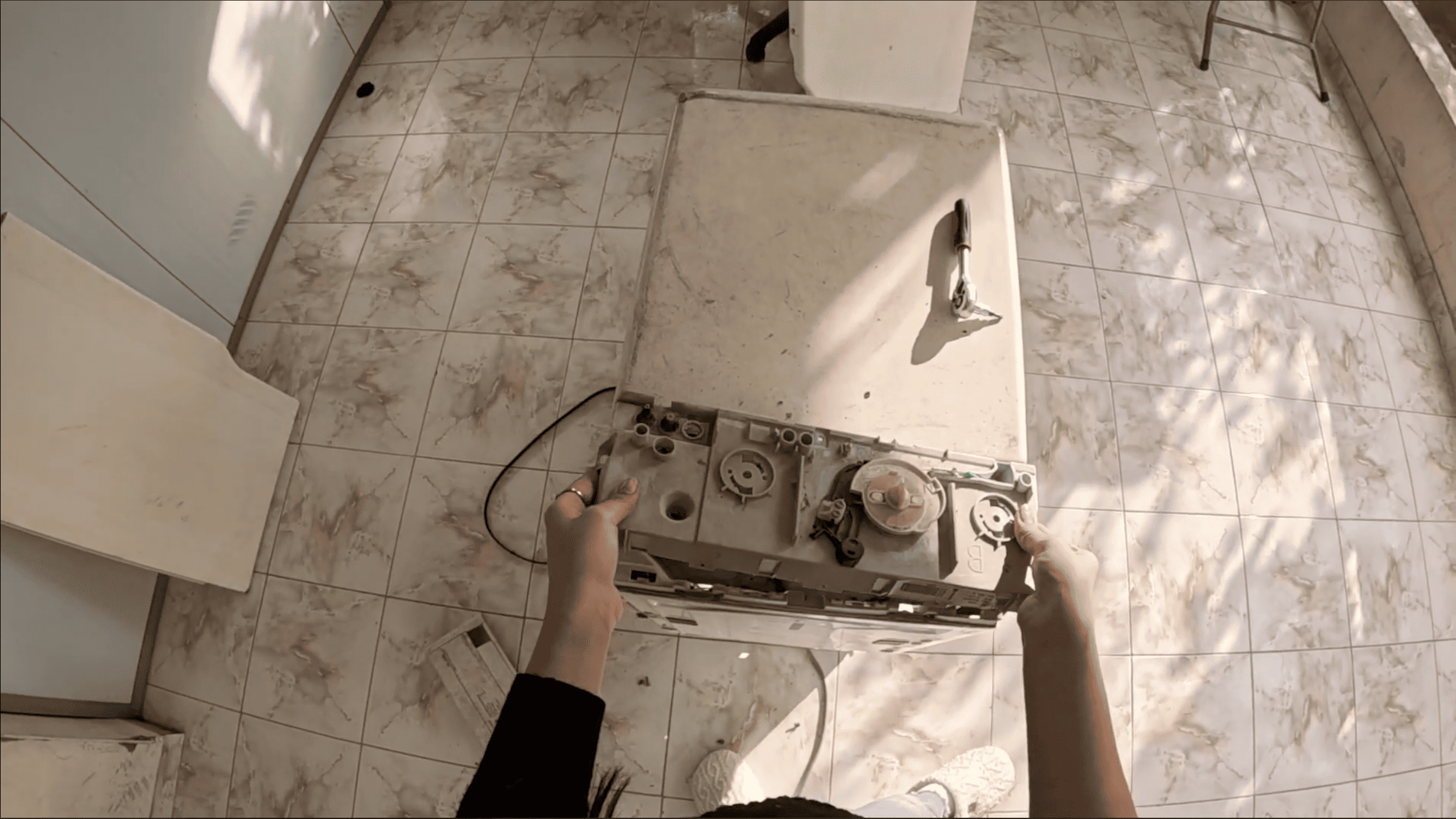}%
    \includegraphics[width=0.19\textwidth]{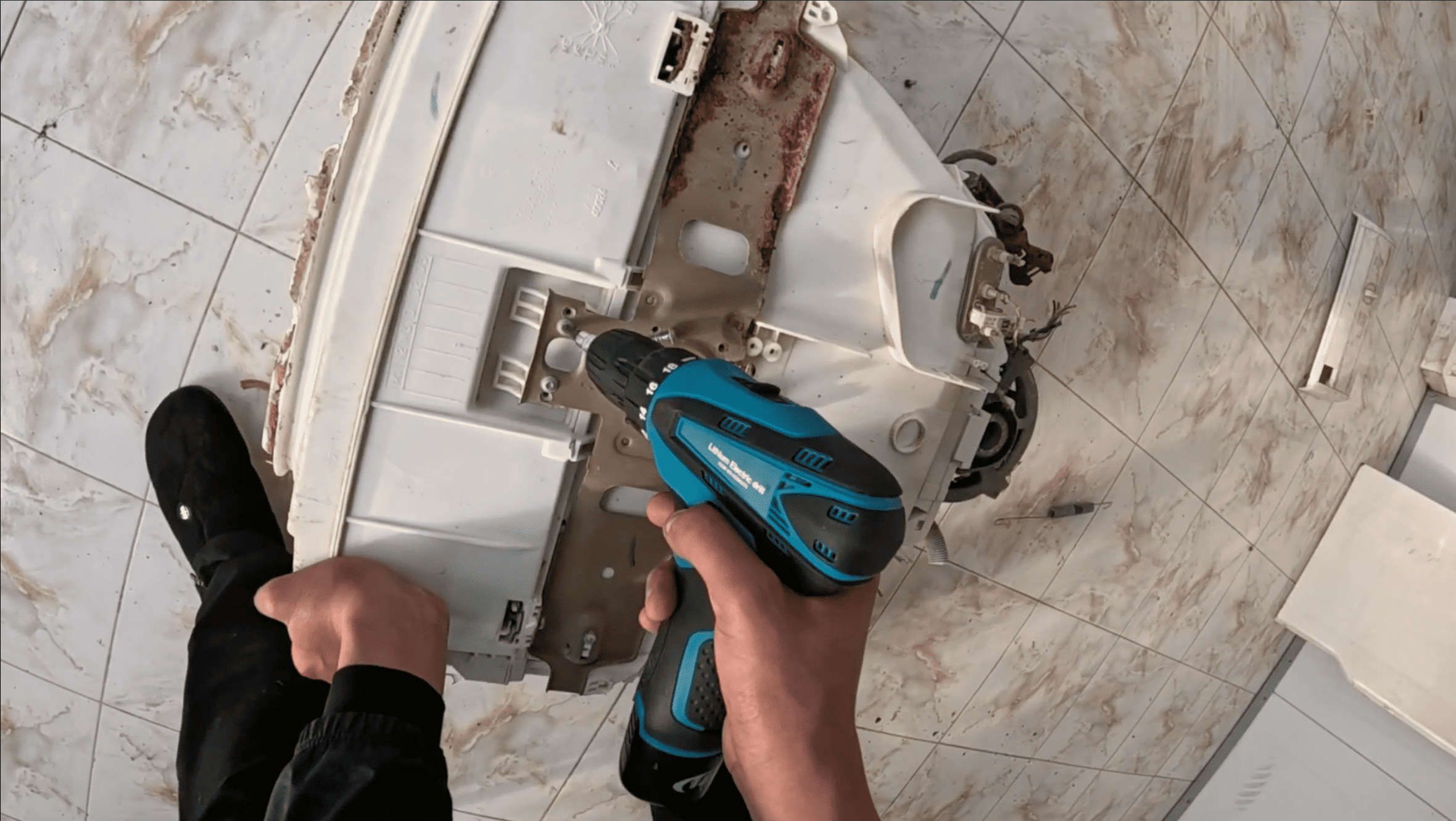}%
    \includegraphics[width=0.19\textwidth]{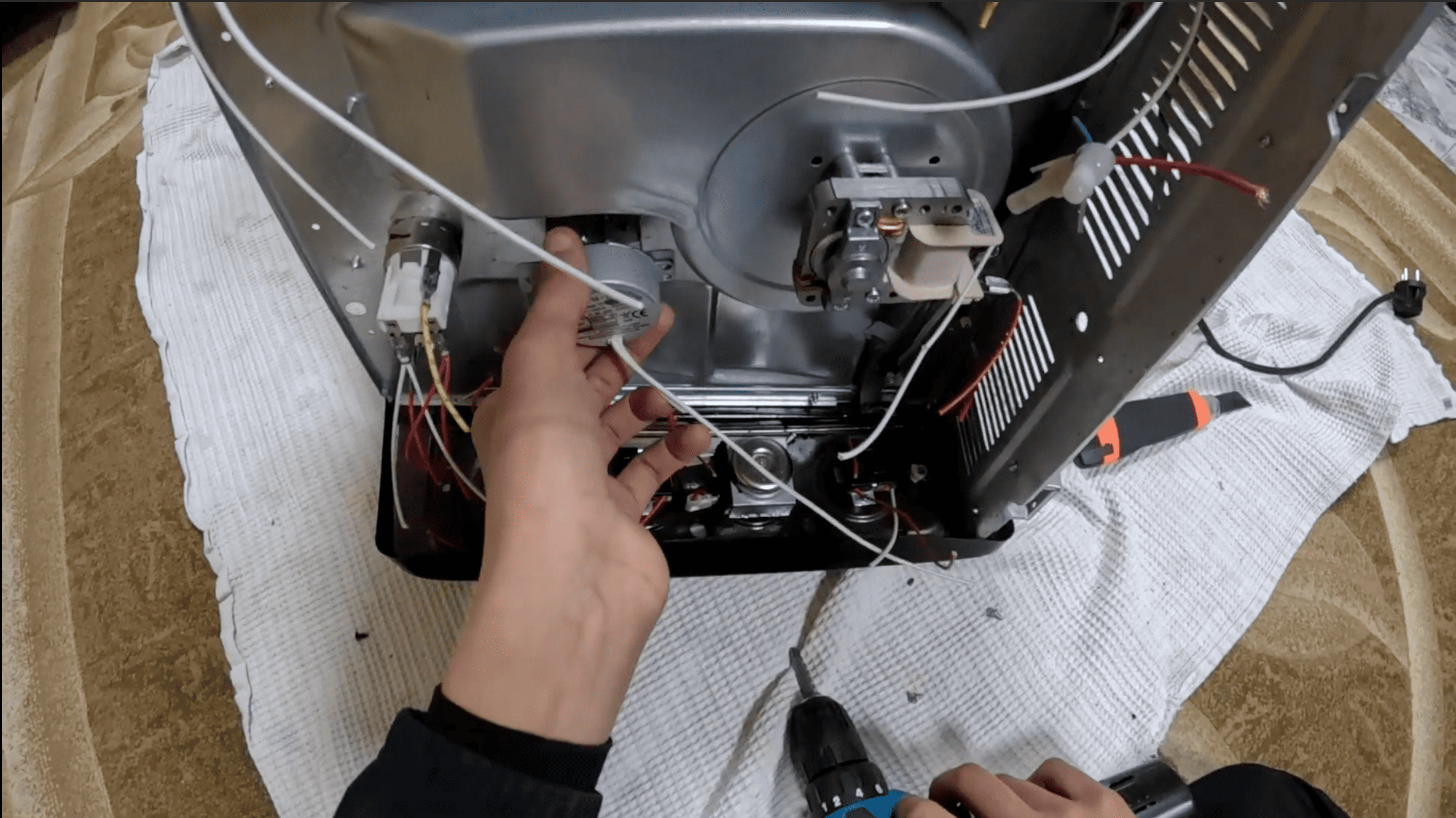}%
    \includegraphics[width=0.19\textwidth]{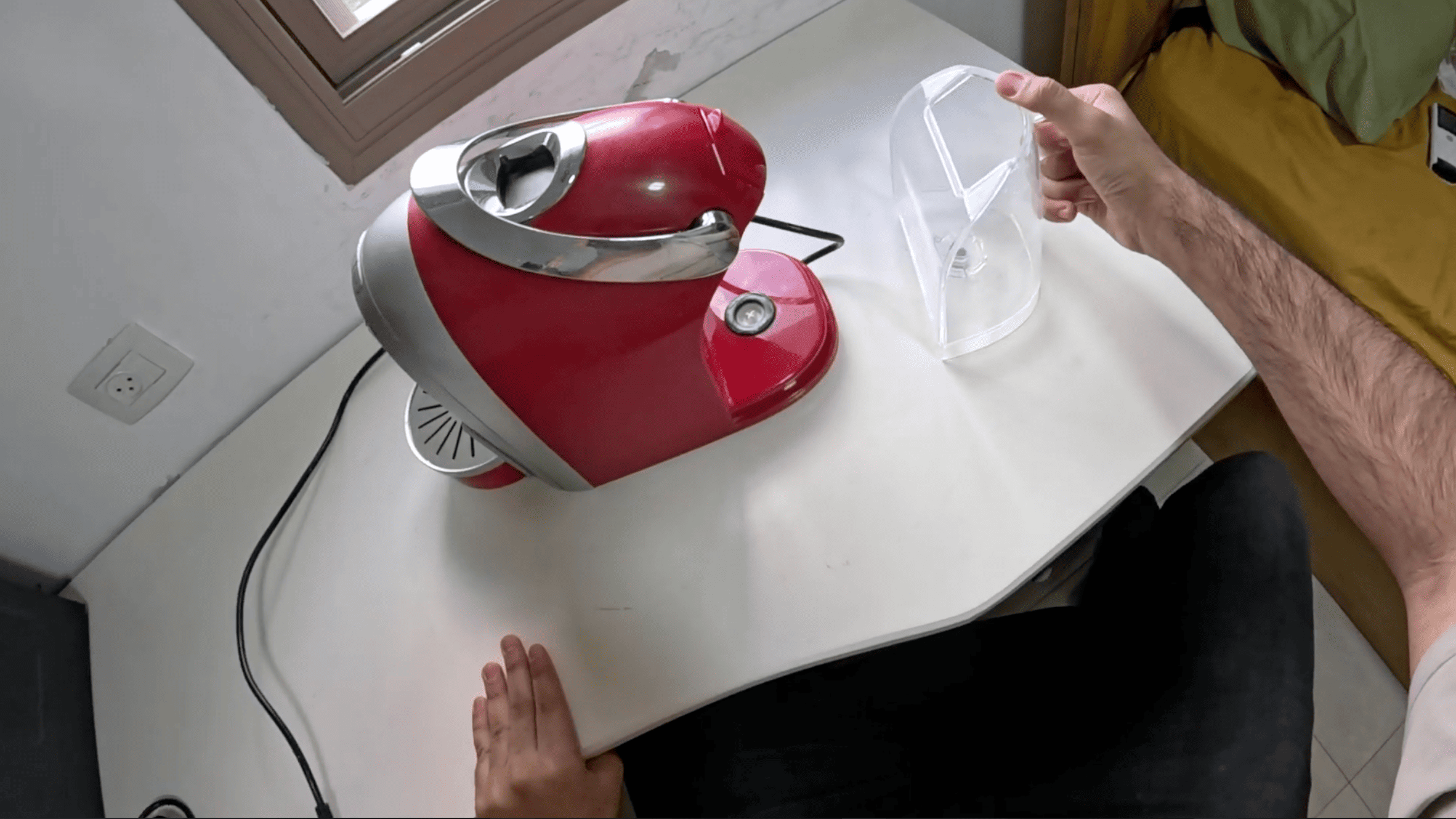}\\[-1.12pt]%
    
    \includegraphics[width=0.19\textwidth]{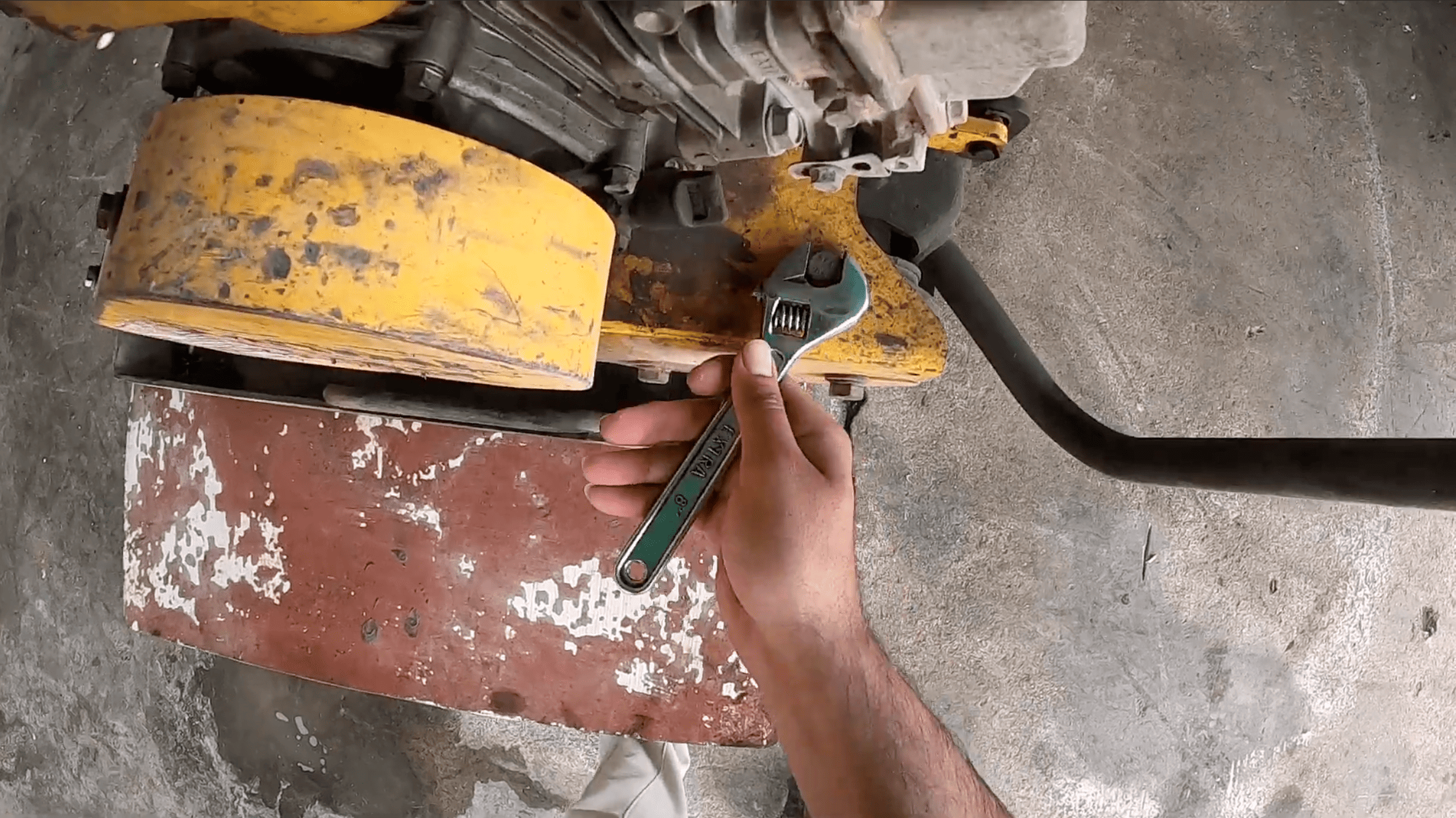}%
    \includegraphics[width=0.19\textwidth]{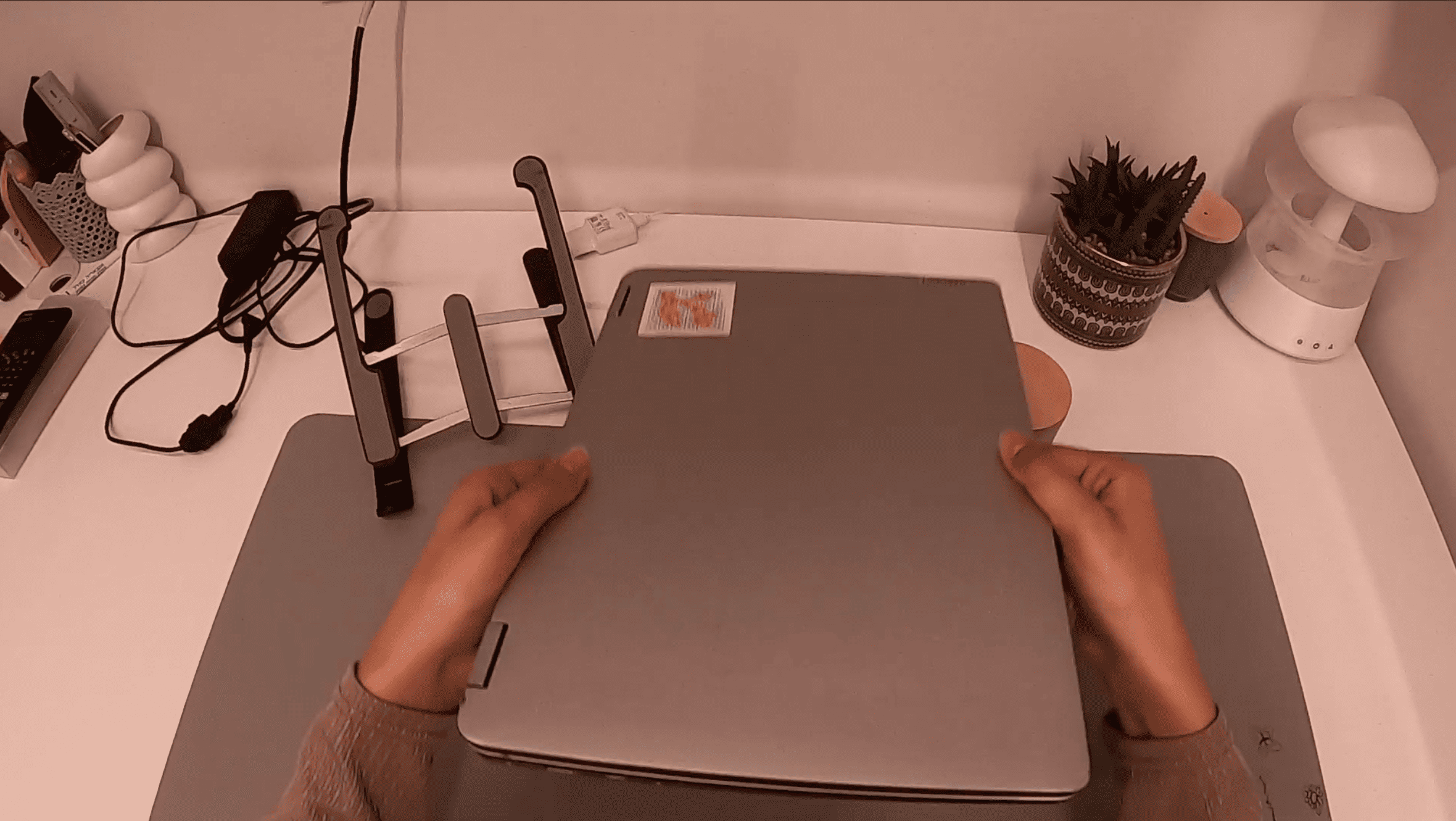}%
    \includegraphics[width=0.19\textwidth]{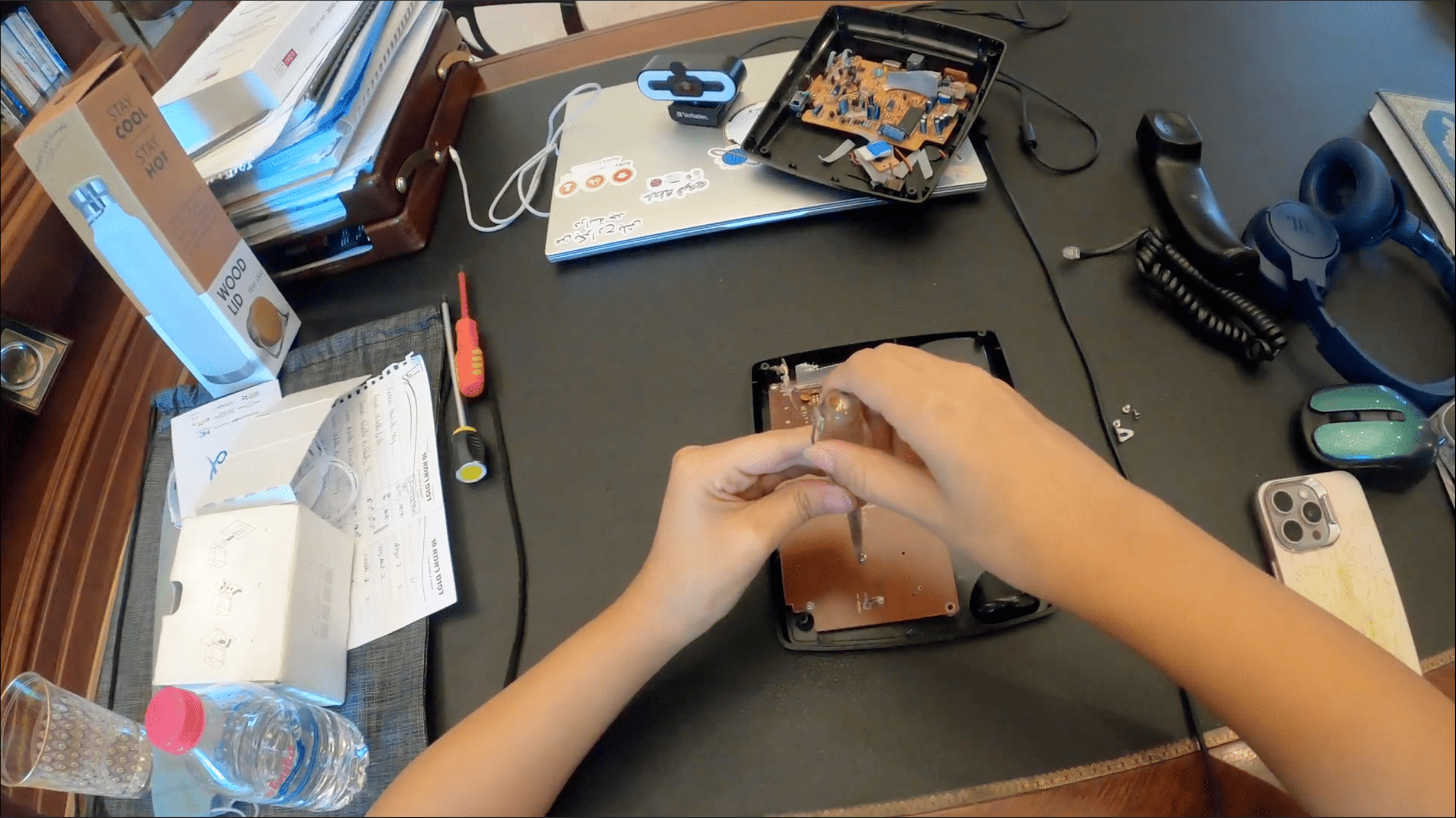}%
    \includegraphics[width=0.19\textwidth]{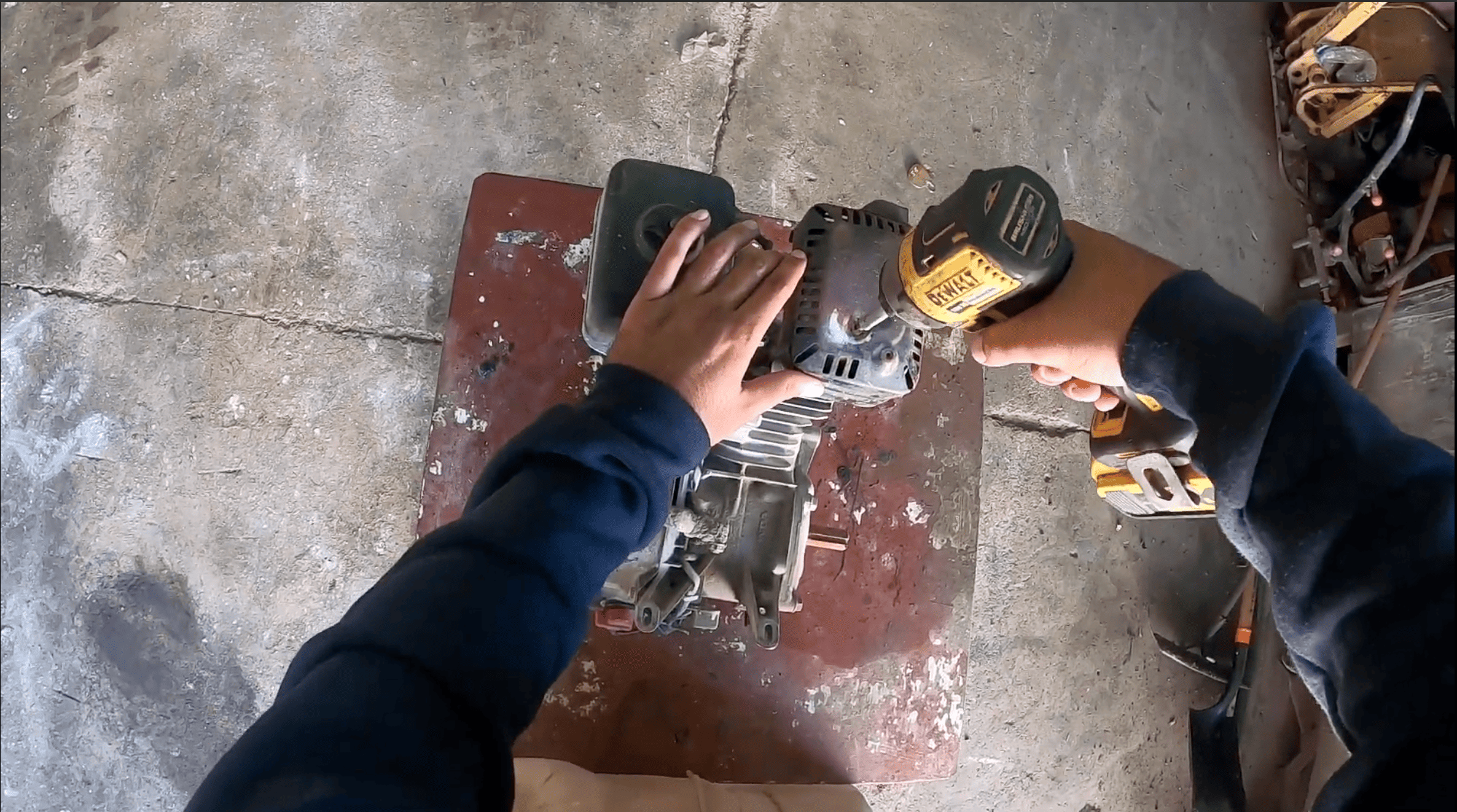}%
    \includegraphics[width=0.19\textwidth]{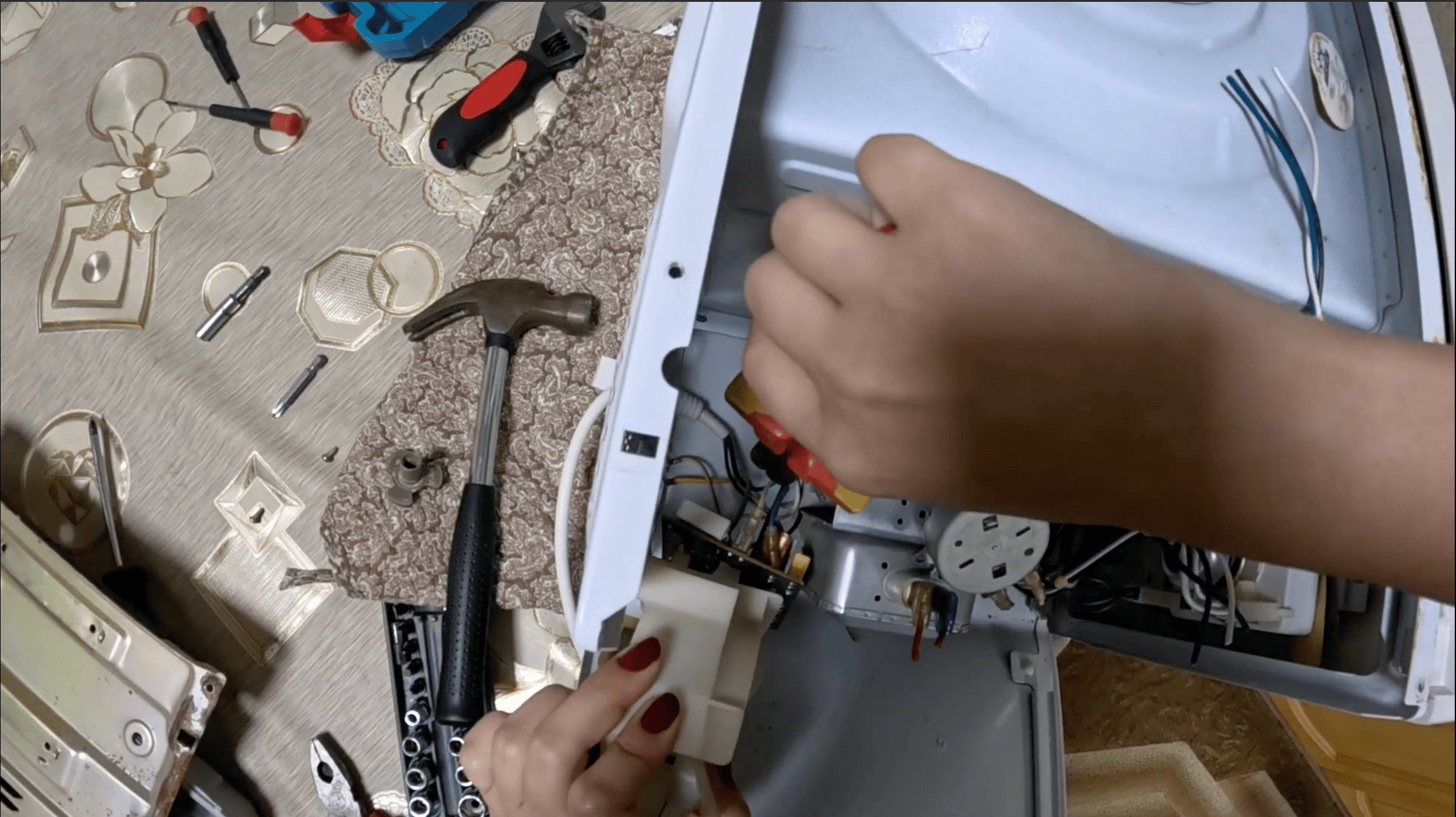}\\[-1.12pt]%
    
    \includegraphics[width=0.19\textwidth]{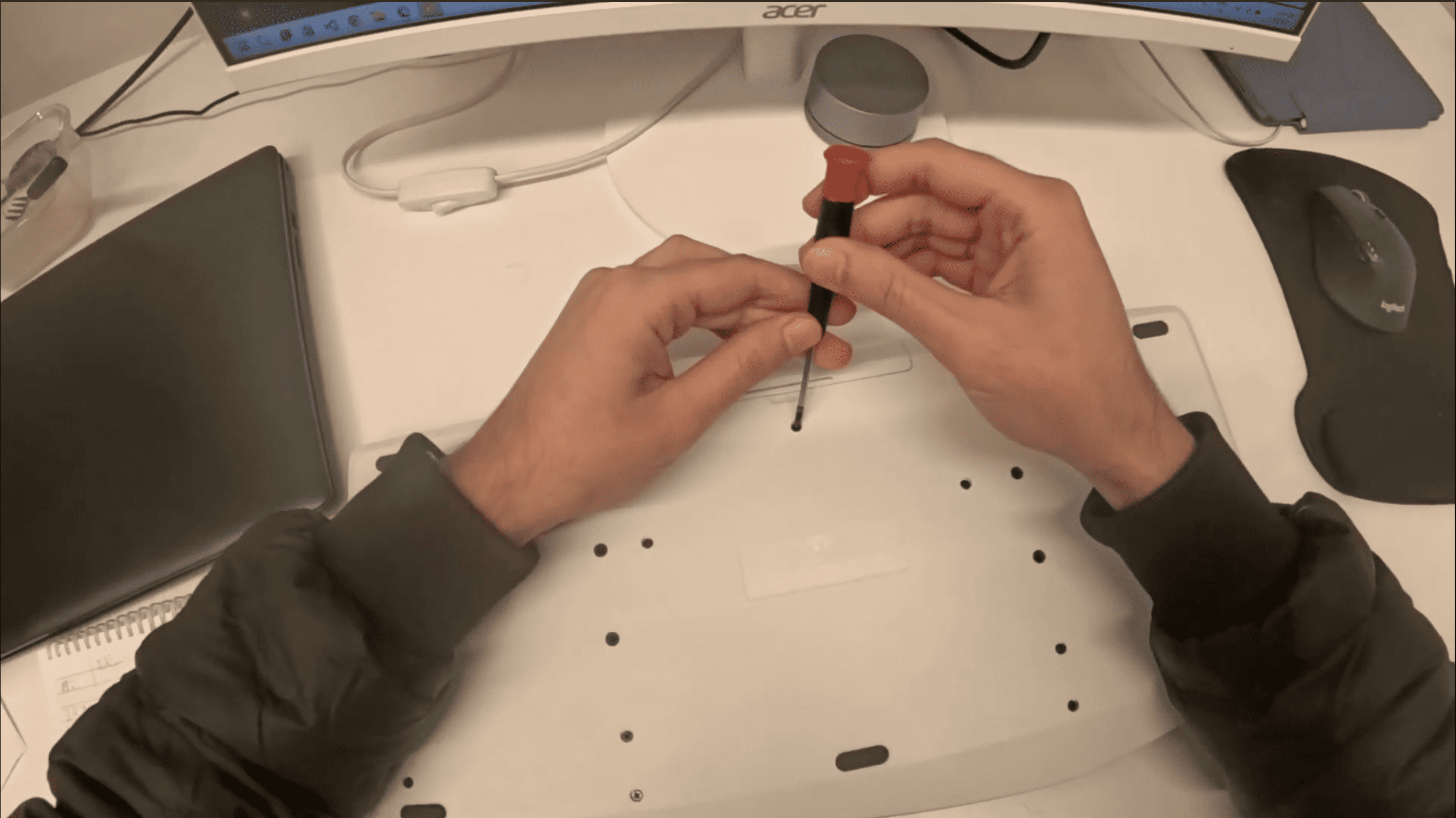}%
    \includegraphics[width=0.19\textwidth]{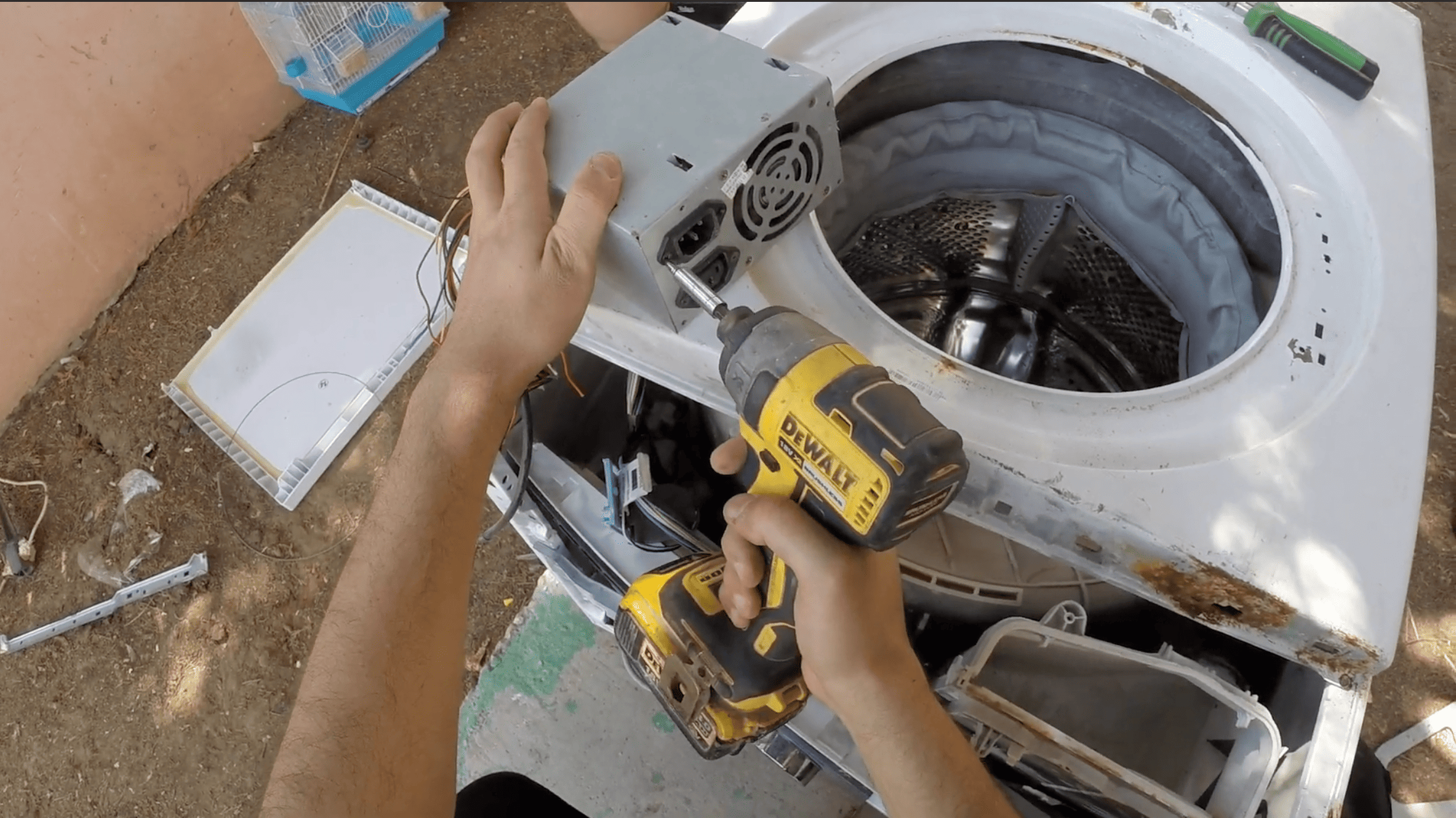}%
    \includegraphics[width=0.19\textwidth]{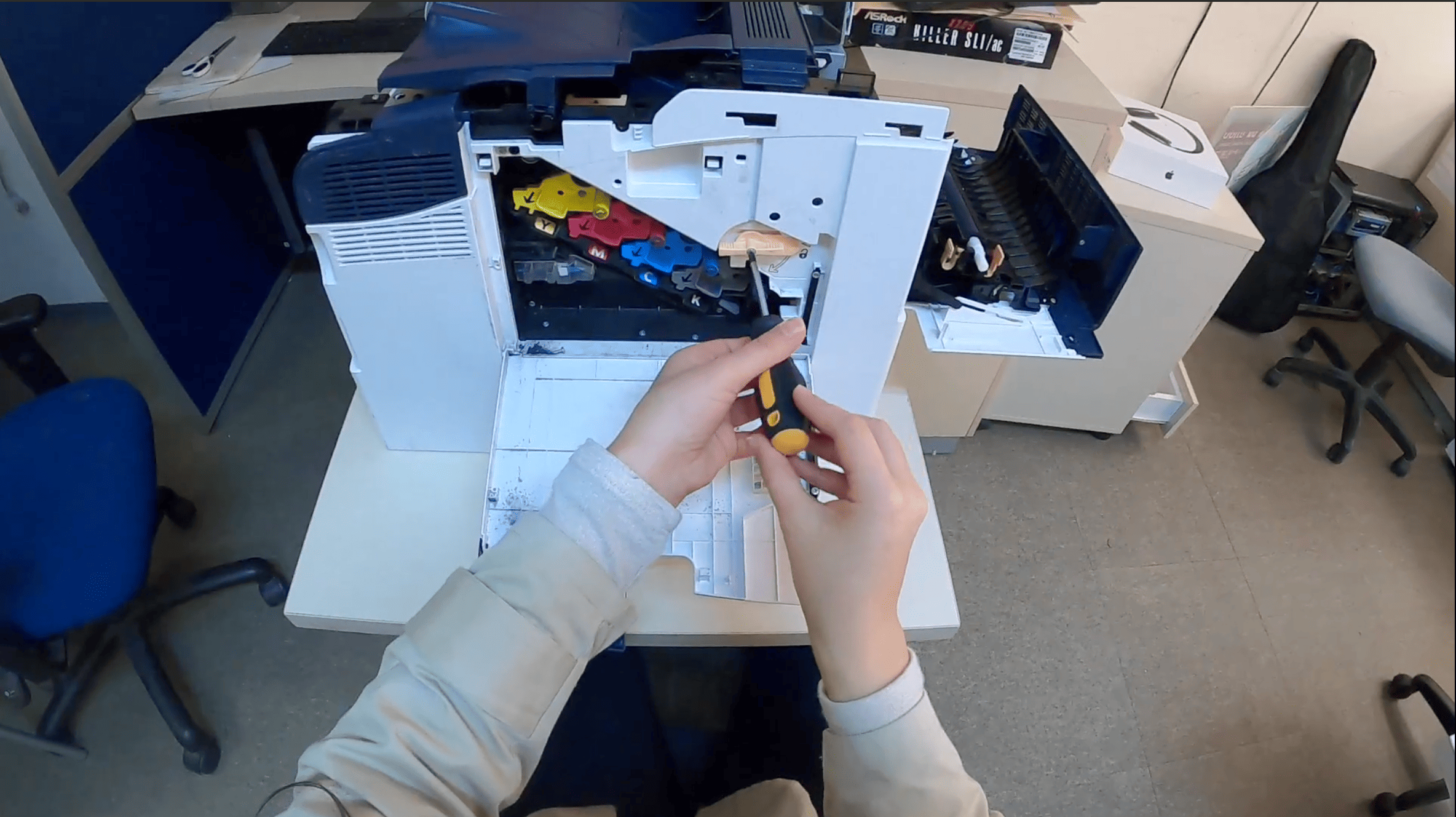}%
    \includegraphics[width=0.19\textwidth]{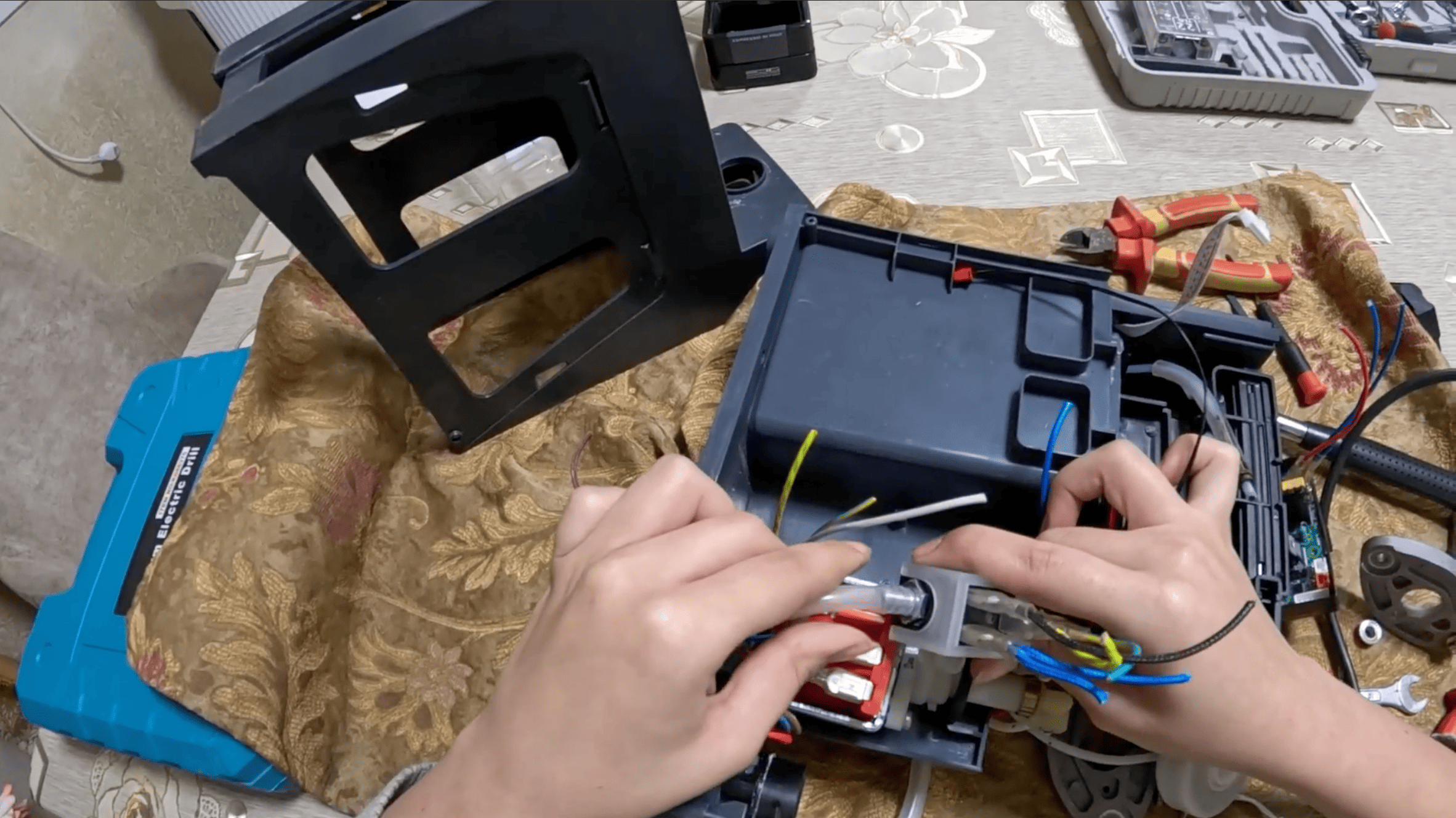}%
    \includegraphics[width=0.19\textwidth]{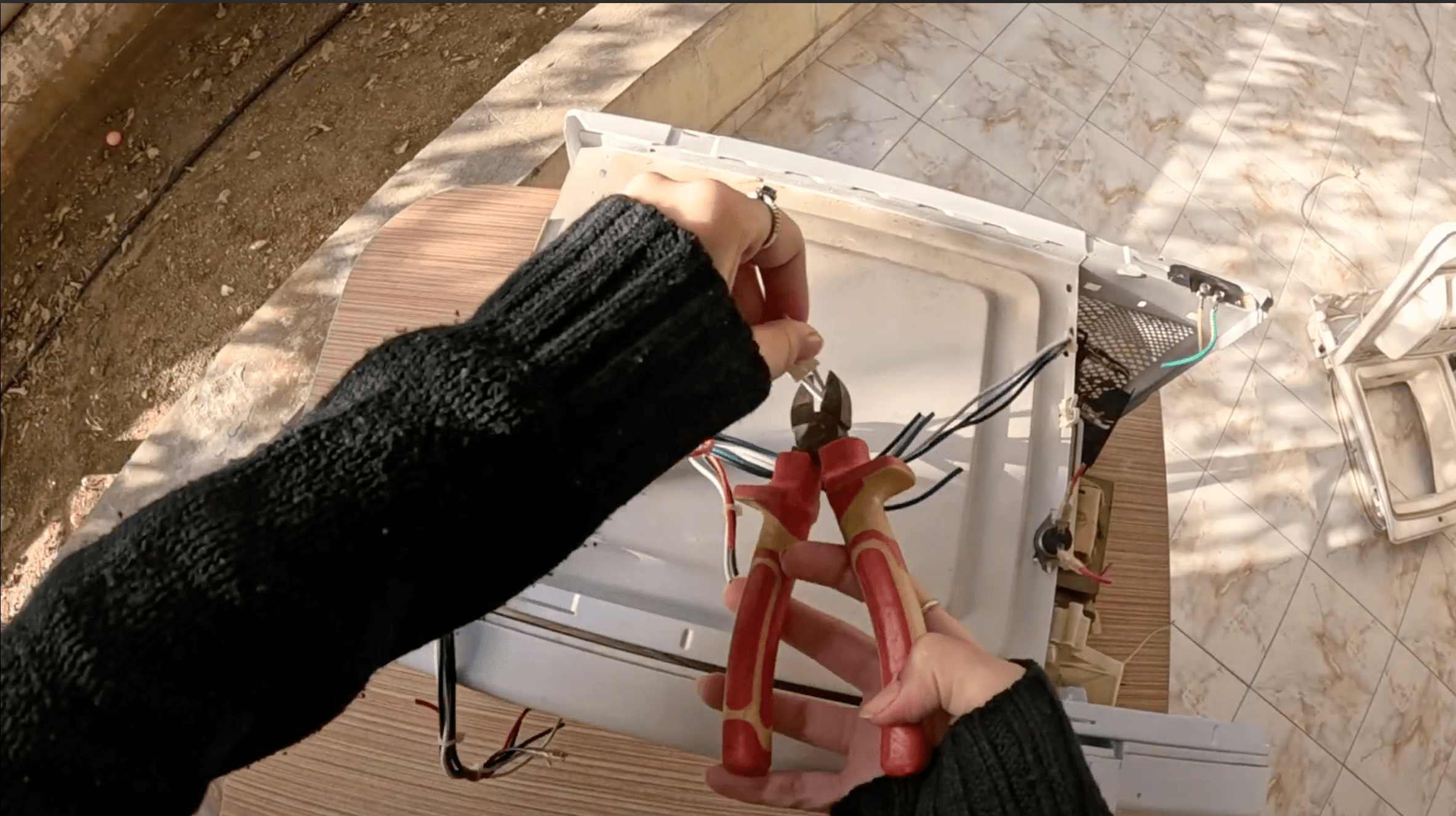}\\[-1.12pt]%
    
    \includegraphics[width=0.19\textwidth]{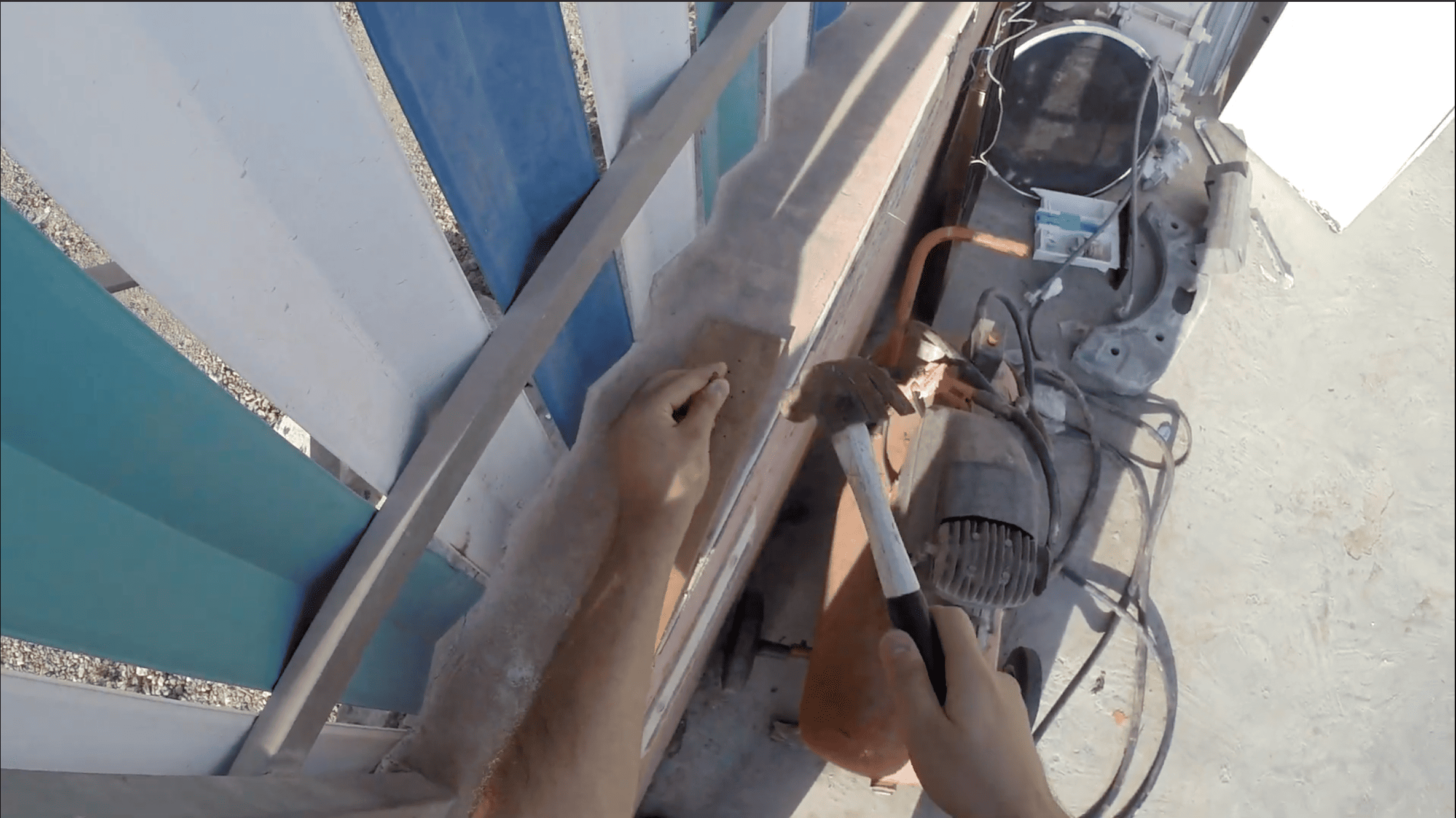}%
    \includegraphics[width=0.19\textwidth]{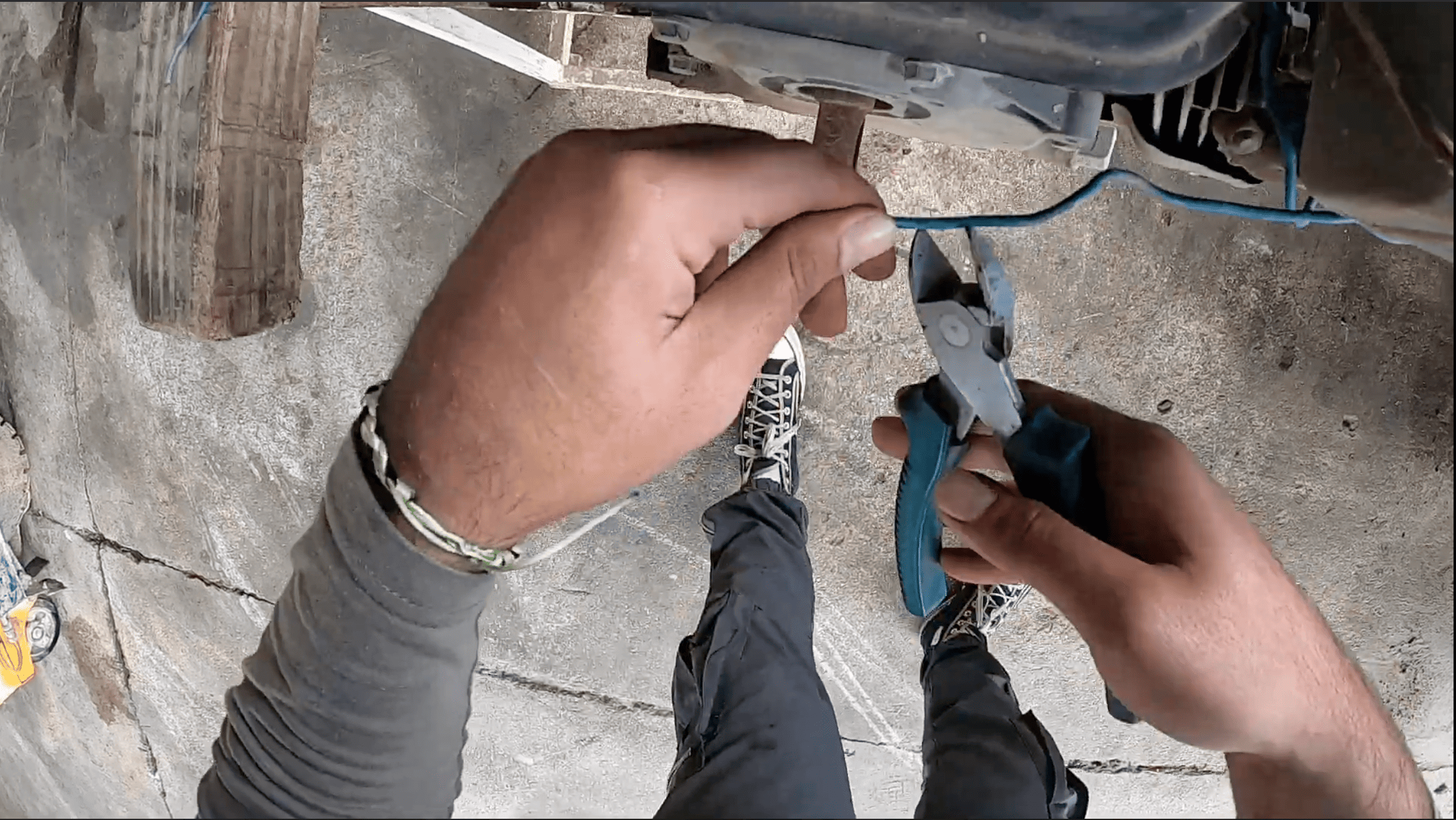}%
    \includegraphics[width=0.19\textwidth]{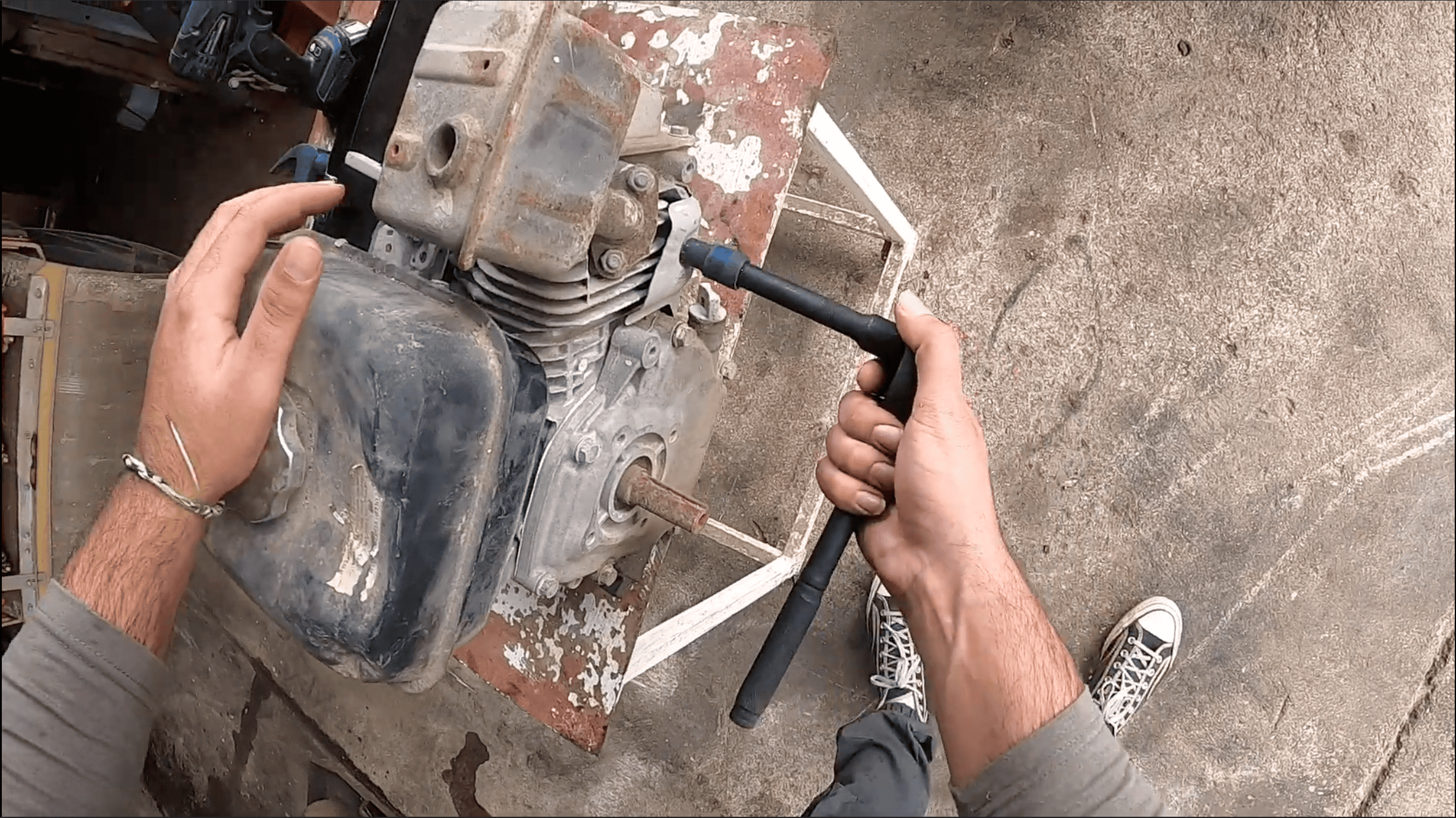}%
    \includegraphics[width=0.19\textwidth]{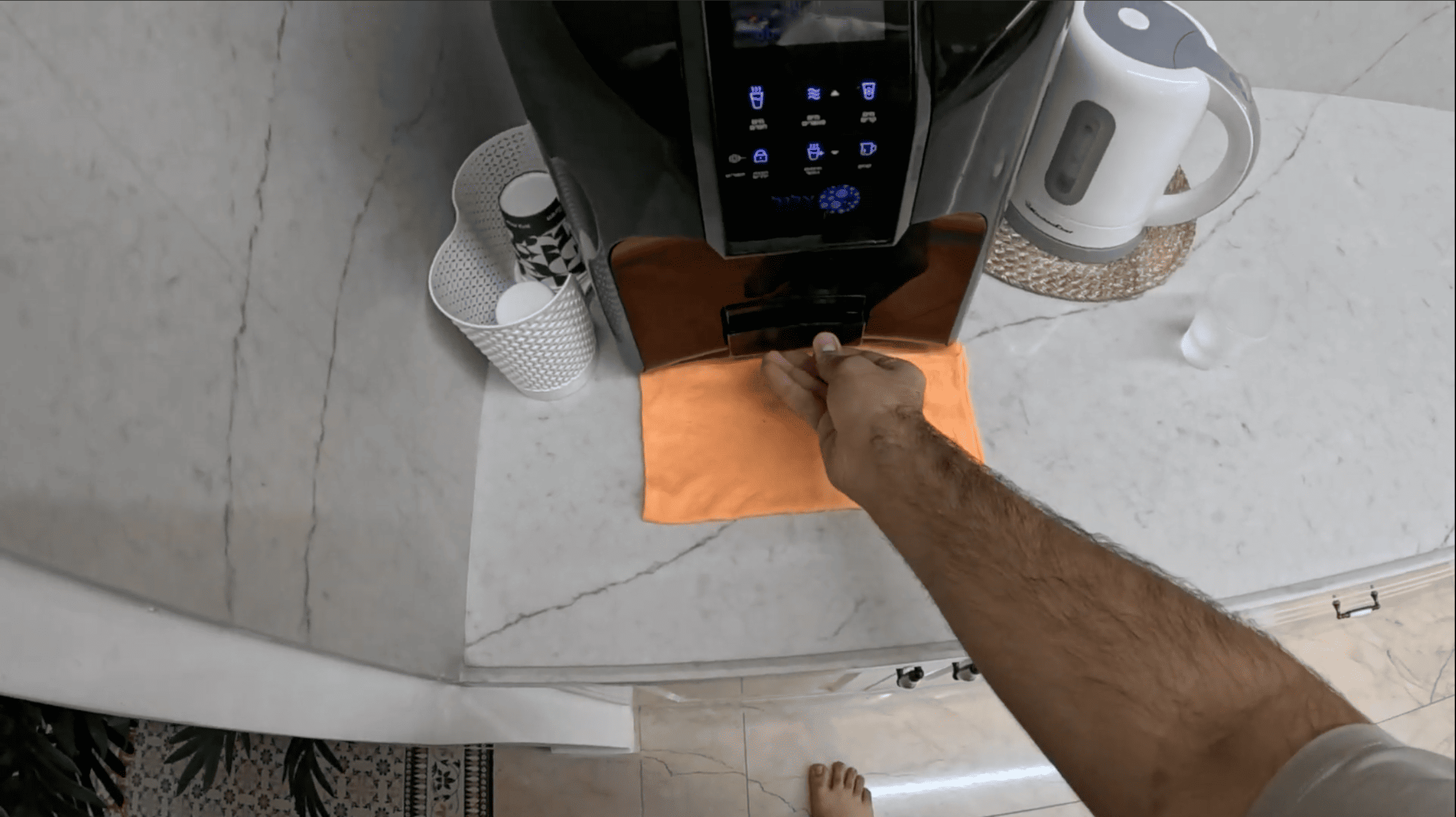}%
    \includegraphics[width=0.19\textwidth]{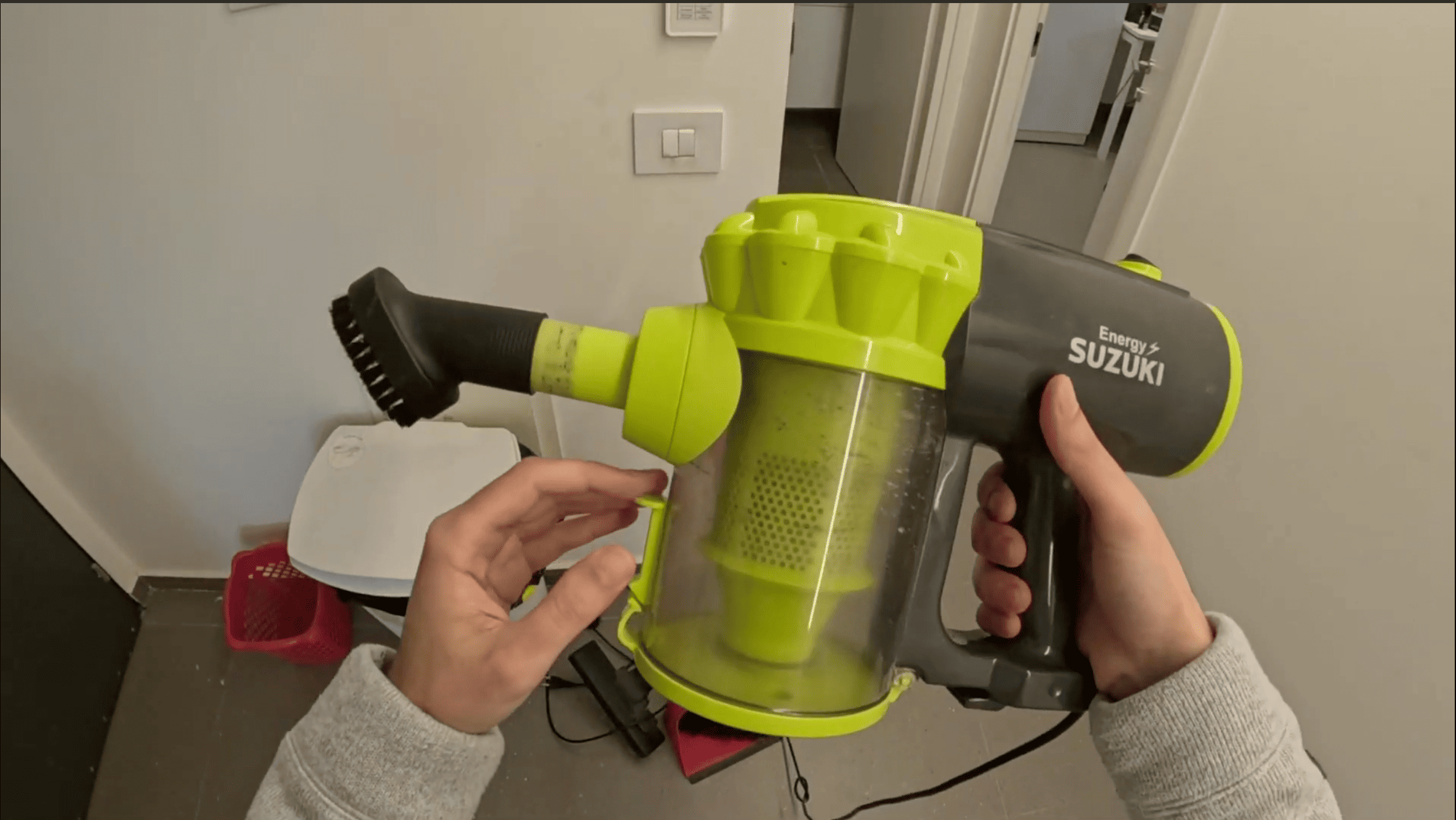}\\[-1.12pt]%

    \caption{Representative samples from the Maintenance Actions Dataset (MAD), illustrating the diversity of maintenance scenarios captured in egocentric workshop environments. 
    } 
    \label{fig:data_samples}
\end{figure}

\section{Introduction}
\label{sec:Introduction}
Modern society relies heavily on mechanical and electrical systems, ranging from household appliances and personal devices to industrial machinery and power-generation infrastructure. Because these systems are subject to wear, faults, and unexpected breakdowns, regular maintenance is essential to ensure safe, efficient, and reliable operation. In practice, maintenance is typically performed by skilled technicians, increasing labor costs and introducing substantial delays when expert support is limited. Moreover, maintenance procedures must be executed with high precision to protect both the equipment and the workers involved. These considerations motivate the development of intelligent systems that can assist with and monitor maintenance activities, thereby reducing human error, improving efficiency, and enabling real-time oversight in safety-critical environments.

From a computer vision perspective, maintenance action understanding can be formulated as a video action analysis problem, since it requires reasoning about human motion, hand--tool--device interactions, and their temporal evolution. This setting naturally involves three complementary tasks: object detection, entity segmentation, and action recognition. Object detection identifies the active tool and serviced device, entity segmentation provides pixel-level representations of the entities involved, and action recognition determines the maintenance action being performed. Although deep learning has produced substantial advances in video understanding by learning hierarchical representations directly from data, maintenance scenarios remain particularly challenging due to fine-grained manipulation, viewpoint changes, severe occlusions, motion blur, background clutter, and the complex temporal structure of real-world procedures.

Despite this progress, the development of robust maintenance-understanding systems is constrained by the lack of large-scale, domain-specific egocentric datasets. Widely used benchmarks such as EPIC-KITCHENS~\cite{EpicKitchenDataset, EpicKitchenDataset2} and Ego4D~\cite{Ego4DDataset-Grauman2022} primarily focus on activities of daily living. Even datasets centered on procedural tool use, such as MECCANO~\cite{ragusa_MECCANO_2023} and Assembly101~\cite{assembly101}, are largely limited to toy-assembly workflows captured in controlled environments. These benchmarks focus on different tasks and collection settings. MAD focuses on individual maintenance actions on everyday mechanical and electrical devices across workshops, home garages, industrial facilities, and outdoor service sites. In practice, maintenance is performed in diverse, cluttered settings, involves fine-grained coordination among hands, tools, and parts, and frequently suffers from severe occlusions caused by close-range manipulation and changing viewpoints. These differences motivate the need for a dedicated benchmark tailored to maintenance activities.

\begin{figure}[t]
    \centering
    \begin{subfigure}[t]{0.45\linewidth}
        \centering
        \includegraphics[width=\linewidth]{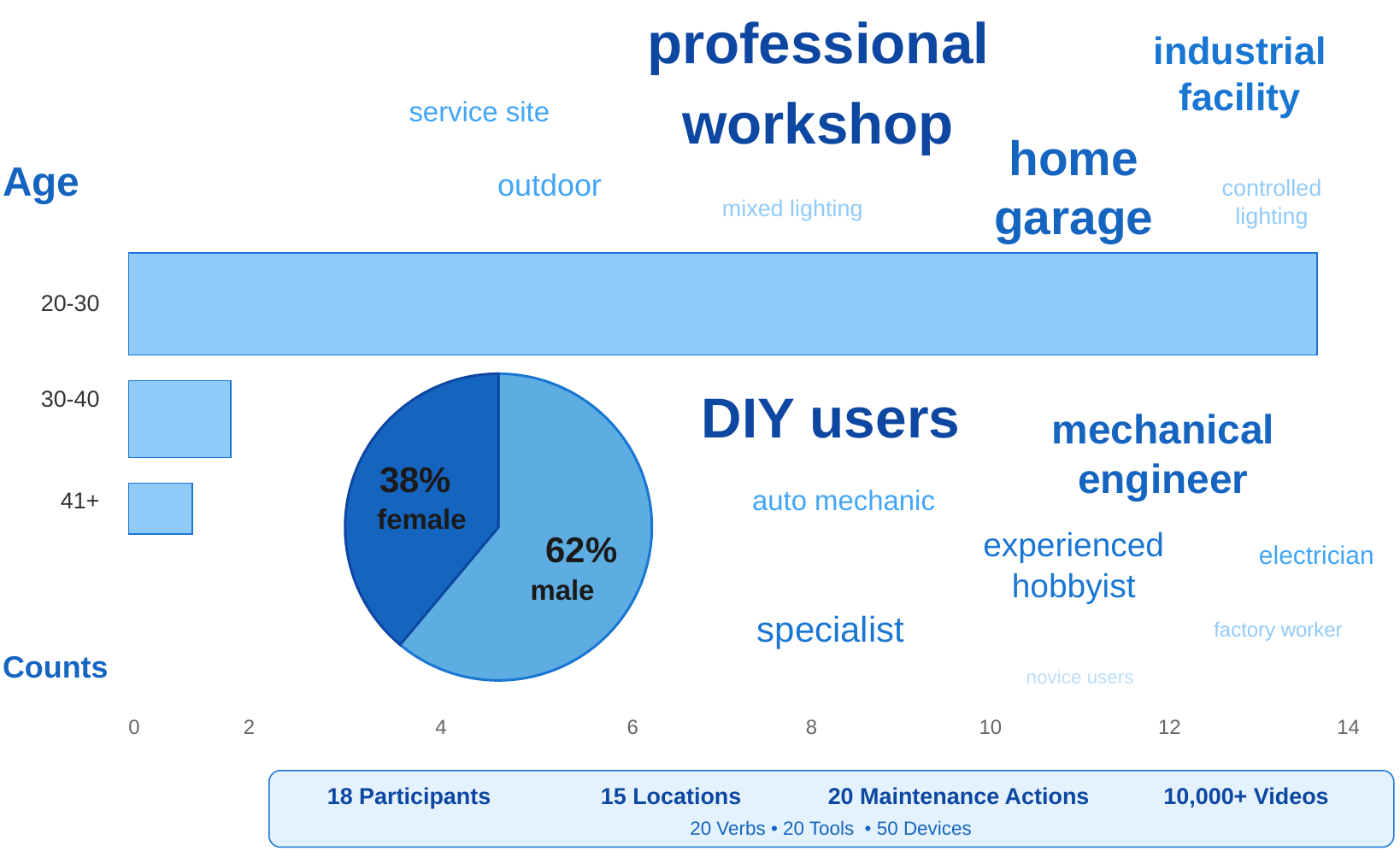}
        \caption{Participant and environment diversity}
        \label{fig:participant_diversity}
    \end{subfigure}
    \hfill
    \begin{subfigure}[t]{0.45\linewidth}
        \centering
        \includegraphics[width=\linewidth]{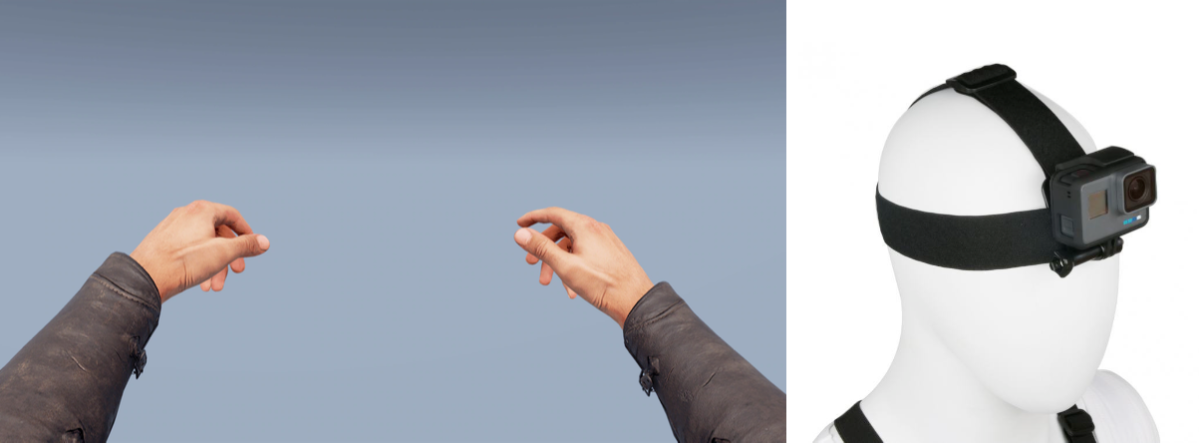}
        \caption{Head-mounted GoPro setup}
        \label{fig:gopro_setup}
        
    \end{subfigure}
    \caption{Dataset recording methodology. (a) Participant demographics, including gender distribution, age range, expertise levels, and environmental diversity across recording locations with varying lighting conditions.  (b) First-person perspective and a head-mounted GoPro camera were used for data collection.}
    \label{fig:dataset_overview}
\end{figure}

To address this gap, we introduce the Maintenance Actions Dataset (MAD), a large-scale publicly available egocentric benchmark for maintenance and do-it-yourself (DIY) settings. MAD was collected from multiple participants across various environments, ranging from professional workshops to home garages (Fig.~\ref{fig:participant_diversity}), to ensure a diverse sample. Participants recorded manual maintenance procedures on a variety of real mechanical and electrical devices and were allowed to consult publicly available DIY resources as reference material. The dataset contains more than 10,000 trimmed video clips, each 5--13 seconds long, recorded with a head-mounted GoPro (Fig.~\ref{fig:gopro_setup}). Each clip captures a well-defined single action, such as screwing, measuring, or cutting.

A central strength of MAD is its semantic richness and annotation density. Each clip is annotated with a structured quadruple consisting of \textit{verb}, \textit{tool}, \textit{device}, and \textit{hand count}, yielding a taxonomy of 20 verb classes, 20 tools, and 50 devices in the current release. In addition to clip-level labels, MAD provides dense spatial annotations for a subset of its video clips, comprising 371,638 segmentation masks for hands, active tool, and serviced device, of which 240k are accompanied by bounding boxes. These annotations were generated using a novel semi-automated pipeline based on SAM2~\cite{SAM2} with memory-based propagation and were manually verified by annotators (see Section~\ref{sec:Dataset:annotationscheme}).

We further establish benchmark tasks on MAD for detecting serviced device and active tool, entity segmentation, and action recognition. Our detection benchmark reveals complementary performance characteristics across the evaluated architectures, highlighting challenges associated with functional entity localization, object scale, and computational efficiency. 

Our main contributions are summarized as follows:
\begin{itemize}
    \item We introduce the Maintenance Actions Dataset, a large-scale egocentric dataset comprising more than 10,000 video segments recorded across various environments.
    \item We provide a structured verb--tool--device--hand-count taxonomy together with 370k segmentation masks, of which 240k are accompanied by bounding-box annotations.
    \item We present an open-source, semi-automated annotation pipeline for efficient, high-quality labeling of complex egocentric interactions.
    \item We establish benchmark evaluations for serviced-device and active-tool detection, entity segmentation, and action recognition.
\end{itemize}

The remainder of this paper is organized as follows. Section~\ref{sec:relatedwork} reviews recent datasets and methods for egocentric action recognition. Section~\ref{sec:Dataset} describes MAD and its annotation pipeline. Section~\ref{sec:benchmark} presents the benchmark settings and baseline results. Finally, Section~\ref{sec:Coclusion} concludes the paper and outlines directions for future work.


\section{Related Work}
\label{sec:relatedwork}
Egocentric or First-Person Vision (FPV) captures interactions from the user's perspective, offering a viewpoint for understanding manual activities and supporting augmented reality and procedural guidance applications. Unlike traditional gesture recognition, egocentric Hand-Object Interaction (HOI) analysis explicitly grounds actions in the environment's physical state, enabling a more context-aware interpretation of manual tasks. Although FPV offers superior alignment with user movements, it introduces unique challenges such as rapid camera motion and inconsistent lighting. Driven by these requirements, several datasets have been developed to support HOI research across various domains, as discussed in the following sections.

\subsection{Datasets}
\label{sec:relatedwork:interactiondataset}

Several egocentric vision datasets have been constructed to capture natural human behaviors from a first-person perspective~\cite{HOT3D-Prithviraj2024, GazeHOI-Jie2025}. EPIC-KITCHENS~\cite{EpicKitchenDataset, EpicKitchenDataset2} is one of the most extensive egocentric datasets, capturing $55$ hours of unscripted kitchen activities across multiple participants and environments. It contains over $39K$ annotated action segments and $454K$ object bounding boxes, making it a crucial resource for studying human-object interactions in daily activities. Ego4D~\cite{Ego4DDataset-Grauman2022} represents a step change in scale, offering $3,670$ hours of daily-life video from $931$ participants across $74$ worldwide locations, with benchmark tasks spanning episodic memory, hand-object manipulation, and activity forecasting. The H2O dataset~\cite{H2ODataset-Kown2021} provides detailed 3D annotations of hand-object interactions, including 3D hand poses and 6D object poses, and serves as a valuable benchmark for egocentric hand-object pose estimation.

Closer to our domain, several datasets target assembly and industrial-like scenarios. MECCANO~\cite{Ragusa_2021_WACV, ragusa_MECCANO_2023} is the first egocentric dataset for human-object interactions in industrial-like settings, featuring $20$ participants building a toy motorbike model with RGB, depth, and gaze modalities. It provides annotations for $61$ action classes and $20$ object classes, supporting tasks including action recognition, active object detection, and egocentric HOI detection. ENIGMA-51~\cite{ragusa2024enigma51} records guided repairs of high- and low-voltage electrical boards in an industrial laboratory. Participants use tools and instruments such as electric screwdrivers and oscilloscopes, and the dataset provides temporal and spatial annotations of hand--object interactions. ENIGMA-360~\cite{ragusa2026enigma360} extends this collection with synchronized egocentric and exocentric recordings of board repair and temporal annotations for repair steps.

IndEgo~\cite{chavan2025indego} covers industrial inspection, repair, assembly, and collaborative work. It includes recordings of both procedures and individual actions. HoloAssist~\cite{wang2023holoassist} captures multistep manipulation tasks in which a remote instructor guides a performer through a live egocentric video feed. Its tasks include routine upkeep on everyday equipment, such as replacing a printer cartridge, and its annotations describe actions, mistakes, and instructor interventions. Assembly101~\cite{assembly101} offers $4,321$ videos of participants assembling and disassembling $101$ toy vehicles, with synchronized multiview recordings (8 static + 4 egocentric cameras) and more than $100K$ coarse action segments. IndustReal~\cite{industReal2023} focuses on procedure step recognition with execution errors, featuring $27$ participants assembling a 3D-printed construction-toy car. InHARD~\cite{dallel2020inhard} further addresses human action recognition in industrial collaborative robotics, providing multi-view RGB recordings and 3D skeletal data. Unlike MAD, which captures fine-grained maintenance activities from a first-person perspective, InHARD focuses on human action understanding from external viewpoints.

Understanding hand-object interactions is fundamental to egocentric action recognition. HOT3D~\cite{HOT3D-Prithviraj2024} offers $833$ minutes of multi-view egocentric data with 3D hand poses and 6DoF object poses captured via motion capture. H2O~\cite{H2ODataset-Kown2021} and AssemblyHands~\cite{AssemblyHands-Ohkawa2023} provide detailed 3D hand pose annotations for egocentric activities, offering a valuable benchmark for egocentric hand-object pose estimation. Scaling this multi-view and pose-tracking paradigm, Ego-Exo4D~\cite{grauman2024egoexo4dunderstandingskilledhuman} captures $1,422$ hours of synchronized egocentric and exocentric video from $839$ participants performing skilled human activities, providing detailed 3D body and hand pose annotations to support advanced tasks like cross-view translation and proficiency estimation. Similarly, EgoExo-Fitness~\cite{li2024egoexofitness} provides synchronized egocentric and exocentric recordings for full-body action understanding, supporting action classification, temporal localization, and execution quality assessment. MAD, in contrast, focuses on fine-grained manual actions and the functional grounding of entities involved in maintenance activities.

Existing datasets provide complementary perspectives on daily activities, industrial operations, and procedural manipulation. MAD complements these efforts by focusing on reusable atomic maintenance actions performed on diverse everyday mechanical and electrical devices, while providing dense functional grounding of hands, active tool, and serviced device for a subset of its clips. Table~\ref{tab:dataset_comparison} summarizes the main differences between MAD and existing benchmarks.

\begin{table*}[t]
\centering
\caption{Quantitative and qualitative comparison of egocentric datasets
across task domains, sensor modalities, viewpoints, semantic and spatial
annotations, and procedural annotations.
MAD focuses on atomic maintenance actions performed on real devices,
with fine-grained functional grounding of hands, active tool,
and serviced device.}
\label{tab:dataset_comparison}

\renewcommand{\arraystretch}{1.4}
\setlength{\tabcolsep}{5pt}

\resizebox{\textwidth}{!}{
\rowcolors{2}{gray!10}{white}

\begin{tabular}{@{}llcccccccll@{}}

    \toprule
    \rowcolor{gray!30}

    \textbf{Dataset} &
    \textbf{Domain / Setting} &
    \textbf{Scale} &
    \textbf{Subjects} &
    \textbf{Modalities} &
    \textbf{View} &
    \textbf{Actions} &
    \textbf{BBs} &
    \textbf{Masks} &
    \textbf{\shortstack{Temporal\\Annotations}} &
    \textbf{\shortstack{HOI / Functional\\Grounding}} \\

    \midrule

    EPIC-KITCHENS~\cite{EpicKitchenDataset2} &
    Real kitchen &
    100\,h &
    37 &
    R, A &
    Ego &
    97V / 300N &
    454K &
    272K &
    Actions &
    Hand--object relations \\

    Ego-Exo4D~\cite{grauman2024egoexo4dunderstandingskilledhuman} &
    Real skilled activities &
    1,422\,h &
    839 &
    R, G, A &
    Both &
    689 &
    NR &
    2.2M &
    \shortstack[l]{Actions,\\procedures} &
    \shortstack[l]{Object masks,\\hand poses} \\

    Ego4D~\cite{Ego4DDataset-Grauman2022} &
    Real daily life &
    3,670\,h &
    931 &
    R, G$^{*}$, A$^{*}$ &
    Ego &
    3,000+ &
    NR &
    NR &
    \shortstack[l]{Actions,\\steps} &
    Hand--object \\

    MECCANO~\cite{ragusa_MECCANO_2023} &
    Toy assembly &
    20 videos &
    20 &
    R, D, G &
    Ego &
    61 &
    74K &
    --- &
    Actions &
    \shortstack[l]{Active objects,\\HOI relations} \\

    Assembly101~\cite{assembly101} &
    Toy assembly &
    4,321 videos &
    53 &
    R &
    Both &
    1,380 &
    --- &
    --- &
    \shortstack[l]{Actions,\\procedures} &
    Hand poses \\

    IndustReal~\cite{industReal2023} &
    Toy procedure &
    84 videos &
    27 &
    R, D, G &
    Ego &
    13 &
    NR &
    --- &
    \shortstack[l]{Steps,\\states} &
    \shortstack[l]{Part states,\\hand poses} \\

    EgoHOS~\cite{EgoHOS-Lingzhi2022} &
    General HOI &
    11K images &
    300+ &
    R &
    Ego &
    --- &
    --- &
    11K &
    --- &
    Hand--object masks \\

    HOT3D~\cite{HOT3D-Prithviraj2024} &
    Controlled manipulation &
    833\,min &
    19 &
    R, G$^{*}$ &
    Ego &
    --- &
    NR &
    NR &
    --- &
    Hand--object poses \\

    ENIGMA-51~\cite{ragusa2024enigma51} &
    \shortstack[l]{Real industrial\\board repair} &
    22\,h &
    19 &
    R &
    Ego &
    4 HOI verbs &
    332K &
    326K &
    \shortstack[l]{Actions,\\procedures} &
    \shortstack[l]{Active objects,\\HOI relations} \\

    ENIGMA-360~\cite{ragusa2026enigma360} &
    \shortstack[l]{Real industrial\\board repair} &
    180 pairs &
    33 &
    R &
    Both &
    68 &
    332K &
    1.63M &
    \shortstack[l]{Actions,\\procedures} &
    Hand--object \\

    IndEgo~\cite{chavan2025indego} &
    Real industrial work &
    4,552 videos &
    20 &
    R, G, A &
    Both &
    100 &
    --- &
    --- &
    \shortstack[l]{Actions,\\procedures} &
    Hand poses \\

    HoloAssist~\cite{wang2023holoassist} &
    Real guided manipulation &
    166\,h &
    222 &
    R, D, G, A &
    Ego &
    \shortstack{414 coarse\\1,887 fine} &
    --- &
    --- &
    \shortstack[l]{Actions,\\procedures} &
    Hand poses \\

    \midrule
    \rowcolor{gray!20}

    \textbf{MAD} &
    \textbf{\shortstack[l]{Maintenance/DIY}} &
    \textbf{10K+ clips} &
    \textbf{18} &
    \textbf{R} &
    \textbf{Ego} &
    \textbf{20V / 20T / 50 Dev} &
    \textbf{240K+} &
    \textbf{370K+} &
    \textbf{Atomic actions} &
    \textbf{\shortstack[l]{Hand--Tool--Device\\functional grounding}} \\

    \bottomrule

\end{tabular}
}

\vspace{3pt}

\begin{minipage}{\textwidth}
\footnotesize
\textbf{Abbreviations:}
R: RGB;
D: Depth;
Dev: Device;
T: Tools;
G: Gaze;
A: Audio;
V: Verbs;
N: Nouns;
BBs: Bounding boxes;
HOI: Human--object interaction;
Both: Egocentric and exocentric.
---: Not provided or not reported as a dedicated feature;
NR: Not verified or numerical count unavailable;
$^{*}$: Available for a subset or specialized benchmark.
\end{minipage}

\end{table*}
\subsection{Action Recognition in Egocentric Vision}
\label{sec:relatedwrok:actionrecognition}

Action recognition from egocentric perspectives is essential for understanding human-object interactions, hand motions, and other nuanced actions in applications ranging from augmented reality and robotics to sign language recognition and human-computer interaction~\cite{garcia2018first,atamni2023hand}. Approaches in this domain predominantly leverage three fundamental techniques: object-based and hand-pose methods, motion-based analyses, and multi-stream frameworks, each offering unique insights for capturing complex actions in first-person videos.

Hand pose estimation, which identifies hand movement, pose, and scene objects, is vital for understanding actions from an egocentric viewpoint and has been used in diverse fields~\cite{PoseEstimationSurvey-Zhou2023,LearningHapticBasedRobotics-Azulay2023}. Many studies have demonstrated the importance of accurate hand pose information in enhancing action recognition in egocentric videos~\cite{2DObjectHandPose-Mucha2023,InMyPerspictive-Mucha2024}. This focus is further enhanced by the introduction of specialized datasets, such as the First-Person Hand Action (FPHA) dataset~\cite{garcia2018first} and the AssemblyHands dataset~\cite{AssemblyHands-Ohkawa2023}.

Temporal modeling is fundamental to video understanding, as actions are defined by how visual content evolves over time. Early deep learning approaches captured motion through two-stream architectures~\cite{simonyan2014two} that separately process RGB frames and precomputed optical flow~\cite{OpticalFlowGuided-Sun2018}. SlowFast networks~\cite{SlowFastNetwork-Feichtenhofer2018} advanced this paradigm by processing video at dual temporal resolutions through parallel pathways. The transformer revolution brought attention-based temporal modeling: TimeSformer~\cite{TimeSformer-FAIR2021} introduced divided space-time attention, while ViViT~\cite{vivit2021} explored factorized spatiotemporal attention patterns. In addition to conventional action recognition, recent studies ~\cite{wu2023slotdiffusion, wang2025tivdiffusion, akkerman2025interdyn, zhou2026fdsm} have explored diffusion-based frameworks for object-centric video modeling, emphasizing object-level representations, motion dynamics, and spatiotemporal consistency. These approaches provide a complementary perspective on video understanding, particularly in scenarios where the semantics of an action depend on the evolving interactions between individual entities, as is the case in maintenance activities.

Multi-stream approaches integrate information from multiple modalities, such as RGB, optical flow, and occasionally depth or audio, to improve recognition accuracy by leveraging complementary data~\cite{MTV-Yan2022}. Two-Stream Convolutional Network, which separately processes RGB frames and optical flow before combining results, has become foundational for these models, as has temporal segment network, which segments videos and aggregates predictions~\cite{simonyan2014two, TSN-Wang2016}. Recent work has shifted toward unified multimodal architectures. Omnivore~\cite{Girdhar_2022_CVPR} demonstrated that a single transformer model can excel at classifying images, videos, and single-view 3D data using identical parameters, achieving 84.1\% on Kinetics~\cite{kinetics2017} while enabling cross-modal generalization. InternVideo2~\cite{intenvideo2024} unifies masked reconstruction, cross-modal contrastive learning, and next-token prediction, achieving state-of-the-art across 60+ video and audio benchmarks. For streaming applications, StreamFormer~\cite{Yan_2025_ICCV} incorporates causal temporal attention into vision transformers, enabling efficient frame-by-frame processing while supporting diverse spatiotemporal tasks through multitask visual-language alignment. Beyond architectural advances, recent studies have explored data-efficient learning and generalization in action recognition. In particular, Han~\etal~\cite{machine2026objectvideoprediction} introduced
a mask-guided spatiotemporal diffusion framework for
object-centric video prediction, focusing on spatial
fidelity and temporal consistency of object dynamics. Cross-view learning approaches, such as CVAR~\cite{truong2025crossview}, investigate knowledge transfer from exocentric to egocentric video representations. In the broader action recognition literature, informative sample selection~\cite{tu2025informative} and zero-shot skeleton-based recognition~\cite{zhou2026fdsm} address the challenges of limited training annotations and unseen action categories, respectively. Complementary to these directions, compositional action recognition~\cite{li2024c2c} investigates generalization to previously unseen combinations of familiar semantic components. This perspective is particularly relevant to MAD, where familiar maintenance actions and tools may occur in different combinations with serviced device.



\section{The Maintenance Actions Dataset}
\label{sec:Dataset}

Maintenance is a critical stage in the life cycle of many mechanical and electrical devices, including household appliances, automotive components, industrial machinery, and consumer electronics. However, automating maintenance tasks—which typically consist of sequences of manual actions—remains challenging due to the lack of large-scale, expert-annotated datasets that capture the complexity and variability of real-world maintenance scenarios. Collecting and annotating such data is both time-consuming and expensive, as it requires domain expertise, engineering support, detailed procedural guidance, and substantial annotation effort, making fully automated dataset construction difficult.

A maintenance action is a single, goal-oriented manual action performed on an everyday device to effect a specific change in state. A maintenance action is defined by a functional dependency between three entities: the manipulator (hand), the instrument (active tool), and the target (serviced device). A maintenance action is a single, goal-oriented manual action performed on an everyday device to achieve a specific change in its state. It involves the interaction between the manipulator (hands), the target (serviced device), and, when applicable, the instrument (active tool). Formally, we define a maintenance action as a mapping from a trimmed video segment to a structured semantic space.

As a first step toward addressing this challenge, we introduce the {\em Maintenance Actions Dataset} (MAD), a trimmed egocentric video dataset that captures manual actions commonly performed across a broad range of maintenance tasks. MAD is organized as a collection of trimmed video segments, each containing exactly one action, rather than full maintenance workflows. Isolating individual actions aims to promote generalization and reduce context-specific overfitting. This design is particularly important because maintenance procedures rarely follow a single fixed sequence; the same objective can often be achieved through multiple valid action orders. MAD provides a basis for studying action representations independently of fixed repair sequences by isolating individual maintenance actions from complete procedures or workflows. Its compositional structure further enables the evaluation of familiar actions and tools under previously unseen combinations with the serviced device.

In this section, we describe the data collection process and recording setup used to build MAD, followed by the annotation scheme employed to generate bounding boxes and segmentation masks. The proposed annotation framework is general and can be applied to a wide variety of object categories. The framework is designed to accelerate the annotation of future large-scale datasets. The dataset and annotation scheme are publicly available at \href{https://deep-vision-lab.github.io/MAD/}{https://deep-vision-lab.github.io/MAD/}.

\begin{table}[ht!]
    \centering
     \caption{Environmental diversity in MAD. Each environment category comprises multiple distinct recording locations. The reported statistics correspond to the dataset version described in this study.}
    \label{tab:environment_diversity}
    \begin{tabular}{lcc}
        \toprule
        Environment & Locations & Lighting \\
        \midrule
        Professional Workshop & 5 & Controlled artificial \\
        Home Garage/DIY & 4 & Mixed natural/artificial  \\
        Industrial Facility & 3 & Variable industrial  \\
        Outdoor Service Site & 3 & Natural (variable)  \\
    
        \bottomrule
    \end{tabular}

\end{table}

\begin{figure*}[ht!]
    \centering
    \includegraphics[width=0.9\linewidth, keepaspectratio]{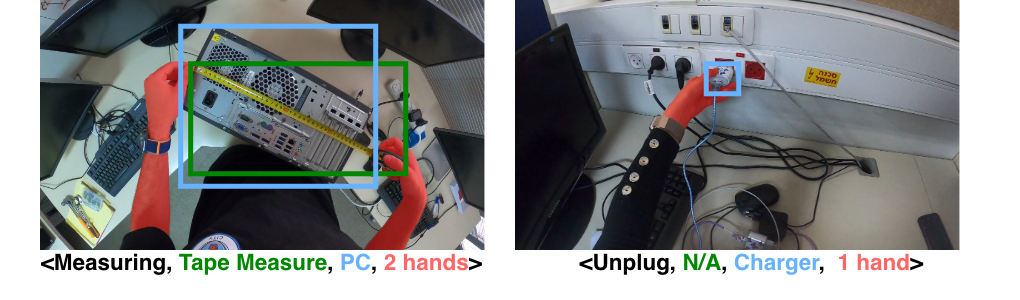}
    \caption{Examples of fine-grained annotations in MAD.} 
    \label{fig:fineGrained}
\end{figure*}

\subsection{Data Collection}
\label{subsec:Dataset:datacollection}

We recorded more than $10,000$ trimmed video segments capturing maintenance actions on multiple devices. The videos were recorded using a head-mounted GoPro camera with an adjustable mount, enabling precise control of the viewpoint to accommodate environmental variations. The camera was configured to capture wide-field-of-view Full HD ($1920 \times 1080$) footage at $30$~{\em fps}. The data collection process was designed so that only one person was present on-site during each recording session, allowing us to capture clear, isolated first-person activities without interference or occlusion from bystanders. Each video segment is 5–13 seconds long, depending on the task's complexity, and captures a single maintenance action involving manual interaction with hands and/or tools. 

We recruited 18 participants from diverse backgrounds, including professionals, experienced DIYers, and novice DIYers. Participants were instructed to perform maintenance actions as naturally as possible, following their usual work routines without scripted behaviors or artificial constraints. To promote broad device coverage and realistic task selection, participants were encouraged to consult community-driven DIY resources, such as iFixit~\footnote{\url{https://www.ifixit.com}} and Repair Wiki~\footnote{\url{https://repair.wiki/}}, when choosing maintenance procedures. Data were collected across various environments spanning four types of environments, summarized in Table~\ref{tab:environment_diversity}: (1) professional workshops, such as electronics repair laboratories; (2) home garages and DIY settings, where participants, recorded maintenance actions in their homes or personal workspaces; (3) industrial facilities, such as equipment maintenance areas; and (4) outdoor sites, including utility installations.

\begin{figure}[t!]
    \centering
    
    \begin{subfigure}{\linewidth}
        \centering
        \includegraphics[height=0.2\textheight, keepaspectratio]{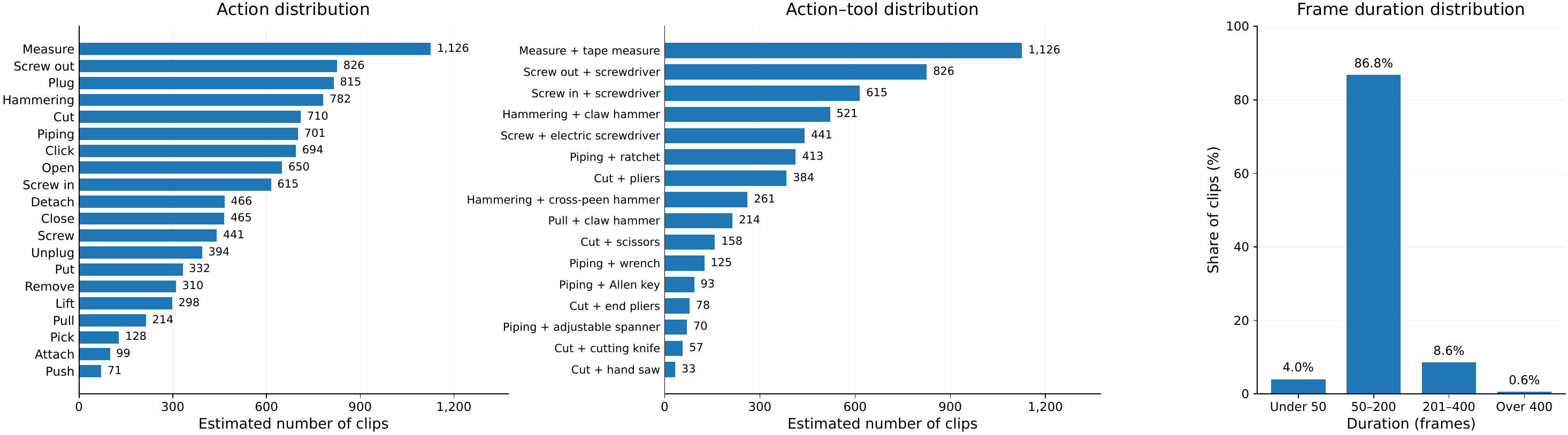}
        \label{fig:stack3_a}
    \end{subfigure}

    \begin{subfigure}{\linewidth}
        \centering
        \includegraphics[height=0.2\textheight, keepaspectratio]{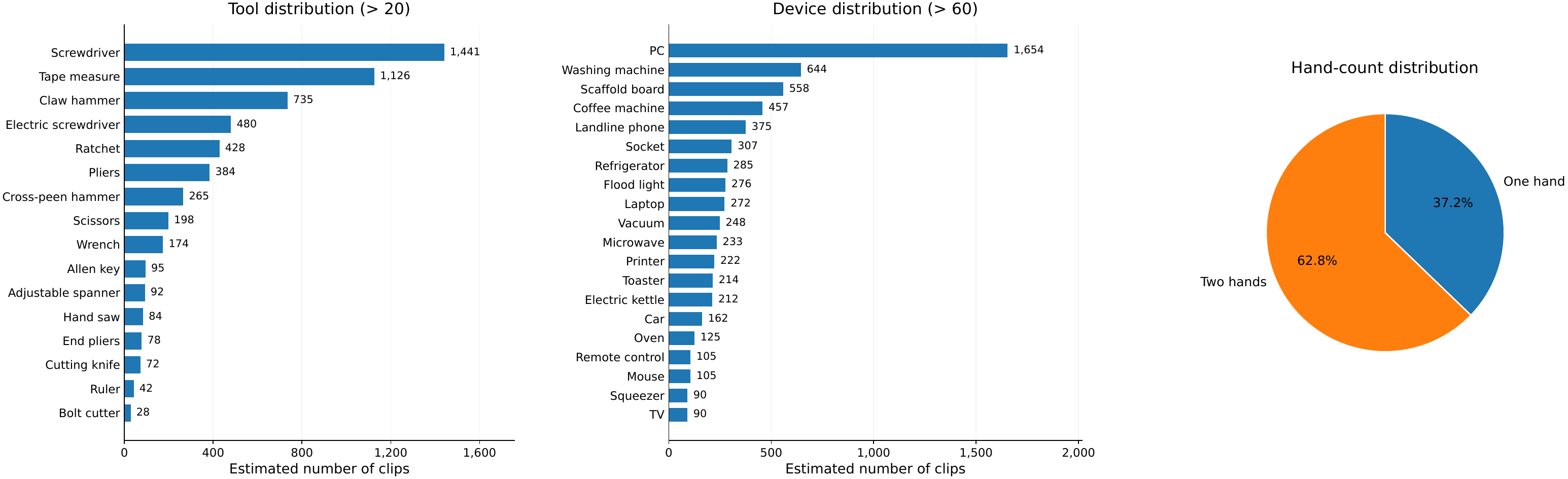}
        \label{fig:stack3_b}
    \end{subfigure}

    \caption{Statistical overview of MAD. The top row shows the distributions of maintenance actions, action–tool compositions, and video durations in frames. The bottom row presents the distributions of tools, serviced devices, and the proportions of one- and two-handed actions. For readability, only tool and device categories with more than 20 and 60 clips, respectively, are displayed. The complete category vocabulary and detailed dataset statistics are available on the MAD website.}
    \label{fig:CategoryToAction}
\end{figure}

MAD provides compositional annotations that capture the action, the instrument used to perform the action, the serviced device, and the number of hands involved. Each video segment is assigned a structured label as formalized in Eq.\ref{eq:ActionLabel}.

\begin{equation}
\texttt{<Verb> - <Tool> - <Device> - <Hand Count>}
\label{eq:ActionLabel}
\end{equation}

The verb vocabulary contains 20 categories, as reported in Table~\ref{tab:action_taxonomy}. The tool vocabulary comprises 20 classes covering a wide range of tools (e.g., screwdrivers, wrenches, and ratchets). The device vocabulary comprises approximately 50 classes, primarily household appliances. This labeling scheme supports several desirable properties:

\begin{itemize}[]
    \item \textit{Multilevel learning}: Models can capture general action patterns shared across tools, specialized tool--action relationships, and component-specific procedures.
    \item \textit{Compositional reasoning}: The structured labeling scheme enables the study of action recognition under novel combinations of familiar semantic components.
    \item \textit{Transfer learning}: MAD enables the investigation of whether learned verb representations transfer to new domains with different object vocabularies.
\end{itemize}

Figure~\ref{fig:fineGrained} illustrates this fine-grained annotation scheme using two representative examples: \textit{measuring}, a tool-mediated action, and \textit{unplugging}, a hand-only action. We also observe a consistent physical regularity across the dataset: simple interactions such as \textit{clicking} are often performed with one hand, whereas more constructive or force-intensive actions, such as \textit{cutting} and \textit{attaching}, typically require both hands. Accordingly, the number of hands involved provides a strong contextual prior for narrowing the set of plausible actions.

\begin{table*}[t]
    \centering
    \caption{Taxonomy of the 20 maintenance actions (verbs) defined in MAD. {\em Piping} denotes a circular or semicircular movement of the hand and forearm, typically using a wrench or ratchet, whereas {\em screwing} primarily involves wrist rotation.}
    \label{tab:action_taxonomy}
    \begin{tabular*}{\textwidth}{@{\extracolsep{\fill}}lllllll@{\extracolsep{\fill}}}
    \toprule
    \multicolumn{5}{c}{\textbf{Maintenance Actions Vocabulary}} \\
    \midrule
    Screw in   & Lift    & Close       & Hammering     & Push   \\
    Screw out  & Detach  & Cover       & Open          & Put    \\
    Plug       & Click   & Measuring   & Unplug        & Screw  \\
    Attach     & Piping  & Cut         & Remove        & Pull   \\
    \bottomrule
    \end{tabular*}
    
\end{table*}

\begin{figure}[t]
    \centering

    \begin{minipage}[t]{0.32\textwidth}
        \centering
        \includegraphics[width=\linewidth]{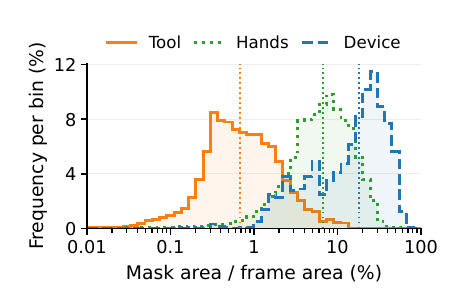}
        {\footnotesize (a) Relative mask area}
    \end{minipage}\hfill
    \begin{minipage}[t]{0.32\textwidth}
        \centering
        \includegraphics[width=\linewidth]{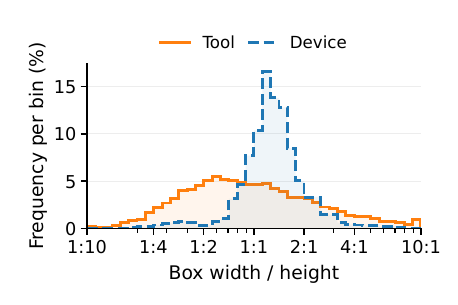}
        {\footnotesize (b) Aspect ratio}
    \end{minipage}\hfill
    \begin{minipage}[t]{0.32\textwidth}
        \centering
        \includegraphics[width=\linewidth]{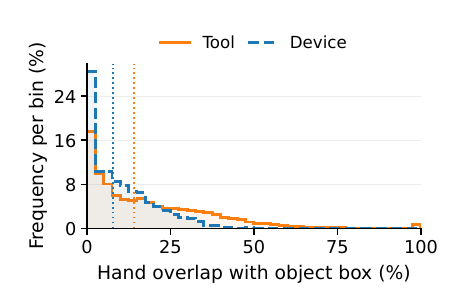}
        {\footnotesize (c) Hand overlap}
    \end{minipage}


    \begin{minipage}[t]{0.32\textwidth}
        \centering
        \includegraphics[width=\linewidth]{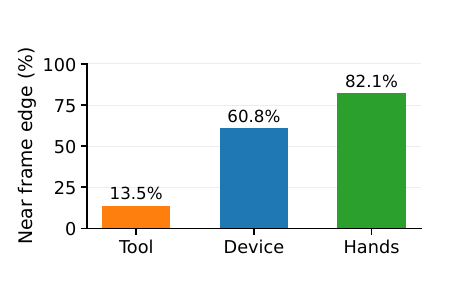}
        {\footnotesize (d) Frame-edge proximity}
    \end{minipage}\hfill
    \begin{minipage}[t]{0.32\textwidth}
        \centering
        \includegraphics[width=\linewidth]{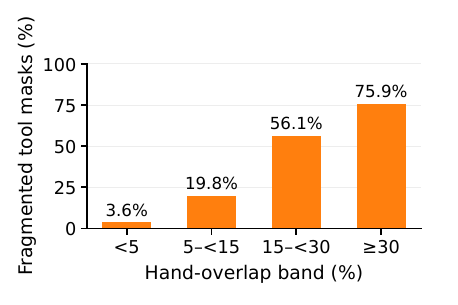}
        {\footnotesize (e) Tool-mask fragmentation}
    \end{minipage}\hfill
    \begin{minipage}[t]{0.32\textwidth}
        \centering
        \includegraphics[width=\linewidth]{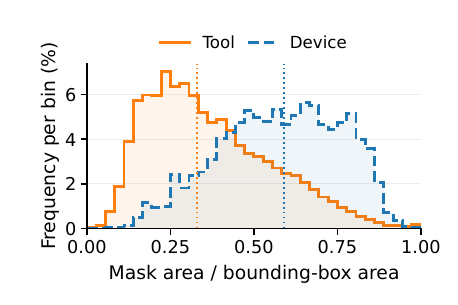}
        {\footnotesize (f) Bounding-box fill}
    \end{minipage}

    \caption{Visual and geometric characteristics of the densely annotated subset of MAD. Vertical dotted lines indicate medians in (a), (c), and (f). Hand overlap serves as a geometric proxy for occlusion.}
    \label{fig:visual_characteristics}
\end{figure}

To enable a systematic analysis of action variability and its underlying relationship to tool usage and hand interaction, the dataset is partitioned into two high-level semantic categories: (1) \textit{tool-based actions}, which encompass manipulations performed with the aid of an external instrument (e.g., \textit{screwing}); and (2) \textit{hand-based actions}, which comprise manipulations executed solely through direct hand contact, without any auxiliary tool (e.g., \textit{detach} or \textit{plug}). 

Figure~\ref{fig:CategoryToAction} illustrates this organizational structure alongside the corresponding distributions of tools and devices. Notably, the figure underscores the nuanced interplay between action categories and alternative tool selections, demonstrating that a given action may be performed with distinct yet functionally equivalent instruments — for instance, substituting a wrench for an Allen key in a piping-related task. Such inter-tool variability poses a non-trivial challenge for action recognition models, requiring disambiguation of actions based on subtle differences in hand–tool interactions rather than relying solely on tool identity.

\textbf{Dataset characterization.}
The geometry of maintenance interactions poses challenges for detecting and localizing the active tool and serviced device (Fig.~\ref{fig:visual_characteristics}). serviced device have a median visible area about $26 \times$ larger than that of an active tool, so models need to localize entities at vastly different scales in the same scene. Tools have wider aspect ratios and occupy a smaller fraction of their bounding boxes. As a result, bounding-box localization alone provides only a coarse view of the active tool; MAD uses pixel-level annotations for this purpose. These entities are also constrained differently: serviced device often reach image boundaries, whereas active tool exhibit greater overlap with hands (the proportion of fragmented tool mask increases from 3.6\% to 75.9\% between the lowest and highest hand-overlap levels). This highlights the difficulty of maintaining spatial coherence of manipulated objects during close-range maintenance actions.


\subsection{Annotation Scheme}
\label{sec:Dataset:annotationscheme}

\begin{figure}[ht]
    \centering
    \begin{tabular}{l@{\hskip 1pt}r}
         \includegraphics[width=\linewidth]{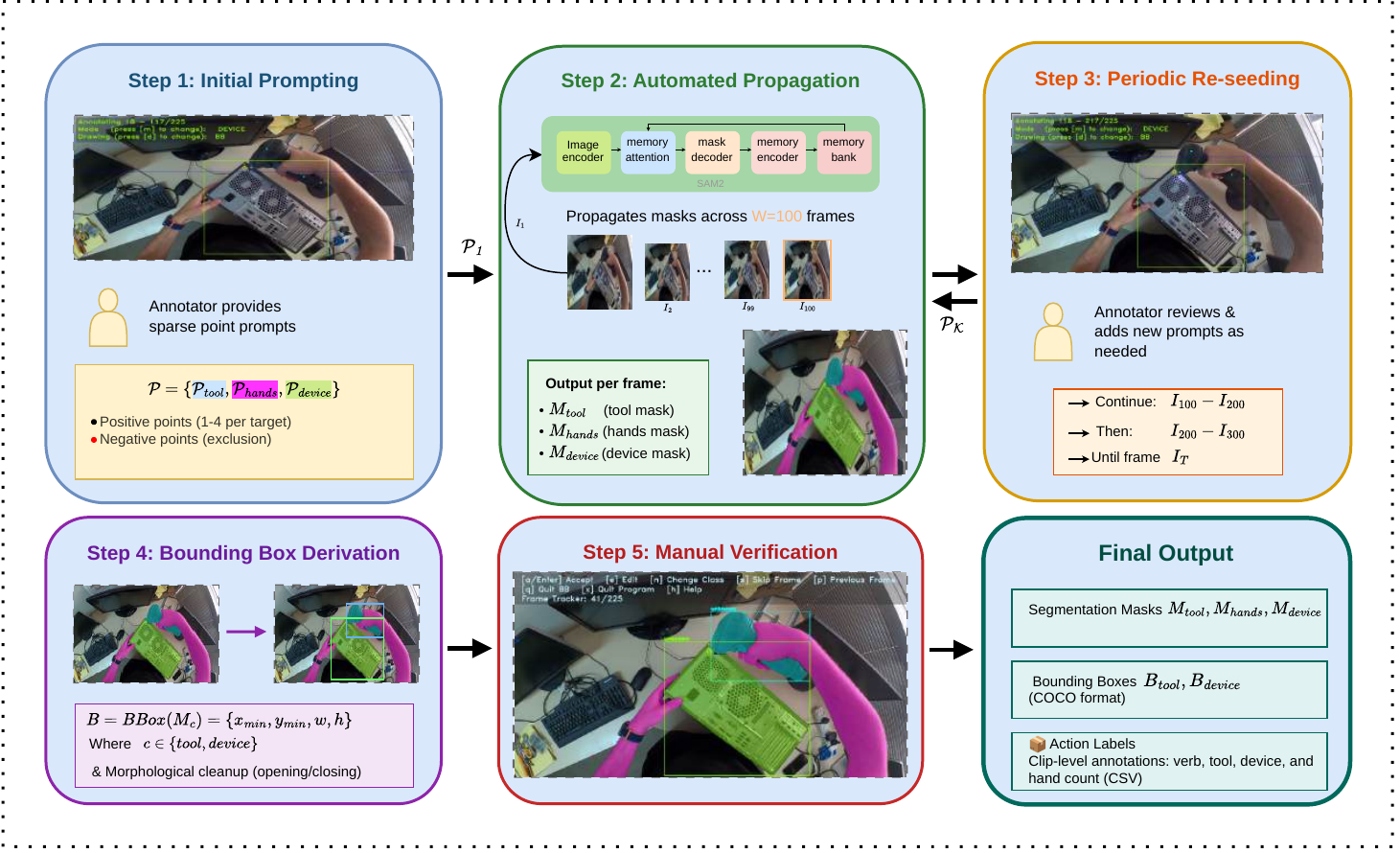} \\
    \end{tabular}
    \caption{
    Overview of the semi-automated annotation pipeline integrating SAM2~\cite{SAM2} with human-in-the-loop quality control. The pipeline consists of five stages: (1) sparse point prompts on the initial frame; (2) mask propagation across 100-frame windows; (3) periodic re-seeding to mitigate temporal drift; (4) morphological post-processing to derive bounding boxes; and (5) a manual verification pass to ensure annotation accuracy.
    }
    \label{fig:annotationpipeline}
\end{figure}

Manually annotating datasets, particularly video datasets, remains expensive and time-consuming. Prior work estimates that annotation accounts for 50--80\% of project budgets, and that human expertise is still indispensable, especially for edge cases where full automation fails~\cite{Sambasivan2021EveryoneWT}. To mitigate this cost, we introduce and release a semi-automated annotation pipeline\footnote{https://github.com/Deep-Vision-Lab/annotation-scheme} tailored to complex egocentric interactions. Our pipeline builds on the SAM2 architecture~\cite{SAM2} with a human-in-the-loop verification protocol and focuses on three core entities: \emph{active tool}, \emph{hands}, and the \emph{serviced device}, to produce both pixel-accurate masks and bounding boxes. Rather than labeling each frame independently, we exploit temporal propagation initialized from sparse point prompts or bounding boxes in the first frame. To reduce drift and remain robust to occlusions, we perform \emph{periodic re-seeding} every 100 frames: annotators provide a small number of corrective prompts to refresh the model's memory. After automated propagation, a manual verification pass enables frame-by-frame review and one-click corrective segmentation in a dedicated UI (Fig.~\ref{fig:annotationpipeline}). The pipeline supports an arbitrary number of object instances per video and generalizes to both egocentric and exocentric views. We release the tool as open source to facilitate rapid, high-quality video annotation for future datasets. We next describe the pipeline in detail.
 
For each raw action video in MAD $\mathcal{V}=\{I_1, I_2, \dots, I_T\}$, the annotator is presented with the first frame $I_1$ and provides sparse \emph{point prompts} for each of the three targets: $ \mathcal{P}=\{\mathcal{P}_{\text{tool}},\,\mathcal{P}_{\text{hands}},\,\mathcal{P}_{\text{device}}\}$.  Each $\mathcal{P}$ comprises a small set of positive/negative points and/or bounding-box coordinates, which initializes the SAM2 memory. The model then predicts masks for the subsequent window of $W=100$ frames (i.e., $I_1$ through $I_{100}$ ). At frame $I_{100}$, the annotator updates the prompts when necessary (e.g., by adding one or two corrective points), and SAM2 continues propagation over the next window $I_{100}$
to $I_{200}$. This \emph{periodic re-seeding} procedure repeats until the end of the video.
 
Empirically, a fixed window of $W=100$ frames provides a favorable trade-off between annotation efficiency and tracking stability. Longer windows reduce manual effort but are more prone to drift under occlusions, whereas shorter windows improve accuracy at the cost of substantially more user interaction. Since MAD videos typically span 150--400 frames (5--13 seconds at 30 fps), this setting requires at most four re-seeding steps per sequence. Re-seeding refreshes the memory keys, stabilizes object identities, and limits error accumulation over time. The propagation window size is a configurable hyperparameter that can be adjusted according to the complexity, motion dynamics, and duration of the annotated videos. 

\begin{figure}[t!]
    \centering
    \begin{minipage}[c]{0.45\textwidth} 
        \centering
        \includegraphics[width=0.38\linewidth, height=0.28\linewidth]{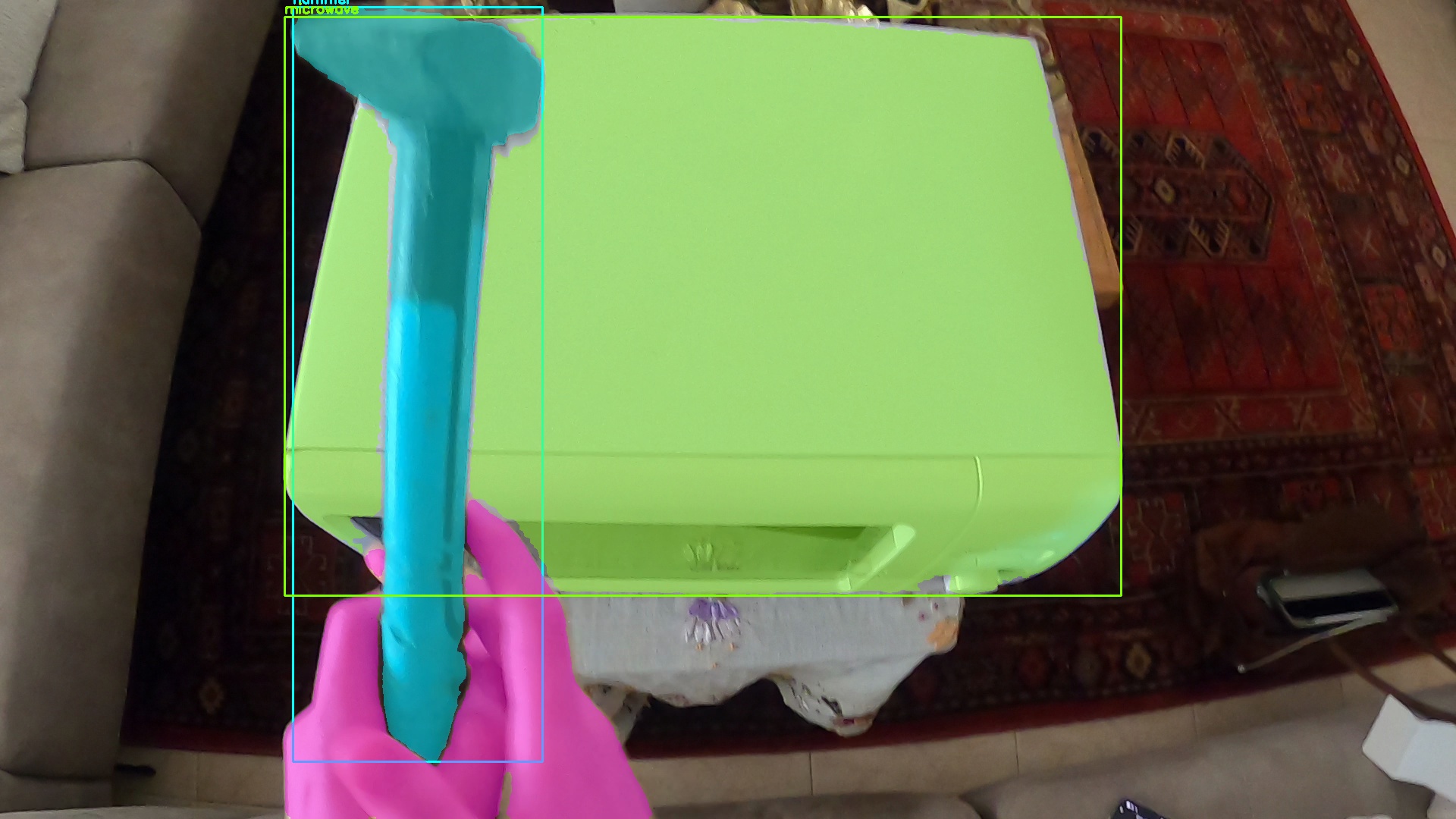}
        \includegraphics[width=0.38\linewidth, height=0.28\linewidth]{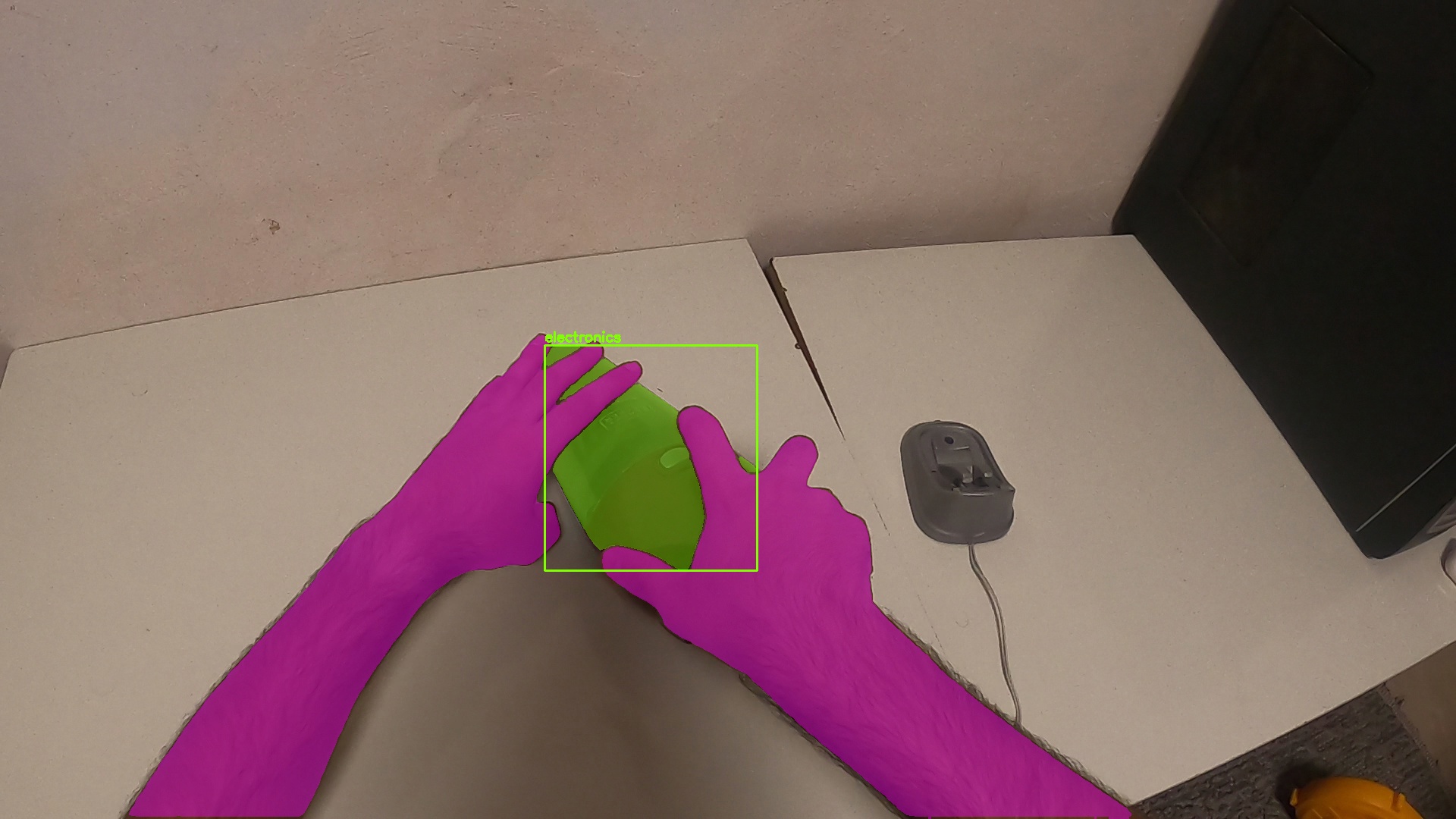}
        \\[2pt] 
        \includegraphics[width=0.38\linewidth, height=0.28\linewidth]{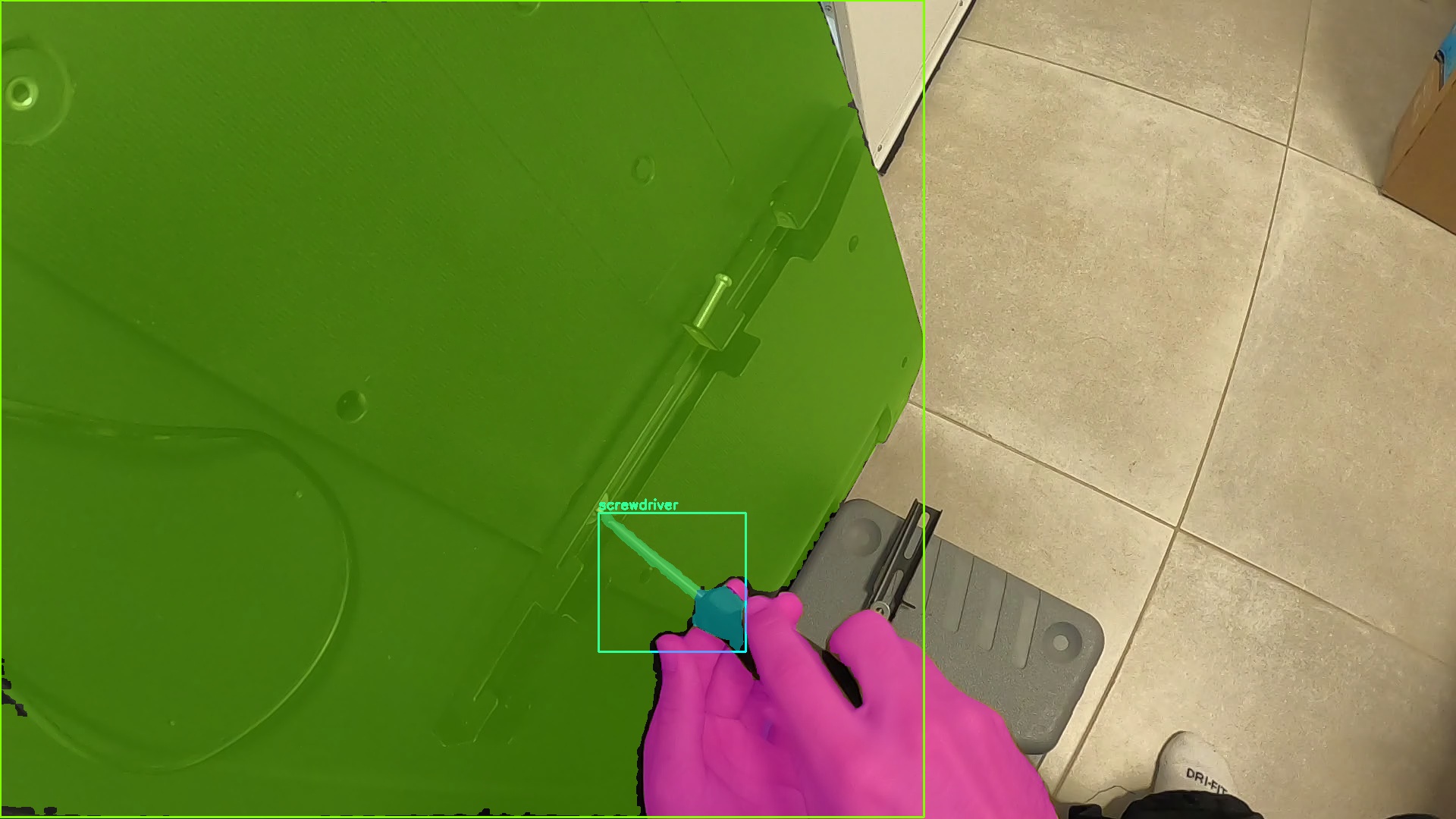}
        \includegraphics[width=0.38\linewidth, height=0.28\linewidth]{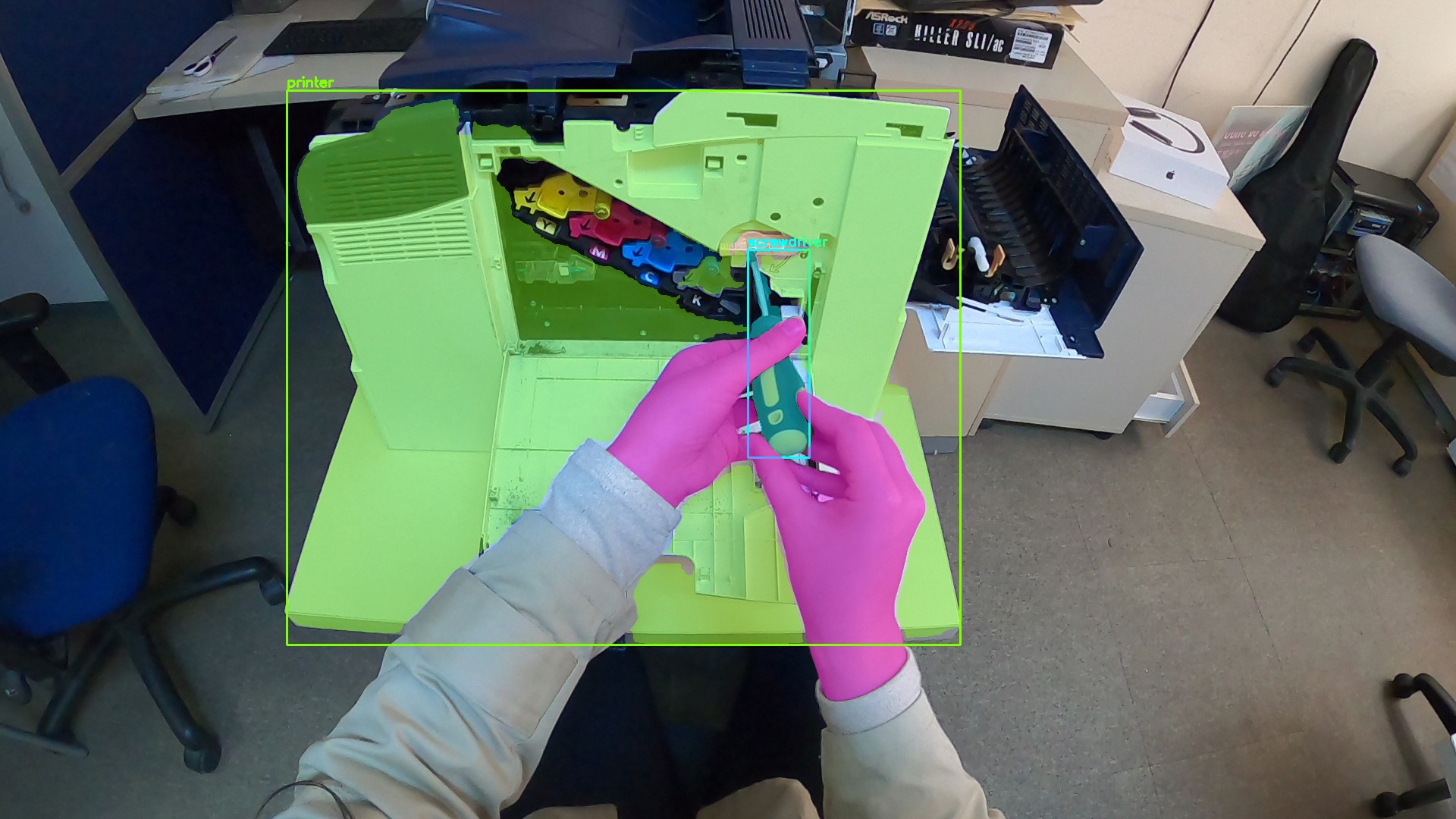}
        
        \vspace{2pt}
        \small{(a) Mask propagation quality}
    \end{minipage}
    \begin{minipage}[c]{0.52\textwidth} 
        \centering
        \includegraphics[width=1\linewidth]{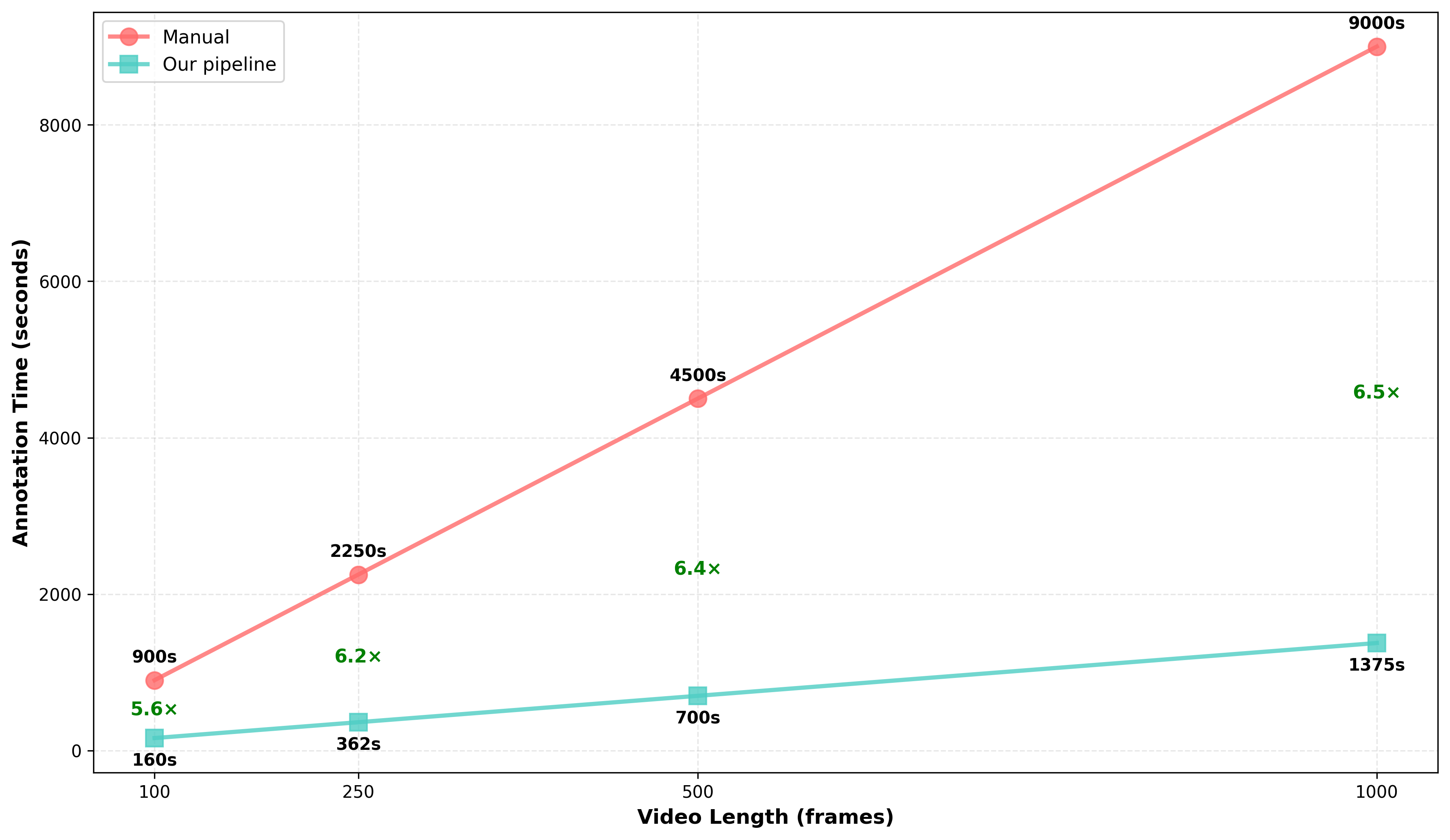}
        
        \vspace{2pt}
        \small{(b) Annotation time analysis}
    \end{minipage}

    \caption{
    Evaluation of the annotation pipeline. (a) Representative success cases (top) in which no manual correction is required, and failure cases (bottom) caused by occlusion or motion blur, necessitating corrective re-seeding to restore accurate segmentation. (b) Annotation time efficiency as a function of dataset duration.
    }
    \label{fig:pipeline_evaluation}
\end{figure}

SAM2 produces per-pixel masks $\mathcal{M}_{\text{tool}},\,\mathcal{M}_{\text{hands}},\,\mathcal{M}_{\text{device}}$ for every frame. We convert each mask into an axis-aligned bounding box by computing its tight enclosing rectangle. To reduce temporal jitter caused by minor mask variations, we apply a lightweight morphological cleanup prior to box extraction. We export bounding boxes for the tool and device, while hands are exported as masks (with optional boxes when required by downstream models).

Upon completion of mask propagation across all frames, a {\em manual verification pass} is conducted to ensure that the pixel-level masks and their derived bounding boxes — encompassing tools, hands, and devices — are accurate, spatially consistent, and suitable for research purposes, including both model training and evaluation. This review is performed within a purpose-built annotation interface that supports frame-by-frame inspection and enables on-the-fly corrections via one-click point-prompt re-seeding on any flagged frame.

We denote the annotated video and classes as
$$
\mathcal{V}=\{I_1, I_2, \dots, I_T\},\qquad
\mathcal{C}=\{\texttt{tool},\,\texttt{hand},\,\texttt{device}\}.
$$
The pipeline provides masks for each class \(c\in\mathcal{C}\) at every frame \(t\):
$$
\mathbf{M}_t=\{M_t^{(c)}\mid c\in\mathcal{C}\},\qquad
B_t^{(c)}=\operatorname{BBox}\!\bigl(M_t^{(c)}\bigr).
$$
Bounding boxes are the tight axis-aligned rectangles computed from masks:
$$
\operatorname{BBox}(M)=\bigl[x_{\min}(M),\,y_{\min}(M),\,w(M),\,h(M)\bigr].
$$
Annotators traverse frames in order $t=1,\dots, T$. The UI visualizes $I_t$ with overlaid $\mathbf{M}_t$ and $B_t^{(c)}$. If a mask or bounding box is incorrect (over/under-segmentation, drift), the annotator selects the affected class \(c\) and issues minimal \emph{point prompts} on this frame only:
$$
\mathcal{P}_t^{(c)}=\{p_i^+\}_{i=1}^{m}\ \cup\ \{p_j^-\}_{j=1}^{n},\qquad m,n\ \text{are small (1--3 typical)}.
$$
A single-frame re-segmentation is executed (no temporal propagation, memory cleared) to obtain a corrected mask:
$$
\widetilde{M}_t^{(c)}=\mathrm{SAM2}\bigl(I_t,\ \mathcal{P}_t^{(c)};\ \mathrm{memory}=\varnothing\bigr),\qquad
\widetilde{B}_t^{(c)}=\operatorname{BBox}\!\bigl(\widetilde{M}_t^{(c)}\bigr).
$$
The newly predicted \(\widetilde{M}_t^{(c)}\) is displayed immediately for visual confirmation. The annotator decides:
$$
a_t^{(c)}=\mathrm{Accept}\bigl(\widetilde{M}_t^{(c)}\bigr)\in\{0,1\}.
$$
If \(a_t^{(c)}=1\), we commit the fix:
$$
M_t^{(c)}\leftarrow\widetilde{M}_t^{(c)},\qquad B_t^{(c)}\leftarrow\widetilde{B}_t^{(c)}.
$$
If \(a_t^{(c)}=0\), the annotator may add or adjust prompts and re-run the single-frame segmentation or skip the frame. 
We export a single COCO-style JSON with \(\texttt{segmentation}\) masks in run-length encoding (RLE) format, and \(\texttt{bbox}=[x,y,w,h]\) for \texttt{tool} and \texttt{device}.

Dense spatial annotations are provided for a subset of MAD,  covering 10 of the 20 maintenance action categories. Within  annotated clips, masks are propagated at a temporal stride of  one frame, without temporal subsampling. The annotation  corpus contains 371,638 segmentation masks, of which 240k  are accompanied by bounding boxes. Hands, active tool, and 
serviced device are annotated in 95.1\%, 91.1\%, and 78.9\%  of annotated frames, respectively, with all three entities annotated simultaneously in 69.9\% of these frames.

To assess the accuracy of our annotation pipeline, 
23 clips comprising 3,444 frames were annotated by two annotators: 
one using fully manual annotation and the other using our proposed 
semi-automated pipeline. We evaluate the agreement between the 
resulting annotations using Mask IoU, Boundary IoU, and Box IoU. As summarized in Table~\ref{tab:annotation_quality}, the proposed
pipeline exhibits high spatial agreement with manual annotations
across all three entities. Hands exhibit the highest mask
agreement, whereas active tool present greater challenges,
potentially due to their smaller spatial extent and complex
geometric structure. 

We compare annotation time for fully manual labeling (averaging 9 seconds per frame for three entites) with our pipeline on videos ranging from 100 to 1,000 frames. As shown in Figure~\ref{fig:pipeline_evaluation}, manual annotation time increases linearly with video length, whereas our pipeline increases at a substantially lower rate. This enables the creation of a well-curated, research-grade corpus focused on \emph{hands, active tool, and serviced device}, providing both segmentation masks and bounding boxes (BBs) suitable for training detection and segmentation models as well as AR overlay stabilization and localization.

\begin{table}[t]
\centering
\caption{Spatial agreement between fully manual and 
pipeline-assisted annotations across 23 clips comprising 
3,444 frames.}
\label{tab:annotation_quality}
    \begin{tabular}{lccccc}
    \toprule
    \textbf{Entity} & 
    \textbf{Pairs} & 
    \textbf{Mask IoU [95\% CI]} & 
    \textbf{Boundary IoU} & 
    \textbf{Box IoU} & 
    \textbf{IoU $\geq$ 0.90} \\
    \midrule
    Hands           & 3,368 & 0.985 [0.972, 0.992] & 0.977 & 0.967 & 96.5\% \\
    Active Tool     & 3,216 & 0.958 [0.943, 0.971] & 0.958 & 0.942 & 91.9\% \\
    Serviced Device & 3,287 & 0.977 [0.963, 0.988] & 0.938 & 0.992 & 92.9\% \\
    \midrule
    \textbf{Overall} & \textbf{9,871} & 
    \textbf{0.974 [0.966, 0.981]} & 
    \textbf{0.958} & 
    \textbf{0.967} & 
    \textbf{93.8\%} \\
    \bottomrule
\end{tabular}
\end{table}

\begin{table}[t]
\centering
\caption{Statistics of the MAD benchmark splits. The MAD-Full validation and test sets contain both seen and unseen compositions.}
\label{tab:benchmark_splits}

\footnotesize
\setlength{\tabcolsep}{5pt}
\renewcommand{\arraystretch}{1.1}

\begin{tabular}{@{}lrrrrrr@{}}
\toprule
& \multicolumn{4}{c}{Video Clips}
& \multicolumn{2}{c}{Clips with unseen compositions} \\
\cmidrule(lr){2-5}
\cmidrule(lr){6-7}

Protocol & Train & Val & Test & Total & Val & Test \\
\midrule
MAD-Full    & 6580 & 1410 & 1410 & 9,400 & 230 & 450 \\
MAD-Spatial & 1000 & 150 & 150 & 1300 & -- & -- \\
\bottomrule
\end{tabular}
\end{table}

\section{Benchmark Tasks}
\label{sec:benchmark}

\begin{figure*}[t]
    \centering
    \includegraphics[width=0.48\textwidth]
    {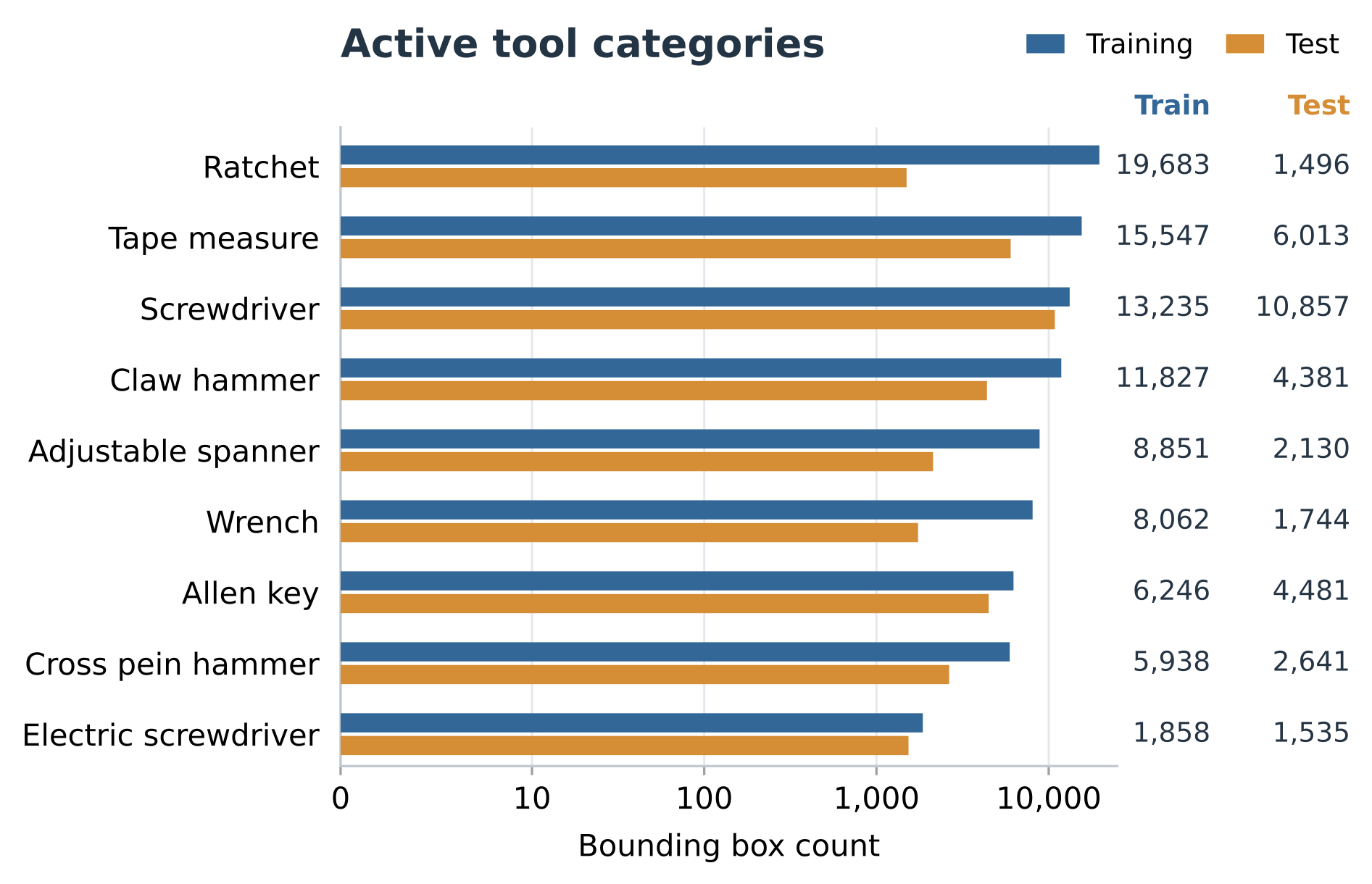}
    \hfill
    \includegraphics[width=0.48\textwidth]
    {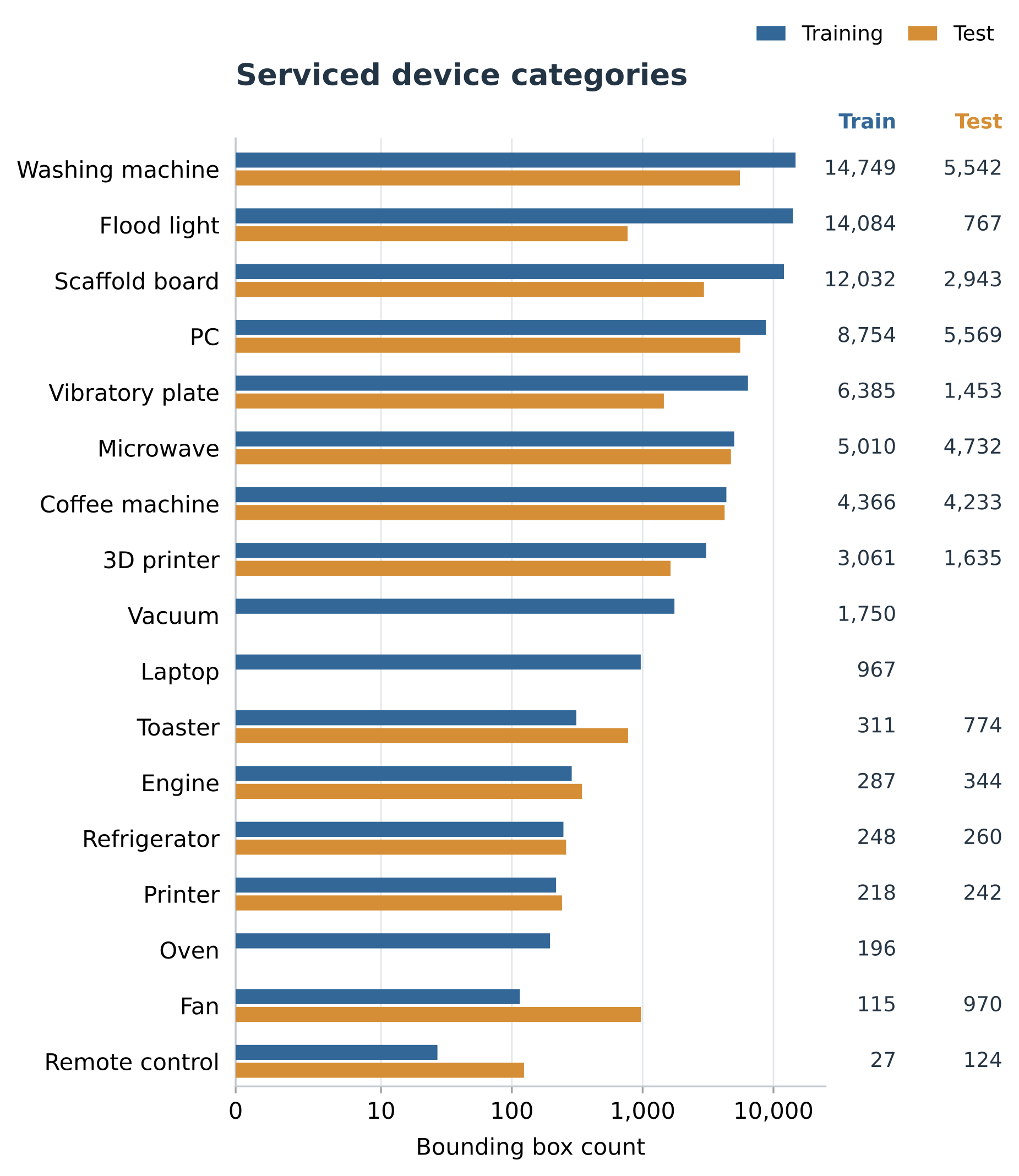}
    \caption{Class-wise distribution of bounding-box
    annotations in MAD-Spatial across the training
    and test sets for (a) active tool and
    (b) serviced device.}
    \label{fig:spatial_distribution}
\end{figure*}

The Maintenance Actions Dataset addresses fundamental perception tasks required for future maintenance guidance systems. Effective monitoring of a maintenance workflow requires solving spatial grounding at the level of every single action—identifying which tool and device are actively engaged in the current step, rather than merely present in the background. In addition, the semantics of many operations hinge on subtle visual cues: the hand pose and trajectory are often necessary to distinguish visually similar actions, such as the direction of rotation in \textit{screw in} versus \textit{screw out}. To capture these requirements, we define three benchmark tasks: \textbf{Serviced Device and Active Tool Detection}, \textbf{Entity Segmentation}, and \textbf{Action Recognition}. The benchmark tasks address complementary aspects of maintenance understanding. The spatial grounding tasks examine the localization of functionally relevant entities across variations in appearance, geometry, and visibility, whereas the action recognition benchmark adopts a compositional evaluation protocol to assess recognition under previously unseen combinations of familiar verbs, tools, and devices. Thus, we established two partitioning protocols, summarized in Table~\ref{tab:benchmark_splits}. The first, MAD-Full, adopts a compositional splitting strategy based on the C2C protocol~\cite{li2024c2c}, reserving entire verb--tool--device compositions for validation and testing while preserving their individual semantic components in the training set. The second, MAD-Spatial, partitions the annotated subset at the video-clip level and is used for detection, segmentation, and investigating the contribution of spatial annotations to action recognition. Figure~\ref{fig:spatial_distribution} illustrates the distribution of tool and device annotations in MAD-Spatial.

In MAD-Full, "unseen" refers to verb–tool–device combinations held out from training. The constituent semantic categories are represented in training. The benchmark measures generalization to new combinations of familiar categories. Neither split establishes generalization to held-out participants, recording sessions, physical tool or device instances, or environments.

\subsection{Serviced Device and Active Tool Detection}
\label{sec:benchmark:object_detection}
   
\noindent\textbf{Challenge:} Detecting tools and the \textit{serviced device} in egocentric maintenance videos is particularly challenging. Tools appear in cluttered environments and vary substantially in appearance, scale, and orientation, with additional configuration changes induced by viewpoint, illumination, and performed action. The serviced device is frequently partially visible and often heavily occluded by the worker’s hands and the active tool. Standard object-detection benchmarks, such as MS COCO~\cite{DATA-COCO-Lin2015}, implicitly assume an existential premise: if an object is visible, it should be detected. In maintenance settings, this premise is insufficient and can be detrimental. A workbench may contain dozens of tools, and a system that detects and highlights every visible tool would introduce excessive visual clutter, distracting users rather than assisting them. Accordingly, the MAD detection benchmark enforces a functional semantic constraint: the objective is not to detect all tools, but to localize the \emph{active tool} used in the current step while suppressing unused tools (e.g., those resting on the table). Similarly, the system must localize the serviced device and distinguish it from nearby devices and components. 

\noindent\textbf{Method:}
We evaluate a diverse set of object detection architectures encompassing one-stage, two-stage, and transformer-based detection paradigms. YOLOv8~\cite{YOLO-V8} and YOLOv12~\cite{tian2025yolo12} provide representative real-time detection baselines, with the latter incorporating an attention-centric architectural design. To broaden the architectural comparison, we include Grid R-CNN~\cite{lu2019grid}, a two-stage detector that employs grid-guided bounding-box localization. We further evaluate several DETR-based architectures, including RT-DETR~\cite{RTDETR-2024}, Deformable DETR~\cite{zhu2021deformable}, DINO~\cite{zhang2023dino}, and DDQ-DETR~\cite{zhang2023ddq}. These architectures explore different approaches to feature aggregation, object-query formulation, and bounding-box refinement, enabling a broader assessment of detection performance in the challenging visual conditions characteristic of maintenance activities. For each input frame, the models predict a set of detections parameterized as $(c,x,y,w,h)$, where $c$ denotes the predicted class and $(x,y,w,h)$ specifies the bounding-box location and dimensions.

\begin{figure}[t]
    \centering
    \begin{minipage}[c]{0.45\textwidth}
        \centering
        \includegraphics[width=0.45\linewidth, height=0.28\linewidth]{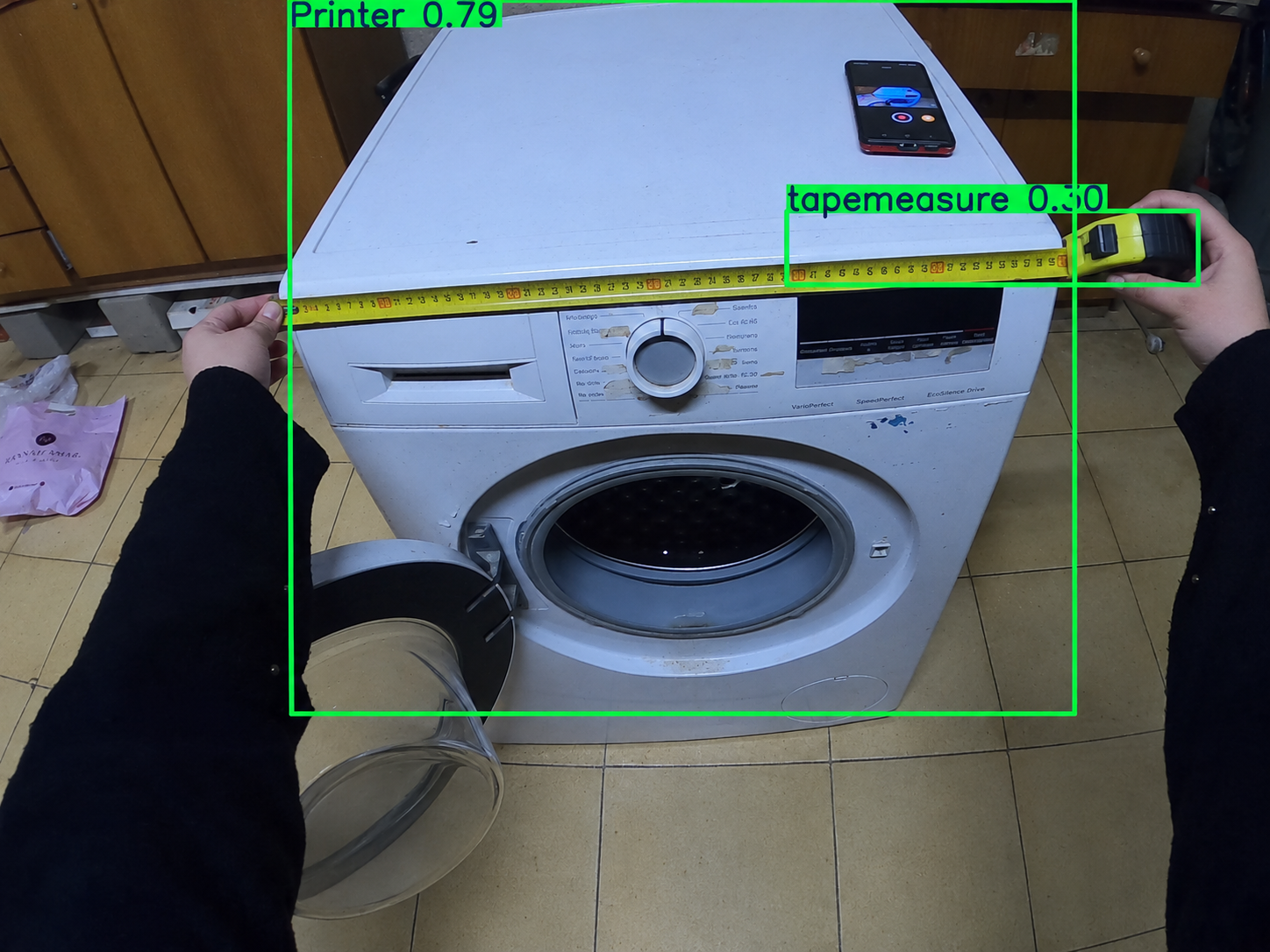}%
        \vspace{0.5pt}
        \includegraphics[width=0.45\linewidth, height=0.28\linewidth]{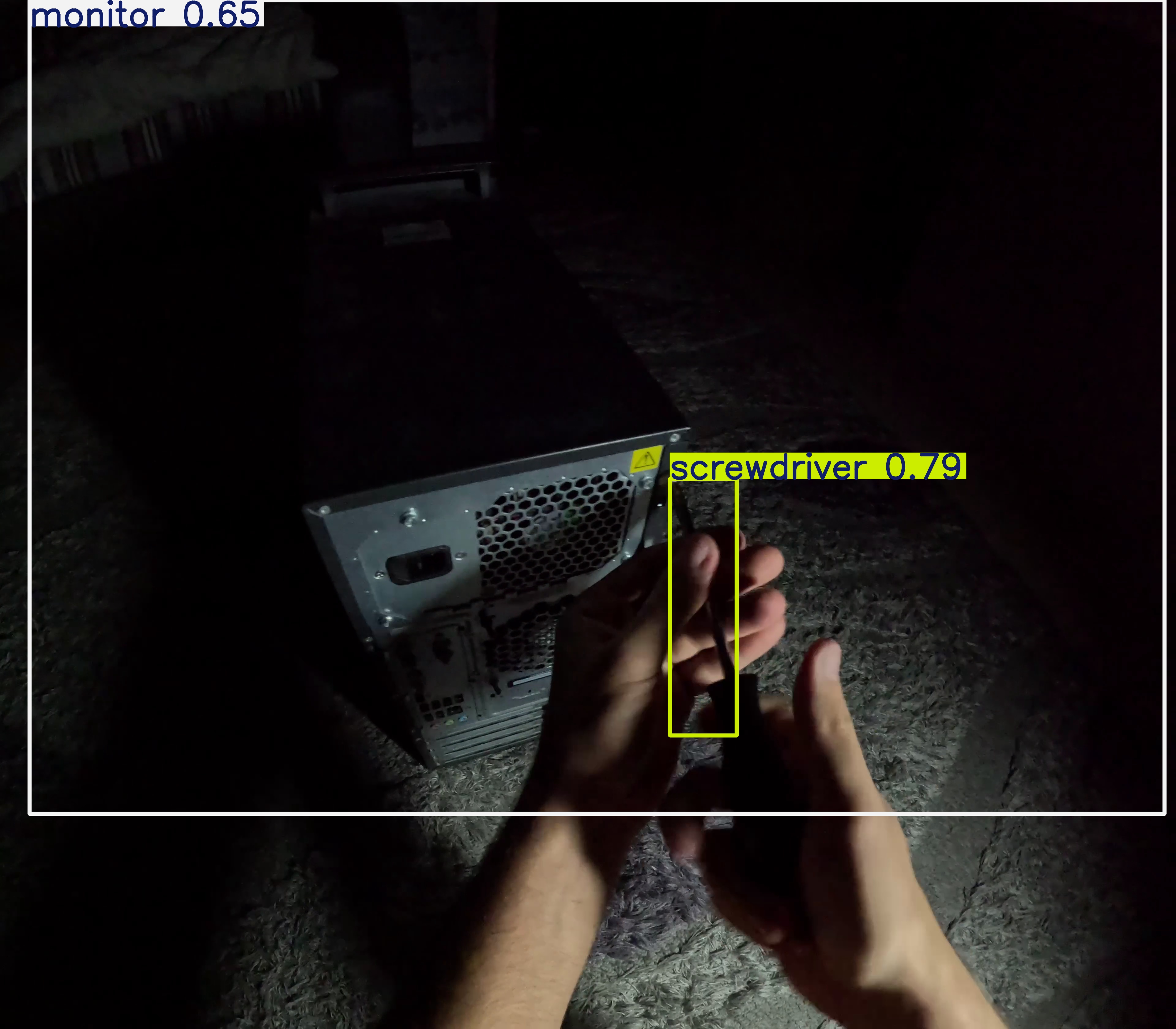}
        \includegraphics[width=0.45\linewidth, height=0.28\linewidth]{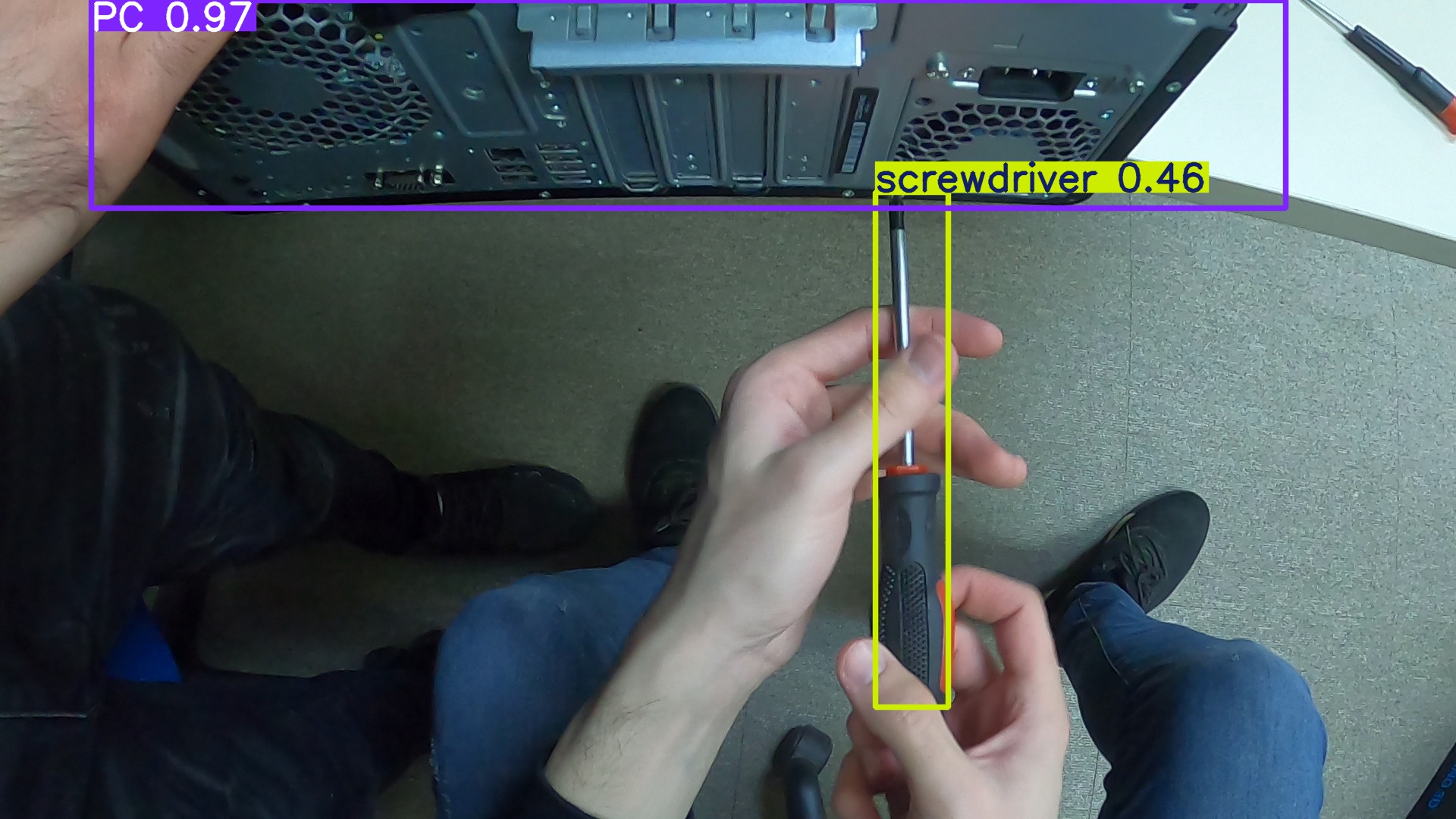}%
        \vspace{0.5pt}
        \includegraphics[width=0.45\linewidth, height=0.28\linewidth]{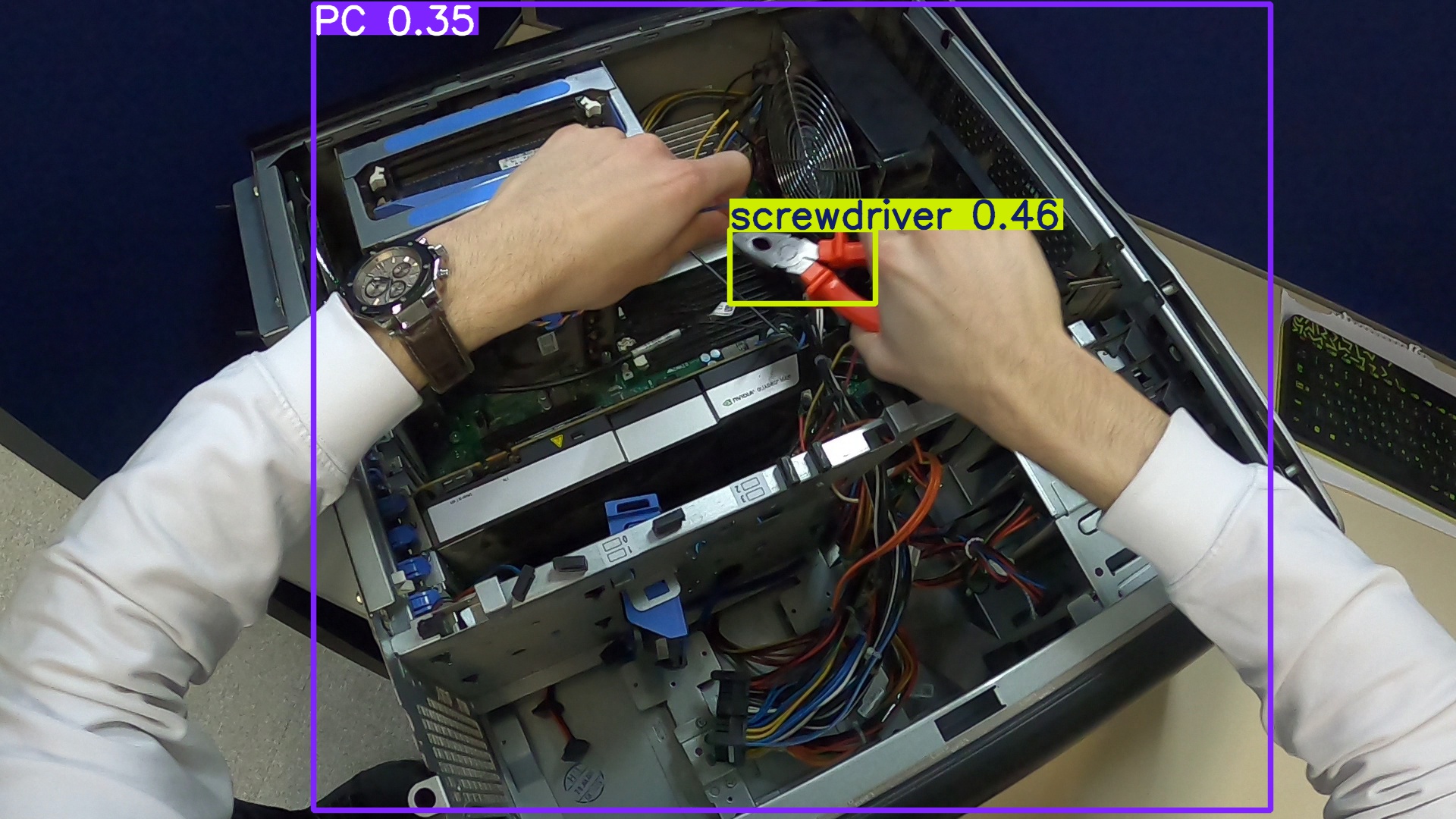}
        
        \small{(a) MAD-Spatial}
    \end{minipage}
    \begin{minipage}[c]{0.45\textwidth}
        \centering
        \includegraphics[width=0.45\linewidth, height=0.28\linewidth]{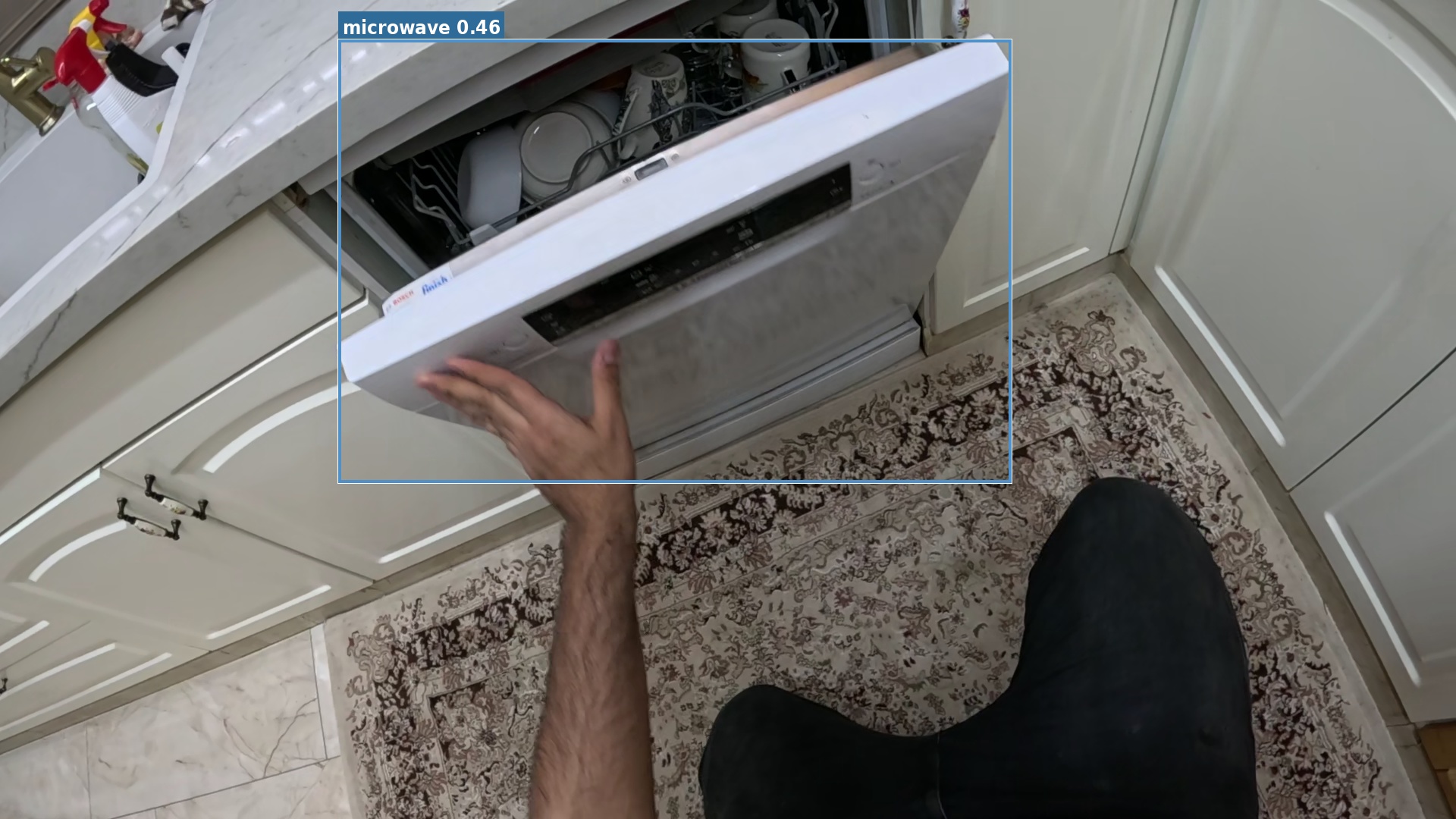}%
        \vspace{0.5pt}
        \includegraphics[width=0.45\linewidth, height=0.28\linewidth]{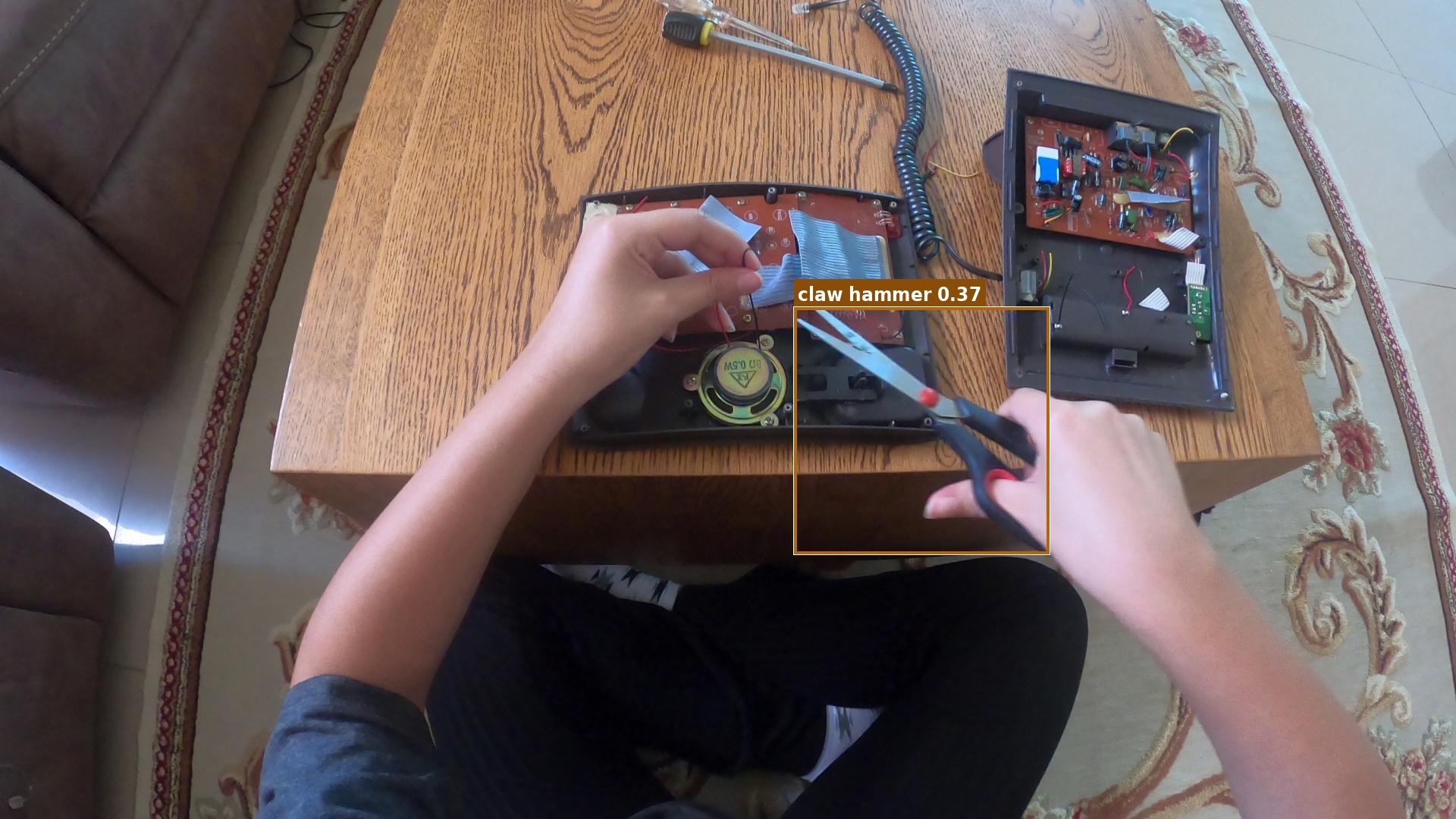}
        \includegraphics[width=0.45\linewidth, height=0.28\linewidth]{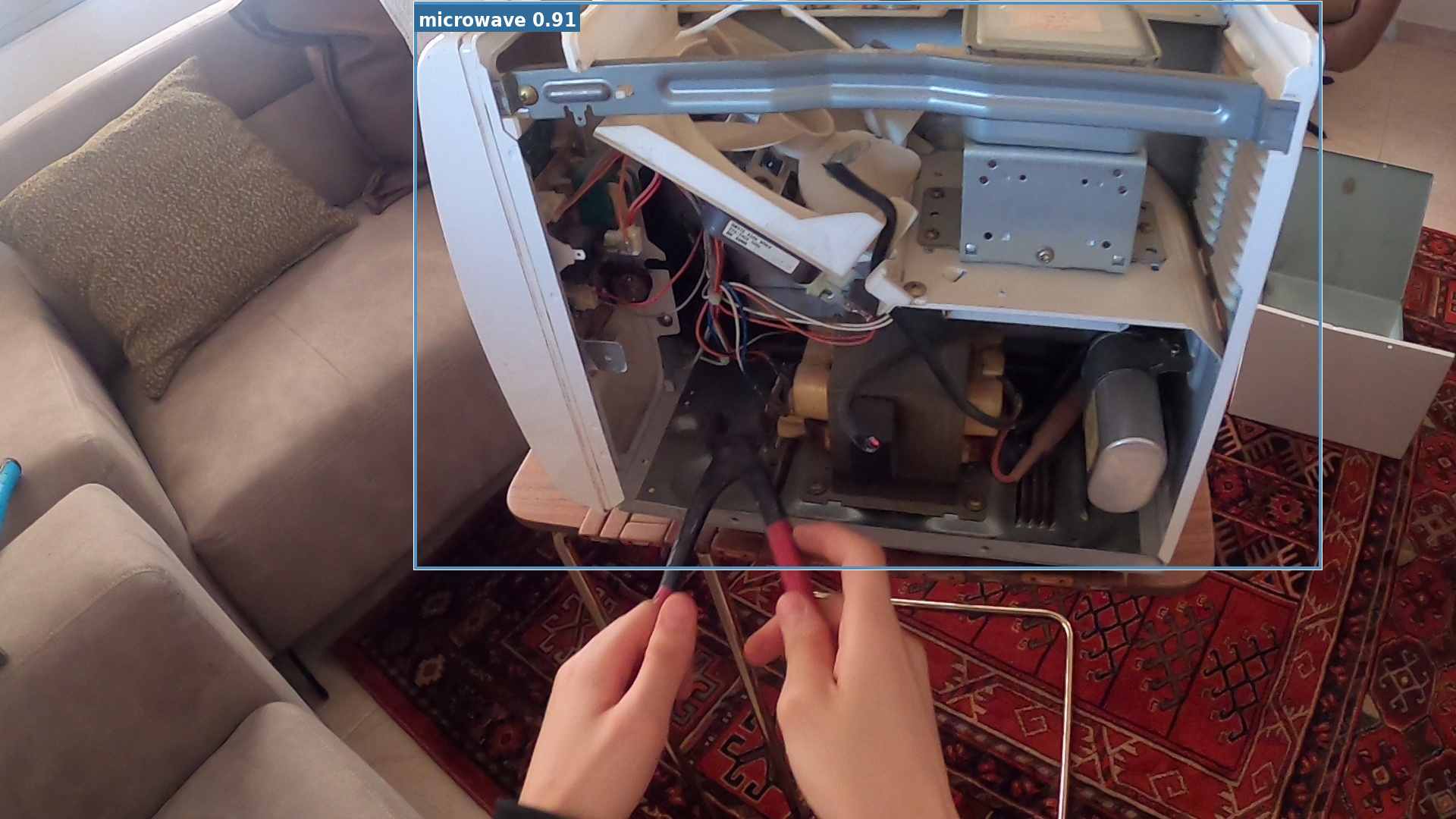}%
        \vspace{0.5pt}
        \includegraphics[width=0.45\linewidth, height=0.28\linewidth]{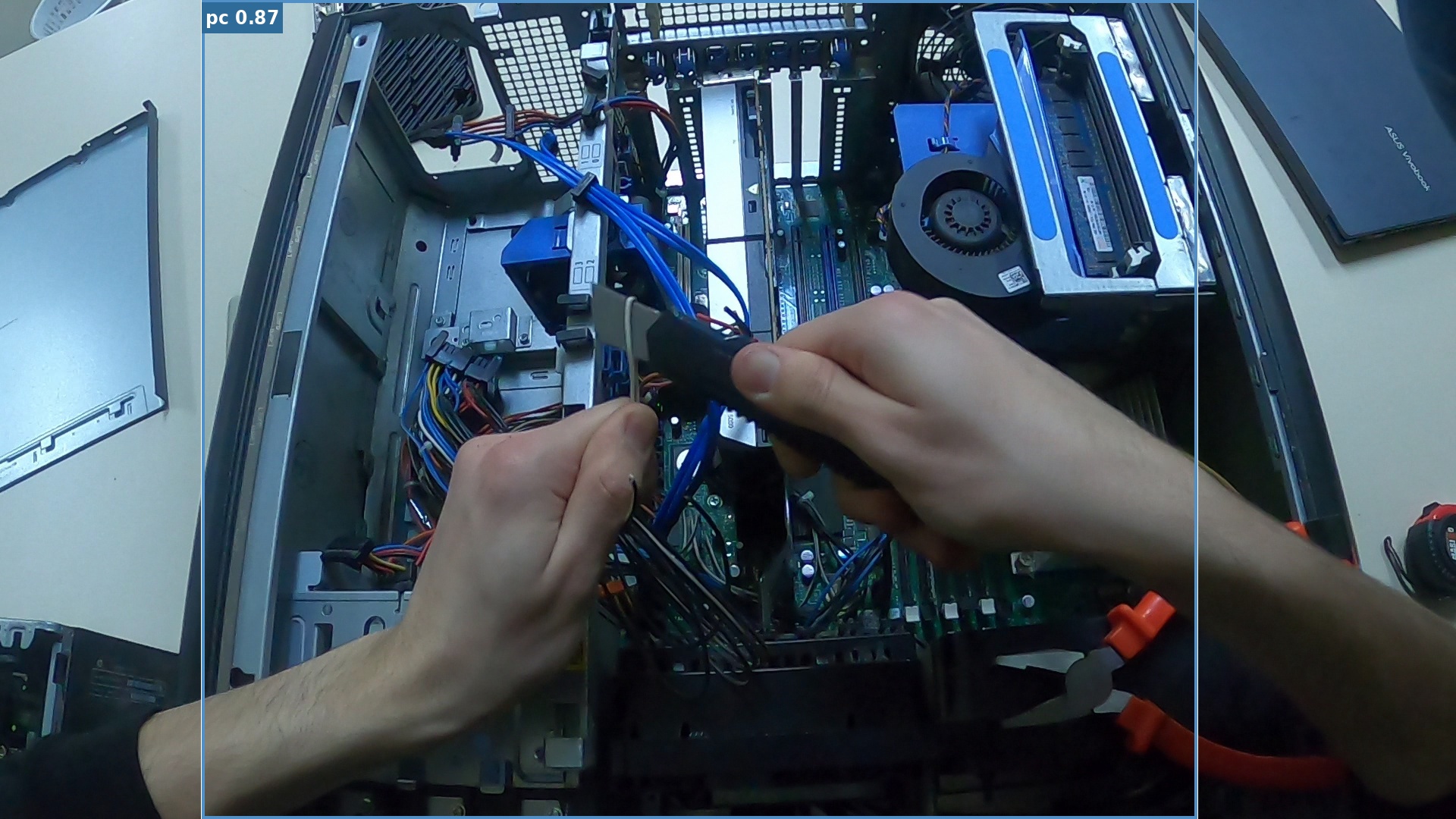}
        \small{(b) MAD-Full}
    \end{minipage}
    \caption{
    (a) Detection results from the test set of MAD-Spatial split. In the first row, the active tool is consistently classified correctly, whereas the serviced device exhibits missed or erroneous detections. In the second row, the first image illustrates successful joint detection of both the active tool and the serviced device, despite the latter being predominantly out of frame. The final image demonstrates accurate localization of the serviced device in an alternative operational state; however, the active tool is misclassified. (b) Representative samples from the MAD-Full split. The top row illustrates unseen serviced device, while the bottom row illustrates unseen tools during training. }
    \label{fig:det_results_training_data_impact}
\end{figure}

\begin{table*}[t]
\centering
\caption{Quantitative comparison of object detection architectures
on the MAD dataset. We report average precision across IoU
thresholds (AP), AP at IoU thresholds of 0.50 and 0.75,
entity-specific AP$_{50}$, scale-specific AP for small, medium,
and large objects, and inference throughput (FPS).}
\label{tab:detection_results}

\resizebox{\textwidth}{!}{
\begin{tabular}{lccccccccc}
\toprule

\multirow{2}{*}{Model} &
\multicolumn{3}{c}{Overall Performance (\%)} &
\multicolumn{2}{c}{Entity AP$_{50}$ (\%)} &
\multicolumn{3}{c}{Scale-specific AP (\%)} &
\multirow{2}{*}{FPS} \\

\cmidrule(lr){2-4}
\cmidrule(lr){5-6}
\cmidrule(lr){7-9}

& AP & AP$_{50}$ & AP$_{75}$
& Tool & Device
& AP$_S$ & AP$_M$ & AP$_L$ & \\

\midrule

YOLOv8-S
& 56.99 & 65.26 & 59.57
& 74.8 & 54.3
& 36.5 & 47.7 & 63.3
& \textbf{85} \\

YOLOv8-L
& 59.19 & 66.39 & 62.17
& 77.9 & 54.3
& 46.8 & 50.5 & 65.7
& 41 \\

YOLOv12-S
& 57.83 & 65.63 & 60.85
& 73.7 & 55.5
& 39.5 & 46.0 & 65.4
& 48 \\

YOLOv12-L
& 58.68 & 66.38 & 61.70
& 76.6 & 55.0
& 44.0 & 49.1 & 65.9
& 33 \\

\midrule

Grid R-CNN
& 55.18 & 65.57 & 58.27
& 74.6 & 54.9
& 39.4 & 46.4 & 61.8
& 28 \\

\midrule

RT-DETR-L
& 60.36 & 68.07 & 62.86
& \textbf{78.4} & 56.7
& 40.8 & \textbf{52.6} & 67.1
& 20 \\

Deformable DETR
& 56.72 & 65.67 & 59.79
& 75.5 & 54.5
& 40.3 & 46.7 & 64.4
& 24 \\

DINO
& 61.19 & 68.86 & 63.98
& 77.3 & 58.5
& \textbf{47.5} & 50.3 & 68.9
& 20 \\

DDQ-DETR
& \textbf{62.59} & \textbf{70.26} & \textbf{65.77}
& 76.8 & \textbf{60.9}
& 42.2 & 51.0 & \textbf{70.3}
& 16 \\

\bottomrule
\end{tabular}
}
\end{table*}

\noindent\textbf{Results and Discussion:}
Table~\ref{tab:detection_results} summarizes the quantitative performance of the evaluated detection architectures, revealing three key findings: 

\begin{itemize}

    \item \textbf{Overall Detection Performance:}
    DDQ-DETR achieves the highest overall detection
    performance among the evaluated models, with
    an AP of 62.59\%, followed by DINO (61.19\%) and
    RT-DETR-L (60.36\%).
    Nevertheless, YOLOv8-L and YOLOv12-L remain
    competitive, achieving AP scores of 59.19\% and
    58.68\%, respectively.
    
    \item \textbf{Scale-dependent Detection Performance:}
    All evaluated architectures exhibit lower average
    precision on small objects than on medium and large
    objects, highlighting the challenges associated with
    object scale in egocentric maintenance activities.
    DINO achieves the highest small-object AP (47.5\%),
    closely followed by YOLOv8-L (46.8\%).
    
    \item \textbf{Accuracy--efficiency trade-off:}
    The evaluated detectors exhibit different trade-offs
    between detection accuracy and inference throughput.
    While DDQ-DETR achieves the highest overall AP at
    16 FPS, YOLOv8-S offers the highest throughput of
    85 FPS. Notably, YOLOv8-L achieves an AP of 59.19\%
    at 41 FPS, providing competitive detection accuracy
    at substantially higher throughput than several
    DETR-based alternatives.
    
\end{itemize}

To examine detector behavior beyond the spatially annotated
benchmark, we additionally apply the trained models to
100 previously unseen MAD videos, comprising 500
sampled frames. These videos contain object categories
that are either represented in or absent from the detector
training set. Figure~\ref{fig:det_results_training_data_impact}.b
illustrates representative predictions under these
conditions. Since spatial ground-truth annotations are
unavailable for these videos, this analysis is qualitative
and does not establish detection accuracy on unseen
object categories.



\subsection{Entity Segmentation}
\label{sec:benchmark:seg_benchmark}

While bounding boxes provide coarse localization, modeling complex manual tasks requires precise pixel-level understanding of the interaction interface. We introduce the entity segmentation benchmark, challenging models to delineate the precise boundaries of three interacting entities: \textit{hands}, \textit{active tool}, and \textit{serviced device}.

\noindent \textbf{Task Definition:} The task addresses the complex occlusion ordering inherent to hands-on maintenance actions, formally defined as: $Hand \succ Tool \succ Device$. Given an input frame, a model is required to predict a set of binary segmentation masks $M = {m_{h}, m_{t}, m_{d}}$, corresponding to the hand, active tool, and serviced device, respectively. The task focuses on the pixel-level localization of functionally relevant entities rather than the explicit prediction of interaction relations between them.

\noindent\textbf{Evaluation Metrics:}
We evaluate entity segmentation using Intersection over Union (IoU), which measures the spatial agreement between predicted and ground-truth segmentation masks. For each entity, IoU is computed as in Eq.\ref{eq:iou_c}

\begin{equation}
    \mathrm{IoU} =
    \frac{TP}{TP + FP + FN}
    \label{eq:iou_c}
\end{equation}

where $TP$, $FP$, and $FN$ denote the numbers of true-positive, false positive, and false-negative pixels, respectively, combined across all test frames. To provide a comprehensive assessment of segmentation performance, we additionally report two complementary mean IoU (mIoU) metrics. The first, $\mathrm{mIoU}_{4}$, computes the unweighted arithmetic mean across all four classes, while the second, $\mathrm{mIoU}_{\mathrm{fg}}$, considers only the three foreground entities:

\[
\mathrm{mIoU}_{\mathrm{fg}}=
\frac{1}{3}\sum_{e\in entity}\mathrm{IoU}_{e}
\qquad
\mathrm{mIoU}_{4}=
\frac{1}{4}\left(\mathrm{IoU}_{\mathrm{bg}}+
\sum_{e\in entity}\mathrm{IoU}_{e}\right)
\]

Reporting foreground mIoU provides a direct assessment of the model's ability to delineate the entities involved in maintenance actions, independently of its performance on the background class.

\noindent \textbf{Baselines and Implementation:} We evaluate a diverse spectrum of segmentation architectures, ranging from efficient real-time models to high-capacity vision transformers. As representative CNN-based baselines, we include PSPNet~\cite{PSPNet2016} and DeepLabV3+~\cite{deeplabv3-2017}, both built upon a ResNet-50~\cite{ResNet-Microsoft2015} backbone, which leverage pyramid pooling and atrous convolutions to capture multi-scale contextual information. 
We also evaluate SegFormer~\cite{segformer2021} (B0 and B5) and UPerNet~\cite{upernet2018} with ResNet-50 and Swin-B~\cite{liu2021swin} backbones. All models were implemented within the MMSegmentation~\cite{mmseg2020} framework and trained on the MAD-Spatial training split for 80k iterations, using a batch size of 32 on an NVIDIA RTX 6000 Ada GPU. Optimization was performed using AdamW with a polynomial learning rate decay schedule.

\begin{table*}[t!]
    \centering
    \caption{Semantic segmentation results on MAD.
    The four-class mean ($\mathrm{mIoU}_{4}$) includes
    background (BG), whereas the foreground mean
    ($\mathrm{mIoU}_{\mathrm{fg}}$) averages the IoUs of
    the hand, active tool, and serviced device.}
    \label{tab:segmentation_results}

    \small
    \setlength{\tabcolsep}{3pt}
    \renewcommand{\arraystretch}{1.15}

    \begin{tabular*}{\linewidth}{@{\extracolsep{\fill}}lrrrrrr@{}}
    \toprule
    & \multicolumn{4}{c}{Class IoU}
    & \multicolumn{2}{c}{Mean IoU} \\
    \cmidrule(lr){2-5}\cmidrule(l){6-7}

    Model & BG & Hand & Tool & Device
    & $\mathrm{mIoU}_{4}$ & $\mathrm{mIoU}_{\mathrm{fg}}$ \\
    \midrule

    PSPNet (R50)~\cite{PSPNet2016}
    & 84.99 & 91.16 & 38.48 & 48.21 & 65.71 & 59.28 \\

    UPerNet (R50)~\cite{upernet2018}
    & 84.67 & 88.00 & 37.38 & 46.50 & 64.14 & 57.29 \\

    DeepLabV3+ (R50)~\cite{deeplabv3-2017}
    & 85.53 & 90.89 & \textbf{51.60} & 52.67 & 70.17 & 65.05 \\

    \midrule

    SegFormer-B0~\cite{segformer2021}
    & 85.29 & 90.05 & 24.17 & 48.89 & 62.10 & 54.37 \\

    SegFormer-B5~\cite{segformer2021}
    & 85.34 & \textbf{93.10} & 44.74 & 47.16 & 67.58 & 61.67 \\

    UPerNet (Swin-B)~\cite{upernet2018}
    & \textbf{88.55} & 92.67 & 48.53 & \textbf{64.91}
    & \textbf{73.66} & \textbf{68.70} \\

    \bottomrule
    \end{tabular*}
\end{table*}

\begin{figure}[t]
    \centering
    \includegraphics[width=\linewidth]
    {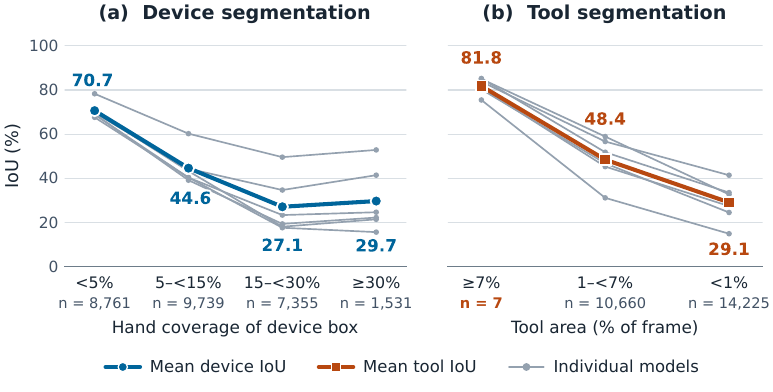}

    \caption{Segmentation performance under varying
    hand coverage and relative tool size.
    (a) Device IoU as a function of the proportion
    of the device bounding box covered by hand pixels.
    (b) Tool IoU as a function of the relative area
    occupied by the tool within the frame.
    Gray lines represent individual architectures, colored lines indicate the arithmetic mean
    across the six evaluated architectures. $n$ denote
    the number of frames in each group.}

    \label{fig:mad-seg-challenges}
\end{figure}

\noindent\textbf{Results and Discussion:}
Table~\ref{tab:segmentation_results} summarizes the segmentation performance of the evaluated architectures. Despite differences in architecture and model capacity, all evaluated models exhibit a consistent performance gap across the three foreground entities. Hands are segmented most accurately, with IoU scores ranging from 88.00\% to 93.10\%, whereas active tools remain the most challenging entity, with IoU scores ranging from 24.17\% to 51.60\%. This motivates a closer examination of the visual characteristics that make maintenance scenes particularly challenging for segmentation. To investigate this, we group test frames according to the proportion of the ground-truth  bounding box covered by hand pixels. As shown in Fig.~\ref{fig:mad-seg-challenges}, segmentation performance is affected by hand coverage and relative tool size. Across the six evaluated models, mean device IoU decreases from 70.7\% under minimal hand coverage ($<5\%$) to 29.7\% under high coverage ($\geq30\%$), highlighting the difficulty of delineating devices during manual interactions. Similarly, mean tool IoU decreases from 48.4\% for medium-sized tools ($1\%$--$<7\%$ of the frame area) to 29.1\% for small tools ($<1\%$). Larger tools ($\geq7\%$) achieve 81.8\% IoU, although this estimate is based on only seven frames. These findings highlight the challenges posed by partial occlusion and the limited spatial extent of maintenance tools in egocentric scenes.

\subsection{Action Recognition}
\label{sec:Evaluation:recognition}

\noindent\textbf{Challenge:} The objective is to assign each maintenance action in the dataset to its corresponding action class. Each action $o_i$ is formally defined by a tuple $(c_v, c_n)$, where $c_v$ denotes the verb class (e.g., \textit{screw in}) and $c_n$ denotes the associated noun class (e.g., \textit{screwdriver}), respectively. For actions performed without tools, the serviced device is used as the noun label in this experiment (e.g., (\textit{open}, \textit{refrigerator})). We investigate two complementary aspects of maintenance action recognition. First, using MAD-Full, we evaluate the ability of existing video recognition models to generalize to previously unseen compositions of familiar semantic components. Second, using MAD-Spatial, we investigate whether explicit spatial information about the hands, active tool, and serviced device provides complementary cues for recognizing maintenance actions beyond those captured by RGB video alone.

\noindent\textbf{Experimental Setup and Metrics:} We benchmark seven video recognition architectures representing different spatiotemporal modeling paradigms, including the convolution-based R(2+1)D and R3D~\cite{R2plus1D-Tran2017}, alongside TimeSformer ~\cite{TimeSformer-FAIR2021}, MViTv2~\cite{mvit_v2_2022}, ViViT~\cite{vivit2021}, VideoMAE~\cite{videomae_2022}, and VideoMAE V2~\cite{videomae_v2_2023}. On MAD-Full, all architectures are evaluated using RGB video inputs to establish a baseline for compositional action recognition. On MAD-Spatial, we evaluate the six architectures listed in Table 9 using RGB video alone and RGB video augmented with masks for the hands, active tool, and serviced device. This enables us to investigate the contribution of spatial information to verb and noun recognition. The training objective is defined as the mean cross-entropy loss across the verb and noun classification heads, as formulated in Eq.~\ref{eq:Loss_agg}. Performance is evaluated using Top-1 and Top-5 accuracy, together with mean per-class accuracy (mCA), which accounts for differences in class representation. Results are reported separately for seen and unseen compositions to characterize the generalization capabilities of the evaluated models. For the MAD-Full benchmark, all architectures are initialized from pretrained weights and fine-tuned for 30 epochs using AdamW, with learning rates of $10^{-5}$ and $10^{-4}$ for
the backbone and classification heads, respectively. Checkpoint selection is based on the average verb mCA across the seen and unseen validation sets.

\begin{equation}
    \mathcal{L} = \frac{\mathcal{L}_v + \mathcal{L}_n}{2}
    \label{eq:Loss_agg}
\end{equation}

\begin{table*}[t]
\centering
\caption{Action recognition performance on seen and unseen
compositions in MAD-Full.}
\label{tab:har_benchmark_results}

\footnotesize
\setlength{\tabcolsep}{3pt}
\renewcommand{\arraystretch}{1.15}

\begin{tabular}{@{}lrrrrrrrrrrrr@{}}
\toprule
& \multicolumn{6}{c}{Seen Compositions}
& \multicolumn{6}{c}{Unseen Compositions} \\
\cmidrule(lr){2-7}
\cmidrule(lr){8-13}

& \multicolumn{3}{c}{Verb}
& \multicolumn{3}{c}{Noun}
& \multicolumn{3}{c}{Verb}
& \multicolumn{3}{c}{Noun} \\
\cmidrule(lr){2-4}
\cmidrule(lr){5-7}
\cmidrule(lr){8-10}
\cmidrule(lr){11-13}

Model
& Top-1 & Top-5 & mCA
& Top-1 & Top-5 & mCA
& Top-1 & Top-5 & mCA
& Top-1 & Top-5 & mCA \\
\midrule

R3D-18~\cite{R2plus1D-Tran2017}
& 84.49 & 98.15 & 78.48
& 89.60 & 98.07 & 62.76
& 33.42 & 78.52 & 31.44
& 64.93 & 86.89 & 45.39 \\

R(2+1)D-18~\cite{R2plus1D-Tran2017}
& 85.16 & 98.48 & 79.03
& 90.37 & 98.27 & 64.76
& 36.17 & 80.65 & 30.03
& 67.54 & 85.86 & 48.70 \\

TimeSformer~\cite{TimeSformer-FAIR2021}
& 88.87 & \textbf{99.83} & 84.98
& \textbf{98.07} & \textbf{99.61} & \textbf{94.05}
& 33.08 & 72.96 & 27.61
& 76.87 & \textbf{92.93} & \textbf{63.56} \\

MViTv2-S~\cite{mvit_v2_2022}
& 88.03 & 99.16 & 84.10
& 94.03 & 98.46 & 79.64
& \textbf{40.97} & \textbf{87.23} & \textbf{33.82}
& 75.57 & 91.28 & 56.92 \\

ViViT~\cite{vivit2021}
& 87.69 & 99.66 & 83.57
& 96.34 & 99.42 & 91.15
& 33.91 & 76.73 & 28.29
& 76.53 & 90.87 & 61.33 \\

VideoMAE~\cite{videomae_2022}
& 87.02 & 98.99 & 84.99
& 91.33 & 97.30 & 74.32
& 37.68 & 80.78 & 32.66
& 59.37 & 81.67 & 42.00 \\

VideoMAE V2~\cite{videomae_v2_2023}
& \textbf{90.56} & 99.49 & \textbf{87.77}
& 96.15 & \textbf{99.61} & 90.35
& 39.40 & 84.08 & 33.56
& \textbf{77.76} & 91.97 & 62.23 \\

\bottomrule
\end{tabular}
\end{table*}

\noindent\textbf{Compositional Generalization on MAD:} Table~\ref{tab:har_benchmark_results} presents the recognition performance of the evaluated architectures on seen and unseen compositions. While all models achieve strong recognition performance on seen compositions, their performance decreases substantially when evaluated on previously unseen combinations of familiar semantic components. Interestingly, verb recognition exhibits a considerably larger performance gap than noun recognition. Across the seven evaluated architectures, the average Top-1 verb accuracy decreases from 87.40\% to 36.38\%, whereas noun accuracy decreases from 93.70\% to 71.22\%. The larger performance gap in verb recognition highlights the difficulty of recognizing maintenance actions under novel combinations of familiar semantic components, even when their associated nouns remain relatively recognizable.

\noindent\textbf{Impact of Spatial Grounding on Action Recognition:} We further investigate whether spatial information about functionally relevant entities provides complementary cues for maintenance action recognition. In this experiment, we use the MAD-Spatial split. Table~\ref{tab:spatial_grounding_results} summarizes the impact of incorporating hand, tool, and device masks into the recognition models. Among the evaluated architectures, R3D-18 benefits most consistently from spatial grounding, achieving improvements of 7.1 and 9.8 percentage points in verb and noun Top-1 accuracy, respectively. More pronounced improvements are observed in mean per-class accuracy, particularly for noun recognition (+23.8 percentage points). Interestingly, the contribution of spatial information varies across architectures and classification tasks. While VideoMAE exhibits an improvement in verb mCA of 12.2 percentage points, its noun recognition performance decreases. Other architectures exhibit relatively limited or inconsistent improvements. Spatial annotations can provide complementary cues for maintenance action recognition, although their effectiveness depends on how well functional entity information is integrated with video representations.

\noindent\textbf{Discussion:} Despite the strong recognition performance achieved on seen compositions, generalizing to unseen combinations of actions and functional entities remains a substantial challenge. Although explicit spatial information can complement appearance and motion cues, its benefits vary across architectures. Developing recognition models that jointly exploit the spatial relationships and temporal interactions between hands, tools, and serviced device represents a promising direction for maintenance action understanding.

\begin{table*}[t]
\centering
\caption{Impact of spatial grounding on action recognition
in MAD-Spatial. Results compare RGB-only inputs with RGB
augmented by hand, tool, and device masks.}
\label{tab:spatial_grounding_results}

\footnotesize
\setlength{\tabcolsep}{5pt}
\renewcommand{\arraystretch}{1.15}

\begin{tabular*}{\textwidth}
{@{\extracolsep{\fill}}lrrrrrrrr@{}}

\toprule

& \multicolumn{4}{c}{RGB Only}
& \multicolumn{4}{c}{RGB + Spatial Masks} \\

\cmidrule(lr){2-5}
\cmidrule(lr){6-9}

& \multicolumn{2}{c}{Verb}
& \multicolumn{2}{c}{Noun}
& \multicolumn{2}{c}{Verb}
& \multicolumn{2}{c}{Noun} \\

\cmidrule(lr){2-3}
\cmidrule(lr){4-5}
\cmidrule(lr){6-7}
\cmidrule(lr){8-9}

Model
& Top-1 & mCA
& Top-1 & mCA
& Top-1 & mCA
& Top-1 & mCA \\

\midrule

R3D-18~\cite{R2plus1D-Tran2017}
& 68.7 & 59.2 & 66.4 & 49.6
& \textbf{75.8} & \textbf{71.3}
& \textbf{76.2} & \textbf{73.4} \\

TimeSformer~\cite{TimeSformer-FAIR2021}
& 76.6 & \textbf{72.9}
& \textbf{84.2} & \textbf{82.5}
& \textbf{77.0} & 72.7 & 83.4 & 81.6 \\

MViTv2-S~\cite{mvit_v2_2022}
& 82.6 & \textbf{65.3}
& 78.1 & 61.2
& 82.6 & 64.2
& 78.1 & \textbf{61.7} \\

ViViT~\cite{vivit2021}
& \textbf{77.4} & \textbf{67.4}
& \textbf{81.1} & \textbf{63.7}
& 76.6 & 66.3 & 79.3 & 62.0 \\

VideoMAE~\cite{videomae_2022}
& 73.2 & 62.3 & \textbf{78.9} & \textbf{78.3}
& \textbf{76.6} & \textbf{74.5}
& 57.4 & 70.3 \\

VideoMAE V2~\cite{videomae_v2_2023}
& \textbf{86.4} & 73.3 & \textbf{86.0} & 75.0
& 83.0 & \textbf{78.0}
& 82.6 & \textbf{77.3} \\

\bottomrule
\end{tabular*}
\end{table*}

\begin{figure}[ht!]
    \centering
    \includegraphics[width=0.8\linewidth]{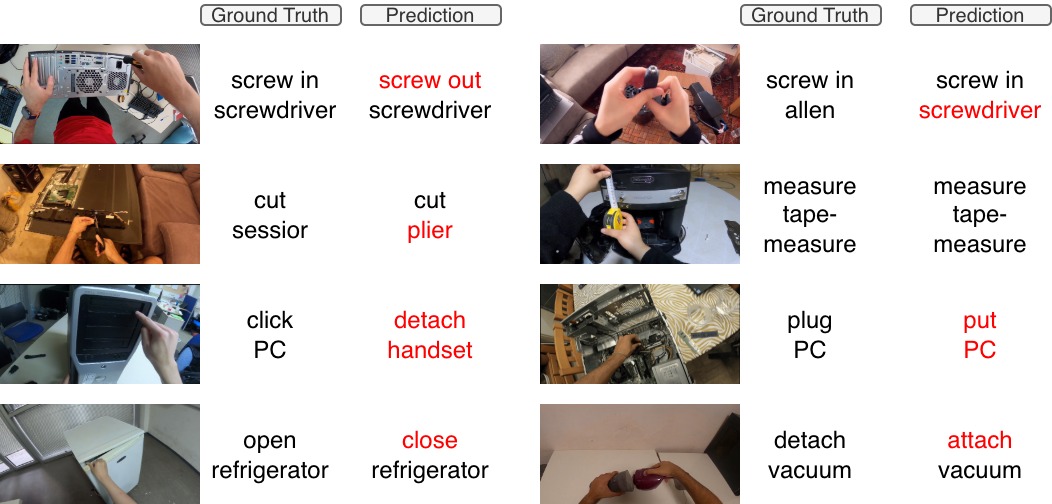}
    \caption{Results for the action recognition challenge for common failure cases. We show wrong recognition in red.}
    \label{fig:har_results}
\end{figure}

\section{Conclusion and Future Work}
\label{sec:Coclusion}

In this work, we introduced the Maintenance Actions Dataset (MAD), a large-scale egocentric benchmark designed to advance the understanding of maintenance actions, the building blocks of maintenance procedures and workflows. The dataset comprises over 10,000 video segments, each capturing a single maintenance action (e.g., screw-in a bolt) across various workshop environments, and is accompanied by a structured verb-tool-device taxonomy with dense frame-level spatial annotations provided for a subset of the video clips. To reduce the cost of manual labeling, we developed and released a novel semi-automated annotation pipeline that significantly accelerates the annotation of complex hand--tool--device interactions. Building on this foundation, we define three core challenges: Serviced Device and Active Tool Detection, Entity Segmentation, and Action Recognition. Our experimental results  highlight several challenges in maintenance action understanding, including the localization of functionally relevant entities, particularly under limited visibility, and the substantial degradation in action recognition performance under unseen semantic compositions. Furthermore, incorporating spatial annotations into video recognition models reveals their potential to complement appearance and motion cues, although their benefits vary across architectures and recognition tasks.

MAD opens broad avenues for future research across multiple directions. First, jointly modeling the spatial relationships and temporal interactions between hands, tools, and serviced device may enable more effective integration of functional entity grounding and action recognition, including reasoning about the dynamic roles of active and passive objects. 
Across consecutive maintenance steps, tracking when a tool becomes active or passive could help identify action transitions and link each step to the tool being used. Second, the substantial  performance gap between seen and unseen compositions motivates the development of models capable of generalizing beyond familiar combinations of actions, tools, and devices. Third, given the substantial diversity of real-world machinery, we particularly encourage the community to investigate zero-shot domain transfer, leveraging MAD's diverse recording environments to train agents that generalize to previously unseen devices and operational contexts. We believe that MAD, together with its semi-automated annotation infrastructure, may support the development of next-generation augmented reality assistants capable of delivering reliable, context-aware guidance to the human workforce in industrial maintenance settings.

\section*{Declarations}

\begin{itemize}
    \item \textbf{Funding}: The authors declare that no funds, grants, or other support were received during the preparation of this manuscript.
    
    \item \textbf{Ethical Approval}: All procedures involving human participants were performed in accordance with the relevant guidelines and regulations. This study was approved by the institutional research committee of Ben-Gurion University of the Negev (BGU).

    \item \textbf{Consent to Participate}: Informed consent was obtained from all individual participants included in the Maintenance Actions Dataset (MAD).
    
    \item \textbf{Consent for Publication}: All participants signed a consent form allowing the publication of their recorded actions and the use of anonymized video segments for research purposes.
    
    \item \textbf{Conflict of Interest}: The authors declare that they have no financial or non-financial interests that are directly or indirectly related to the work submitted for publication.

    \item \textbf{Author Contributions}: S.N.led the development of the MAD, data collection, and manuscript writing. S.N, N.A., B.M., developed the semi-automated annotation pipeline and performed the data collection and processing. I.A., L.A. and J.E. supervised the research methodology, provided critical feedback on the benchmarking experiments, and contributed to the technical analysis. All authors reviewed, edited, and approved the final manuscript.

\end{itemize}
\section{Data and Code Availability}

The Maintenance Actions Dataset (MAD), including video clips, annotations, benchmark splits, and accompanying documentation, is publicly available at \url{https://deep-vision-lab.github.io/MAD/}.  The source code of the proposed semi-automated annotation
pipeline is publicly available at
\url{https://github.com/Deep-Vision-Lab/annotation-scheme}
and is permanently archived on Zenodo at
\url{https://doi.org/10.5281/zenodo.25305891}.
\bibliography{sn-bibliography}

\end{document}